\documentclass[11pt,letterpaper]{article}
\usepackage[T1]{fontenc}
\usepackage[margin=1in,headheight=14pt]{geometry}
\usepackage[round,authoryear]{natbib}
\usepackage{fancyhdr}
\usepackage{amsmath,amsthm,mathtools,bm}
\usepackage{newtxtext,newtxmath}
\usepackage{graphicx}
\usepackage{subcaption}
\usepackage{float}
\usepackage{placeins}
\usepackage{booktabs,tabularx,array}
\usepackage{enumitem}
\usepackage{algorithm}
\usepackage{algpseudocode}
\usepackage{xcolor}
\usepackage{hyperref}
\usepackage[capitalize,noabbrev]{cleveref}
\usepackage{microtype}
\usepackage{url}

\newcommand{\PaperAuthorNames}{Chenbei Lu and Zaiwei Chen}
\definecolor{citationblue}{HTML}{2156A4}
\hypersetup{
  colorlinks=true,
  linkcolor=black,
  citecolor=citationblue,
  urlcolor=black,
  bookmarksnumbered=true,
  pdftitle={The Statistical Value of Lyapunov Stability in Reinforcement Learning},
  pdfauthor={\PaperAuthorNames}
}

\allowdisplaybreaks
\newcommand{\tabletype}{\normalsize\renewcommand{\arraystretch}{1.18}\setlength{\tabcolsep}{5pt}}
\newcolumntype{L}{>{\raggedright\arraybackslash}X}

\setlist[itemize]{leftmargin=1.4em,itemsep=1pt,topsep=2pt}
\setlist[enumerate]{leftmargin=1.6em,itemsep=1pt,topsep=2pt}

\newtheorem{theorem}{Theorem}[section]
\newtheorem{lemma}{Lemma}[section]
\newtheorem{proposition}{Proposition}[section]

\newtheorem{assumption}{Assumption}[section]
\theoremstyle{definition}
\newtheorem{definition}{Definition}[section]
\newtheorem{remark}{Remark}[section]

\crefname{assumption}{Assumption}{Assumptions}
\Crefname{assumption}{Assumption}{Assumptions}
\crefname{theorem}{Theorem}{Theorems}
\Crefname{theorem}{Theorem}{Theorems}
\crefname{lemma}{Lemma}{Lemmas}
\Crefname{lemma}{Lemma}{Lemmas}
\crefname{proposition}{Proposition}{Propositions}
\Crefname{proposition}{Proposition}{Propositions}
\crefname{corollary}{Corollary}{Corollaries}
\Crefname{corollary}{Corollary}{Corollaries}
\crefname{definition}{Definition}{Definitions}
\Crefname{definition}{Definition}{Definitions}
\crefname{remark}{Remark}{Remarks}
\Crefname{remark}{Remark}{Remarks}
\crefname{algorithm}{Algorithm}{Algorithms}
\Crefname{algorithm}{Algorithm}{Algorithms}
\crefname{appendix}{Appendix}{Appendices}
\Crefname{appendix}{Appendix}{Appendices}

\newcommand{\cS}{\mathcal S}
\newcommand{\cA}{\mathcal A}
\newcommand{\cK}{\mathcal K}
\newcommand{\cB}{\mathcal B}

\newcommand{\cU}{\mathcal U}

\newcommand{\cF}{\mathcal F}
\newcommand{\cE}{\mathcal E}
\newcommand{\DeltaA}{\Delta(\cA)}
\newcommand{\EE}{\mathbb E}
\newcommand{\PP}{\mathbb P}
\newcommand{\one}{\mathbf 1}

\newcommand{\Var}{\operatorname{Var}}

\newcommand{\wtO}{\widetilde O}
\newcommand{\wtOmega}{\widetilde \Omega}

\newcommand{\Sarl}{LyCore}

\newcommand{\etaout}{\eta_\kappa}
\newcommand{\etain}{\bar\eta_\kappa}
\newcommand{\etaplan}{\eta_{\rm plan}}
\newcommand{\so}{s_\circ}
\newcommand{\aO}{a_\circ}
\newcommand{\MR}{M_R}
\newcommand{\Mhat}{\widehat M_R}
\newcommand{\rhohat}{\widehat\rho}
\newcommand{\hhat}{\widehat h}
\newcommand{\pihat}{\widehat\pi_R}
\newcommand{\Uhat}{\widehat{\mathcal U}}
\newcommand{\mU}{\overline m}

\newcommand{\Gamm}{\Gamma_R}
\newcommand{\eps}{\varepsilon}
\newcommand{\E}{\EE}
\newcommand{\Pp}{\PP}

\newcommand{\Aset}{\cA}

\newcommand{\cH}{\mathcal H}

\newcommand{\abs}[1]{\left|#1\right|}
\newcommand{\norm}[1]{\left\lVert#1\right\rVert}

\newcommand{\ceil}[1]{\left\lceil #1\right\rceil}

\title{\LARGE\bfseries The Statistical Value of Lyapunov Stability in~Reinforcement~Learning}

\author{
  \normalsize Chenbei Lu\textsuperscript{1} \quad Zaiwei Chen\textsuperscript{2}\\[0.5em]
  \small\textsuperscript{1}\,David A. Duffield College of Engineering, Cornell University\\
  \small\textsuperscript{2}\,Edwardson School of Industrial Engineering, Purdue University
}
\date{}

\begin{document}

\maketitle

\begin{abstract}
Reinforcement learning for long-running tasks, such as robotic and queueing control, must achieve high reward while maintaining stability. Tracking errors and queue lengths can grow without bound, so finite data can cover only part of the state space.
We show how a global stability constraint makes learning in countably infinite MDPs effectively finite: negative Lyapunov drift concentrates long-run occupancy near a finite region, the \emph{Lyapunov core}. We propose a model-based algorithm, \Sarl{}, which samples drift uniformly in the core, estimates rewards and transitions more precisely near its center, and uses a known stabilizing policy outside it. We show that, with high probability the resulting policy is globally stable and near-optimal among stable policies sharing a fixed reference action.
With the other parameters fixed, the polynomial dependence on reward accuracy $\varepsilon$ is $\varepsilon^{-\max\{2,\nu\}}$ for performance learning and $\varepsilon^{-\nu}$ for stability learning, where $\nu$ describes how the core grows with its radius. We prove the matching upper and lower bounds for stable near-optimal policy learning up to logarithmic factors in a broad parameter regime.
A multi-shell experiment tests these accuracy exponents, and nonlinear voltage control on the IEEE 33-bus feeder illustrates the performance.
\end{abstract}

\section{Introduction}
Reinforcement learning (RL) has achieved remarkable empirical success in sequential decision-making problems \citep{mnih2015human,silver2016mastering,schulman2017proximal}. However, applying RL to many physical systems often requires more than high reward: a learned policy must also maintain stable and reliable behavior during operation \citep{berkenkamp2017safe,chow2018lyapunov,dean2019safely}. For example, a robotic controller should improve task performance while maintaining stable motion under disturbances. Similarly, a data-center scheduler should improve energy efficiency while maintaining job queue stability \citep{tassiulas1992stability,stolyar2004maxweight,gandhi2009optimal,wierman2009power}. Across these domains, stability is a fundamental requirement for reliable online decision making.

Learning a high-performing stable policy poses two challenges. First, state variables such as queue backlogs or robotic tracking errors may be unbounded, so finite data can characterize the dynamics only within a limited region \citep{shah2020stable,liu2020rlqn,pavse2024unbounded}. Second, the unknown transitions determine whether a decision that improves reward also steers the system back toward its operating region. The agent must learn where it can improve performance while preserving stability across the state space.

\par\smallskip
\noindent\emph{Can finite data suffice to learn a globally stable,
near-optimal policy in an unbounded state space, and how does stability
shape the required sample complexity?}
\par\smallskip

We answer this question by developing a model-based framework for stability-constrained reinforcement learning in MDPs with countably many states. Our key insight is that Lyapunov stability changes where the agent needs data. Under negative Lyapunov drift, the long-run fraction of time a stable policy spends outside a finite Lyapunov core can be made arbitrarily small by enlarging the core.
This allows \Sarl{} to sample only within a core chosen for the target accuracy and to use a known stabilizing policy elsewhere.
We prove that the resulting policy is globally stable and near-optimal relative to the target class of stable policies sharing a fixed reference action. Our upper and lower bounds separate the costs of performance learning and stability certification.

Our contributions can be summarized as follows:
\begin{itemize}
\item \textbf{Finite learning under Lyapunov stability.}
We prove that Lyapunov drift concentrates the long-run occupancy of stable policies within a finite Lyapunov core. The average reward of every Lyapunov-stable policy {sharing the fixed reference action} can be approximated to any desired accuracy by using a known stabilizing policy outside a sufficiently large Lyapunov core. This principle makes finite-sample learning possible over a countably infinite state space.

\item \textbf{Stability-constrained learning algorithm.}
We develop \Sarl{}, which estimates the environment model and Lyapunov drift within a Lyapunov core and computes a policy through a stability-constrained average-reward linear program. {Its sampling scheme combines uniform drift sampling with shell-dependent model sampling, which allocates fewer samples to state-action pairs in outer, rarely visited regions.}

\item \textbf{Matching minimax sample complexity.}
We establish a high-probability sample-complexity upper bound for \Sarl{}
and prove a lower bound that matches it up to logarithmic factors in the
stated parameter regime. For core-growth exponent $\nu$, shell-dependent sampling
reduces the exponent of $1/\varepsilon$ in the performance bound from $\nu+2$
in the uniform-precision benchmark to $\max\{2,\nu\}$. Stability certification
has a separate cost with exponent $\nu$, so the two exponents agree for $\nu\ge2$.
Our shell-weighted concentration analysis uses
Lyapunov drift to control how model errors accumulate between returns to
the reference state, without a separate contraction assumption on the
average-reward Bellman operator.
\end{itemize}

Experiments on a controlled multi-shell MDP support the predicted sample complexity rates, while a nonlinear IEEE 33-bus feeder voltage-control study illustrates the method under realistic model uncertainty.

\subsection{{Related Work}}
\paragraph{Lyapunov stability and safe reinforcement learning.}
Safe and constrained RL studies cumulative costs, resource limits, and safety during learning or deployment \citep{altman1999constrained,garcia2015safe,achiam2017cpo,chow2018lyapunov,brantley2020constrained,ding2021safe,agarwal2022average,vaswani2022cmdp,lu2026distributional,lu2027strictlyfeasible}. A Lyapunov-drift constraint acts on the closed-loop dynamics at each state. Lyapunov methods have been used to guide policy updates and exploration, shape costs, and learn stabilizing policies \citep{perkins2002lyapunov,berkenkamp2017safe,jin2020stability,han2020actorcritic,han2021uub,lale2022fast,lale2023kcrl,westenbroek2023lyapunov,pavse2024unbounded,zhang2024lyapunov}. Finite-sample stability guarantees are available for imitation learning and structured nonlinear systems \citep{tu2022stability,lale2023kcrl,han2026probabilistic}. In MDPs, \citet{shah2020stable} study stability during online learning, and \citet{wu2026lyapunov} use a Lyapunov function to prove PAC bounds for finite weakly coupled systems. For countable-state MDPs, we characterize the minimax sample complexity of approaching the best average reward among policies satisfying a prescribed Lyapunov-drift condition.

\paragraph{Reinforcement learning in unbounded and countable-state MDPs.}
In unbounded MDPs, learning guarantees often exploit queueing dynamics, birth-and-death transitions, parametric models, or structure in the policy class \citep{dai2022queueing,anselmi2022birthdeath,adler2023bayesian,wei2023mixed,freund2023cost,jali2024routing,grosof2025convergence,murthy2024performance}. The closest algorithmic precedent is \citet{liu2020rlqn}, who learn below a queue-length threshold and use a known stabilizing policy above it. Their bound relates the threshold to average backlog. Our bounds relate the sample budget to both reward accuracy and the drift margin, with the learning region determined by the potential function.

\paragraph{Sample complexity of average-reward reinforcement learning.}
Finite-sample theory for finite-state average-reward MDPs gives guarantees in terms of the number of state-action pairs and quantities such as mixing time, bias span, or transient time \citep{jin2020mirror,jin2021tight,wang2022reduction,zhang2023sharper,jin2024feasible,wang2024optimal,zurek2024span,zurek2025plugin,lee2025anchoring}. Our countable-state analysis replaces the fixed state count by the growth of an accuracy-dependent Lyapunov core. The Lyapunov drift condition further controls return times to the reference state, so the analysis does not require separate mixing-time, span, or sup-norm contraction assumptions.

\section{Problem Formulation}
\label{sec:model}
In this section, we first introduce the countable-state average-reward MDP model. Then, we define Lyapunov-drift stability and the stability-constrained learning problem.

\subsection{Countable-State Average-Reward MDPs}
\label{sec:countable-mdp}
We consider a countable-state average-reward Markov decision process $M=(\cS,\cA,P,r)$, where $\cS$ is the countable state space, $\cA$ is a finite action space, $P(\cdot\mid s,a)$ is the transition kernel, and $r(s,a)\in[0,1]$ is the mean one-step reward. The transition kernel and reward distributions are unknown. We assume the agent has access to a generative model: for any state-action pair $(s,a)$, querying the model returns a reward sample $R$ and a next-state sample $S'$, where $R\in[0,1]$, $\EE[R\mid s,a]=r(s,a)$, and $S'\sim P(\cdot\mid s,a)$ \citep{pmlr-v267-lu25j}. Although \Sarl{} queries only states in a finite core and uses a single action at the reference state, the simulator must start from the full state $s$ and return $S'$ even when it falls outside the core.

For an initial-state distribution $\mu$ and a policy $\pi:\cS\to\Delta(\cA)$, let $(S_t,A_t,R_t)_{t\ge0}$ denote the trajectory generated in $M$ with $S_0\sim\mu$ and $A_t\sim\pi(\cdot\mid S_t)$. The average reward of policy $\pi$ from $\mu$ is defined as
\begin{align*}
\rho_M^\mu(\pi)
:=
\liminf\nolimits_{T\to\infty}
\frac{1}{T}
\EE_{M,\mu}^{\pi}\!\left[
\sum\nolimits_{t=0}^{T-1}R_t
\right].
\end{align*}

\subsection{Lyapunov Stability and Stability-Constrained Learning}
\label{sec:lyapunov-stability}
\label{sec:stability-setting}

We first define Lyapunov-drift stability and the corresponding optimal stable benchmark, and then formulate the learning objective. Fix a target stability margin $\zeta\in(0,1)$ and a reference state $\so\in\cS$. We use a known potential function $W:\cS\to[1,\infty)$ as a scalar measure of state magnitude relative to $\so$. Larger values of $W(s)$ indicate a greater deviation from $\so$, and we normalize $W(\so)=1$.

\begin{definition}[Lyapunov-drift stability]
\label{def:lyapunov-stability}
A policy $\pi$ is $\zeta$-stable if
\begin{align*}
\EE_M^\pi\!\left[W(S_{t+1})\mid S_t=s\right]
\le (1-\zeta)W(s),
\quad \forall s\ne\so.
\end{align*}
\end{definition}

This is a geometric Foster--Lyapunov drift condition \citep{foster1953stochastic,meyn2009markov}, a stochastic counterpart of Lyapunov decrease conditions in dynamical systems \citep{khalil2002nonlinear,sastry1999nonlinear}. Away from the reference state, the potential falls by at least a fraction $\zeta$ in expectation, even though an individual step can increase it. For a reference set, \Cref{prop:reference-set-drift} gives the corresponding drift bound outside the set and a bound on the time to reach it.

Fix a reference action $\aO$ at $\so$, and let $\Pi_\zeta(M)$ denote the $\zeta$-stable policies that use it there. Under each $\pi\in\Pi_\zeta(M)$, the cycles between successive visits to $\so$ are i.i.d., and the average reward $\rho_M(\pi)$ is independent of the initial distribution $\mu$ (\Cref{lem:renewal-reward}). Fixing $\aO$ gives all these policies the same first-step law, which we use to couple cycles in the finite-core approximation. In the lower-bound construction, this law sets the probability that a cycle reaches each decision state. Our benchmark is $\rho_\zeta^\star(M):=\sup_{\pi\in\Pi_\zeta(M)}\rho_M(\pi)$. The optimum can be higher by a constant if policies may choose their own action at $\so$ (\Cref{app:reference-scope}).

We assume that the agent has access to a known stabilizing policy $\pi_{\rm stab}\in\Pi_\zeta(M)$. Related finite-region queueing RL and safe model-based control methods also begin from a known stabilizing or safe policy \citep{liu2020rlqn,berkenkamp2017safe}. Here, it provides stable actions outside the learned core, although it may be highly conservative in performance.
The agent seeks to approach the optimal $\zeta$-stable average reward while retaining the slightly weaker stability margin $(1-\kappa)\zeta$.

\begin{definition}[Stability-constrained near-optimal policy]
\label{def:stable-near-optimal}
For $\varepsilon,\kappa\in(0,1)$, a policy $\pi$ is stability-constrained near-optimal for target margin $\zeta$, with accuracy $\varepsilon$ and stability slack $\kappa$, if
\begin{align*}
\pi\in\Pi_{(1-\kappa)\zeta}(M),
\qquad
\rho_M(\pi)
\ge
\rho_\zeta^\star(M)-\varepsilon.
\end{align*}
\end{definition}

\section{Occupancy Concentration on Lyapunov Cores}
\label{sec:core-principle}
This section explains why Lyapunov stability makes the countable-state problem effectively finite.
We show that negative Lyapunov drift concentrates the long-run occupancy of stable policies within a Lyapunov core, which allows their global performance to be approximated from data in the core.

\subsection{Lyapunov Cores}
We introduce Lyapunov cores to describe where stable policies concentrate.
Specifically, for any radius $R\ge1$, define the core $\cK_R:=\{s\in\cS:W(s)\le R\}$. We assume that $\cK_R$ is finite and enumerable, with $|\cK_R|\le c_W R^\nu$, where $c_W<\infty$ controls
the size of the core and $\nu>0$ describes how quickly it grows with $R$.

\begin{assumption}[{Bounded one-step movement}]
\label{ass:movement}
{There exist constants $\alpha, \beta\ge1$ such that, for every $s\ne\so$, $a\in\cA$, and $S'\sim P(\cdot\mid s,a)$, we have $W(S')\le\alpha W(s)$ almost surely. At $s=\so$, the expected potential after one transition satisfies $\EE[W(S')\mid S_t=\so,A_t=\aO]\le\beta$.}
\end{assumption}

At the reference state, $\beta$ bounds only the expected next-state potential, so rare large jumps are allowed. At any other state, $\alpha$ bounds how much the potential can grow in a single step. Bounded arrivals and service give such a bound in the queue example (\Cref{sec:modeling-examples}). By contrast, the bound fails if a disturbance, such as additive Gaussian noise, can make the next potential arbitrarily large from a fixed non-reference state.

\subsection{Occupancy Concentration}
We first quantify the occupancy of a $\zeta$-stable policy. For $\pi\in\Pi_\zeta(M)$, let $d_M^\pi$ denote its long-run state occupancy. {By \Cref{lem:renewal-reward}, this occupancy exists, is independent of the initial distribution, and coincides with the unique stationary distribution induced by $\pi$.} {The following theorem bounds the long-run probability of being outside any Lyapunov core.}
\begin{theorem}[Occupancy concentration on Lyapunov cores]
\label{thm:bellman-occupancy}
Under \Cref{ass:movement}, every policy $\pi\in\Pi_{\zeta}(M)$ satisfies, for every $R\ge1$,
\begin{align*}
\Pr_{S\sim d_M^\pi}\!\left(S\in\cK_R\right)
\ge 
1-\frac{\beta}{\zeta R}.
\end{align*}
\end{theorem}

A $\zeta$-stable policy spends at most a $\beta/(\zeta R)$ fraction of its time outside the core in the long run. Since rewards lie in $[0,1]$, these states contribute at most the same amount to its average reward. Stronger drift therefore permits a smaller core for a given tail tolerance. The proof is in \Cref{app:lyapunov}.

\subsection{Finite-Core Approximation of Stable Policies}

The optimal stable value can be approximated without learning a policy over the entire state space. It is enough to optimize the policy inside a Lyapunov core and use the known stabilizing policy outside it, as in \citet{liu2020rlqn}. The following proposition establishes the corresponding approximation guarantee for the Lyapunov-stable policy class considered here. For $\pi\in\Pi_\zeta(M)$, let $\pi_R^{\rm switch}$ denote the switching policy that follows $\pi$ inside the core $\cK_R$ and the stabilizing policy $\pi_{\rm stab}$ outside it.

\begin{proposition}[Core approximation of stable policies]
\label{prop:core-policy-approx}
There exists a universal constant $C$ such that, for every $\pi\in\Pi_\zeta(M)$ and $R\ge e$, the policy $\pi_R^{\rm switch}$ belongs to $\Pi_\zeta(M)$ and satisfies $\left|\rho_M(\pi)-\rho_M(\pi_R^{\rm switch})\right| \le C\beta(1+\log R)/(\zeta R)$.
\end{proposition}

The proposition shows that the approximation error vanishes as $O((1+\log R)/R)$. The proof is given in \Cref{app:lyapunov}.

\section{Lyapunov-Constrained Learning}
\label{sec:algorithm}
The Lyapunov-core principle reduces the infinite problem to a finite region, but it does not reveal which in-core decisions are stable or how they affect rewards and transitions. We introduce \Sarl{} (Lyapunov-Constrained Core Learning), which estimates Lyapunov drift uniformly, learns the environment model with shell-dependent precision, and combines both estimates through a stability-constrained average-reward linear program. \Cref{alg:corecert} summarizes the procedure.

\begin{algorithm}[!ht]
\caption{\Sarl{} (Lyapunov-Constrained Core Learning)}
\label{alg:corecert}
\begin{algorithmic}[1]
\Require Accuracy $\varepsilon$, failure probability $\delta$, target margin $\zeta$, slack $\kappa$, reference pair $(\so,\aO)$, potential $W$, stabilizing policy $\pi_{\rm stab}$, generative model, core enumeration, and structural bounds $(\alpha,\beta,c_W,\nu)$
\Ensure A policy using $\widehat\pi_R$ inside $\cK_R$ and $\pi_{\rm stab}$ outside it
\State Set $R$ by \eqref{eq:R-choice}, $n_{\rm stab}$ by \eqref{eq:nstab}, and $n_\circ,n_{\rm mod}(s)$ by \eqref{eq:n0-perf}--\eqref{eq:self-consistent-log}
\For{$s\in\cK_R\setminus\{\so\}$ and $a\in\cA$}
  \State Draw $n_{\rm stab}$ next-state samples and estimate the drift bound $\mU(s,a)$
\EndFor
\For{$s\in\cK_R\setminus\{\so\}$ and $a\in\cA$}
  \State Independently draw $n_{\rm mod}(s)$ reward--next-state samples and estimate $(\widehat r,\widehat P)$
\EndFor
\State Draw the prescribed model samples at $(\so,\aO)$ and construct the empirical core MDP $\Mhat$ on $\cK_R$
\If{the empirical drift-feasible set is empty at any core state}
  \State \Return the stabilizing policy $\pi_{\rm stab}$
\EndIf
\State Solve the stability-constrained average-reward LP
\State Recover $\widehat\pi_R$ from the LP solution and \Return the policy using $\widehat\pi_R$ inside $\cK_R$ and $\pi_{\rm stab}$ outside it
\end{algorithmic}
\end{algorithm}

\subsection{Lyapunov Drift Learning}
\label{sec:drift-learning}

The first step learns which decisions can be used inside the core without violating the Lyapunov-drift constraint under the unknown dynamics. For each $s\in\cK_R\setminus\{\so\}$ and $a\in\cA$, the agent draws $n_{\rm stab}$ independent next-state samples $Z'_{s,a,i}\sim P(\cdot\mid s,a)$. The empirical drift estimate and its empirical-Bernstein upper confidence bound are
\begin{align*}
\begin{aligned}
\widehat\Delta_W(s,a)
&:=
\frac{1}{n_{\rm stab}}
\sum\nolimits_{i=1}^{n_{\rm stab}}
\frac{W(Z'_{s,a,i})-W(s)}{W(s)},\\
\overline\Delta_W(s,a)
&:=
\min\!\left\{\alpha-1,\widehat\Delta_W(s,a)
+\sqrt{\frac{2\widehat v_W(s,a)\Lambda}{n_{\rm stab}}}
+\frac{7\alpha\Lambda}{3(n_{\rm stab}-1)}\right\},
\end{aligned}
\end{align*}
Here, $\widehat v_W(s,a)$ is the empirical variance of the normalized drift observations, and $\Lambda$ is the logarithmic confidence factor specified in \Cref{sec:allocation} \citep{maurer2009empirical}.

For the planning step, define $\mU(s,a):=1+\overline\Delta_W(s,a)$. Appendix~\ref{app:drift-events} specifies the common sample count $n_{\rm stab}$ in \eqref{eq:nstab}.

With high probability, $\overline\Delta_W(s,a)$ bounds the true normalized drift at every sampled state-action pair. Because the estimate uses the actual next state even when it lies outside the core, the planning constraint based on $\mU(s,a)$ controls drift in the original MDP (\Cref{lem:drift-cert} and \eqref{eq:soundness}).

\subsection{{Core Model Learning with Shell-Dependent Sampling}}
\label{sec:core-model-learning}

{
The second step estimates rewards and transitions inside the Lyapunov core. 

\paragraph{Empirical model.}
For each $s\in\cK_R\setminus\{\so\}$ and $a\in\cA$, the agent draws $n_{\rm mod}(s)$ independent model samples $(R_{s,a,i},S'_{s,a,i})$, where $S'_{s,a,i}\sim P(\cdot\mid s,a)$ and $\EE[R_{s,a,i}\mid s,a]=r(s,a)$. These samples are independent of those used for drift estimation. At the reference state, the agent draws $n_\circ$ samples from $(\so,\aO)$ and sets $n_{\rm mod}(\so):=n_\circ$. For each sampled state-action pair and $x\in\cK_R$, define
\begin{align*}
\widehat r(s,a)
&:=\frac{1}{n_{\rm mod}(s)}\sum\nolimits_{i=1}^{n_{\rm mod}(s)}R_{s,a,i},\\
\widehat P(x\mid s,a)
&:=\frac{1}{n_{\rm mod}(s)}\sum\nolimits_{i=1}^{n_{\rm mod}(s)}
\left[
\one\{S'_{s,a,i}=x\}
+\one\{S'_{s,a,i}\notin\cK_R\}\one\{x=\so\}
\right].
\end{align*}

For planning, we record a sampled next state outside the core as a transition to $\so$. This gives a finite empirical MDP on $\cK_R$. In the original MDP, the policy follows $\pi_{\rm stab}$ outside the core until it returns.

\paragraph{Shell-dependent sampling.}
We estimate the model more precisely near the reference state, where stable policies spend most of their time. Let $H$ be the bound on the expected time to reach $\so$ from the core in \eqref{eq:return-H}. The inner block $\cB_0=\{s\in\cK_R:W(s)\le r_{\rm in}\}$ has radius $r_{\rm in}=\min\{R,2\beta H\}$. Beyond it, we double the radius at each step: for $j\ge1$, set $r_j=2^{j-1}r_{\rm in}$ and $\cB_j=\{s\in\cK_R:r_j<W(s)\le\min\{2r_j,R\}\}$ until the core is covered.

The probability of reaching shell $j$ in a return cycle is at most of order $1/r_j$ (\Cref{lem:shell-bounds}). This gives a variance-driven allocation proportional to $r_j^{-2}$ per state-action pair. With at most $O(r_j^\nu)$ states, the shell therefore needs at most $O(r_j^{\nu-2})$ samples for this term, suppressing factors independent of the shell radius. The full allocation also includes a linear Bernstein term and a sampling floor (\Cref{sec:allocation}).
}

\subsection{Stability-Constrained Average-Reward Optimization}
\label{sec:stability-constrained-optimization}

The final step optimizes reward and enforces stability simultaneously. Optimizing the empirical reward model alone may select high-performing actions that do not satisfy the drift constraint. Let $x(s,a)$ denote the stationary state-action occupancy measure in the empirical core MDP. The optimal occupancy measure is obtained by solving the following finite linear program:
\begin{equation}
\begin{aligned}
\max\nolimits_{x\ge0}\quad
&\sum\nolimits_{s\in\cK_R}\sum\nolimits_{a\in\cA}x(s,a)\widehat r(s,a)\\
\mathrm{s.t.}\quad
&\sum\nolimits_{a\in\cA}x(y,a)
=\sum\nolimits_{s\in\cK_R}\sum\nolimits_{a\in\cA}x(s,a)\widehat P(y\mid s,a),
&&\forall y\in\cK_R,\\
&\sum\nolimits_{s\in\cK_R}\sum\nolimits_{a\in\cA}x(s,a)=1,
\qquad x(\so,a)=0,
&&\forall a\ne\aO,\\
&\sum\nolimits_{a\in\cA}x(s,a)\mU(s,a)
\le \bigl[1-(1-\kappa/2)\zeta\bigr]\sum\nolimits_{a\in\cA}x(s,a),
&&\forall s\in\cK_R\setminus\{\so\}.
\end{aligned}
\label{eq:main-occupation-lp}
\end{equation}

The flow and normalization constraints make $x$ a stationary state-action occupancy measure, while the last constraint enforces the learned drift condition. Let $\widehat x^\star$ be an optimal solution, breaking ties lexicographically throughout. The in-core policy is recovered as\footnote{At a zero-occupancy state, $\widehat p_s$ is a feasible Bellman-maximizing mixture, with $\aO$ fixed at $\so$. If the LP or this completion has no solution, \Sarl{} returns $\pi_{\rm stab}$.}
\begin{align*}
\widehat\pi_R(a\mid s)
:=
\begin{cases}
\displaystyle
\frac{\widehat x^\star(s,a)}{\sum\nolimits_{a'\in\cA}\widehat x^\star(s,a')},
& \sum\nolimits_{a'\in\cA}\widehat x^\star(s,a')>0,\\[1.1em]
\widehat p_s(a),
& \sum\nolimits_{a'\in\cA}\widehat x^\star(s,a')=0.
\end{cases}
\end{align*}
The final switching policy on the original MDP is
\begin{align*}
\bigl(T_R^{\rm stab}\widehat\pi_R\bigr)(a\mid s)
:=
\begin{cases}
\widehat\pi_R(a\mid s), & s\in\cK_R,\\
\pi_{\rm stab}(a\mid s), & s\notin\cK_R.
\end{cases}
\end{align*}

\paragraph{From finite optimization to a global policy.}
The occupation-measure LP \eqref{eq:main-occupation-lp} is solved on a finite model \citep{puterman1994markov,altman1999constrained} that redirects core exits to $\so$, whereas the deployed policy follows $\widehat\pi_R$ inside $\cK_R$ and $\pi_{\rm stab}$ outside it without resetting the system. The learned drift bounds inside the core and $\pi_{\rm stab}$ outside it guarantee global stability with high probability, while \Cref{prop:core-policy-approx,lem:core-transfer} bound the average-reward errors from changing decisions outside the core and redirecting exits for planning.

\paragraph{Contraction and regeneration.}
Average-reward Bellman operators are not generally contractive in the standard sup-norm \citep{puterman1994markov}. On the high-probability drift and model events (Appendix~\ref{app:drift-events}), negative Lyapunov drift makes the empirical Bellman operator stopped at $\so$ a $(1-\etaplan)$-contraction in the $W$-weighted sup-norm $\norm{f}_W=\max_{s\in\cK_R}|f(s)|/W(s)$, where $\etaplan=(1-3\kappa/4)\zeta$. This gives a unique solution at fixed average reward, but converting a weighted error bound to a pointwise bound costs a factor $W(s)$, as large as $R$. For the statistical analysis we instead use regenerative cycles between visits to $\so$ \citep{meyn2009markov}. By \Cref{lem:return}, the expected time to reach $\so$ from any non-reference core state is $O((1+\log R)/\zeta)$. Bounding the model error and variance up to that visit gives the sharp rate.

\section{Theoretical Guarantees}
\subsection{Performance Upper Bound}

\begin{theorem}[Sample complexity of \Sarl]
\label{thm:upper}
Fix $\nu>0$ and consider the setting of \Cref{sec:model} under \Cref{ass:movement} and the core-growth condition in \Cref{sec:core-principle}. Suppose $|\cA|\ge2$, $\beta\ge1$, and $\alpha\ge1$. For any $\zeta,\kappa,\varepsilon,\delta\in(0,1)$, \Sarl{} with radius $R=\wtO_\nu(\beta/(\zeta\varepsilon))$ returns, with probability at least $1-\delta$, a policy $T_R^{\rm stab}\widehat\pi_R$ that is $(1-\kappa)\zeta$-stable and satisfies $\rho_M(T_R^{\rm stab}\widehat\pi_R)\ge\rho_\zeta^\star(M)-\varepsilon$. Its number of generative samples is\footnote{$\widetilde O_\nu$ and $\widetilde\Omega_\nu$ hide logarithmic factors and constants depending only on $\nu$.}
\begin{equation}
N_{\rm up}
=
\wtO_\nu\!\left[
|\cA|\,c_W \beta^\nu
\left(
\frac{1}{\zeta^{\nu+1}\varepsilon^{\max\{2,\nu\}}}
+
\frac{\alpha-1+\zeta}{\kappa^2\zeta^{\nu+2}\varepsilon^\nu}
\right)
\right].
\label{eq:upper-rate}
\end{equation}
\end{theorem}

{
\paragraph{Performance learning.}
The first term, $\widetilde O_\nu(|\cA|c_W\beta^\nu/[\zeta^{\nu+1}\varepsilon^{\max\{2,\nu\}}])$, is the cost of estimating rewards and transitions. The core-growth exponent $\nu$ acts as an effective dimension: up to logarithms, the cost scales as $\varepsilon^{-2}$ for $\nu\le2$ and $\varepsilon^{-\nu}$ for $\nu>2$. Stronger drift concentrates occupancy in a smaller region and reduces the number of samples required, as reflected in the factor $\zeta^{-(\nu+1)}$.

\paragraph{Stability learning.}
The second term in \eqref{eq:upper-rate} is the cost of learning the drift constraint. It grows as the allowed slack $\kappa$ shrinks or the one-step movement bound $\alpha$ increases. For $\nu<2$ and fixed structural parameters, performance learning dominates as $\varepsilon\to0$. For $\nu\ge2$, the two displayed polynomial terms have the same $\varepsilon^{-\nu}$ dependence, but the stability term is larger by a factor of $(\alpha-1+\zeta)/(\kappa^2\zeta)$.
}

\paragraph{Relation to existing RL theory.}
For finite weakly communicating average-reward MDPs with generative access, \citet{zurek2024span} give the minimax rate $\widetilde O(|\cS||\cA|H_{\rm span}/\varepsilon^2)$, where $H_{\rm span}$ is the optimal bias span. General multichain MDPs also require a transient-time parameter. In our core, drift bounds the expected time to reach $\so$ by $H=O((1+\log R)/\zeta)$. The bias is the expected centered reward until that visit, so its span is at most $2H$ (\cref{eq:return-H,eq:canonical-bias}). No separate mixing-time, diameter, or bias-span assumption is needed.
Using $|\cK_R|=\wtO_\nu(c_W(\beta/(\zeta\varepsilon))^\nu)$ and $2H=\wtO(1/\zeta)$ in the unconstrained finite-state rate gives a uniform-precision benchmark of $\wtO_\nu(|\cA|c_W\beta^\nu/(\zeta^{\nu+1}\varepsilon^{\nu+2}))$ for performance learning. Shell-dependent sampling reduces the accuracy exponent from $\nu+2$ to $\max\{2,\nu\}$.

Queueing analyses use queue-specific dynamics or policy classes to bound approximation error, regret, or policy-optimization error \citep{liu2020rlqn,anselmi2022birthdeath,grosof2025convergence,murthy2024performance}. In finite weakly coupled MDPs, \citet{wu2026lyapunov} construct a Lyapunov function to analyze performance. Our PAC bound covers both the average reward and the prescribed statewise drift of the returned policy under unknown transitions.

\subsection{Matching Lower Bound}

\begin{theorem}[Minimax lower bound]
\label{thm:lower}
Fix $\nu>0$. There are constants $c_\nu,C_\nu>0$ such that the following holds. Consider any parameters $|\cA|\ge3$, $c_W\ge1$, $\beta\ge2$, $\alpha\in[1,2]$, $\kappa\in(0,1/2]$, and $0<\zeta\le1/64$ satisfying $c_W(\beta/\zeta)^\nu\ge C_\nu$. For all sufficiently small $\varepsilon$, there exists a family of MDPs satisfying \Cref{ass:movement}, the stabilizing-policy input of \Cref{sec:stability-setting}, and the core conditions of \Cref{sec:core-principle} such that any algorithm that, with probability at least $2/3$, returns a policy $\widehat\pi\in\Pi_{(1-\kappa)\zeta}(M)$ satisfying $\rho_M(\widehat\pi)\ge\rho_\zeta^\star(M)-\varepsilon$ must obey the following bound, where $\tau$ is its total number of generative-model calls:
\begin{align*}
\sup\nolimits_M \EE_M[\tau]
\ge
\wtOmega_\nu\!\left[
|\cA|\,c_W \beta^\nu
\left(
\frac{1}{\zeta^{\nu+1}\varepsilon^{\max\{2,\nu\}}}
+
\frac{\alpha-1+\zeta}{\kappa^2\zeta^{\nu+2}\varepsilon^\nu}
\right)
\right].
\end{align*}
\end{theorem}

For every fixed $\nu$ in the stated parameter regime, \Cref{thm:upper,thm:lower} match in all displayed polynomial factors, up to logarithmic terms.

One hard family hides which actions improve average reward, and the other hides which actions meet the drift margin (\Cref{app:lower}). Both rely on rare direct transitions from $\so$ to high-potential states. Imposing the almost-sure movement bound at $\so$ as well would rule out direct transitions to states with $W>\alpha$. The sharp rate under this stronger condition remains open for fixed $\alpha>1$ (\Cref{app:reference-scope}).

\begingroup
\setlength{\floatsep}{8pt plus 2pt minus 2pt}
\setlength{\textfloatsep}{12pt plus 2pt minus 2pt}
\section{Experiments}
\label{sec:experiments}

We study sample scaling in a controlled multi-shell MDP and evaluate learned policies on a nonlinear IEEE 33-bus feeder. \Cref{app:experiments} gives the protocols and an additional experiment on a stochastic queue. The ancillary files contain the sampling grids and run-level records.

\subsection{Sample Complexity in a Multi-Shell MDP}

\begin{figure}[!b]
\centering
\begin{subfigure}[t]{0.48\linewidth}
  \centering
  \includegraphics[width=\linewidth]{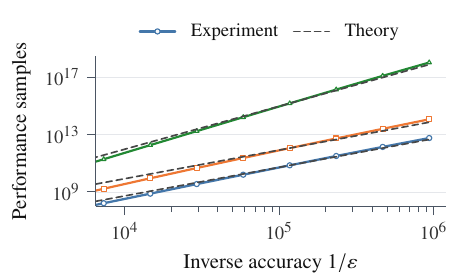}
  \caption{Performance-learning rate.}
  \label{fig:synthetic-performance-rate}
\end{subfigure}
\hfill
\begin{subfigure}[t]{0.48\linewidth}
  \centering
  \includegraphics[width=\linewidth]{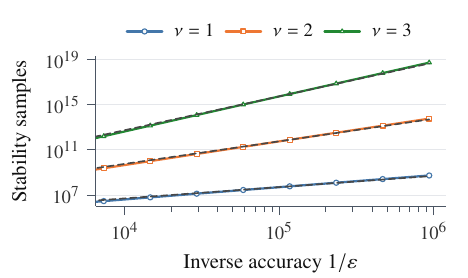}
  \caption{Stability-learning rate.}
  \label{fig:synthetic-stability-rate}
\end{subfigure}
\par\vspace{0.1em}
\begin{subfigure}[t]{0.48\linewidth}
  \centering
  \includegraphics[width=\linewidth]{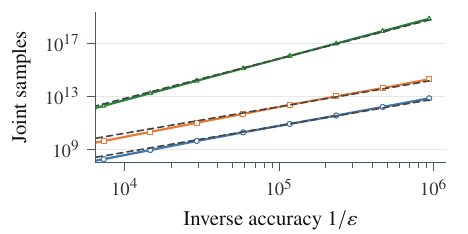}
  \caption{Joint learning rate.}
  \label{fig:synthetic-joint-rate}
\end{subfigure}
\hfill
\begin{subfigure}[t]{0.48\linewidth}
  \centering
  \includegraphics[width=\linewidth]{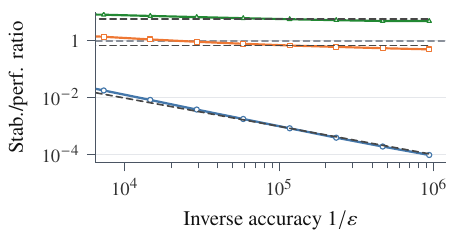}
  \caption{Relative learning cost.}
  \label{fig:synthetic-ratio}
\end{subfigure}
\caption{Sample complexity in the multi-shell MDP (log--log axes). Panels (a)--(c) give equivalent queries for $90\%$ empirical success in the performance, stability, and paired tasks. Panel (d) shows the stability-to-performance cost ratio. Curves show means with $95\%$ confidence intervals. Dashed lines use the predicted polynomial exponents, anchored at the first fitted point.}
\label{fig:multishell-results}
\end{figure}

From the reference state, the process can enter any of twenty dyadic shells. Once in a shell, the process either stays in the same state or returns to the reference state on the next step.

We measure the two costs separately: in the performance task, the agent knows the drift and learns the rewards, while in the stability task, it knows the rewards and learns the drift. For each core-growth exponent $\nu$ and target accuracy $\varepsilon$, we search fixed grids of sample allocations for $90\%$ empirical success. For the joint curve, we pair independent trials of the two tasks. We report \emph{equivalent queries}: the number of individual state-action samples represented by the simulated binomial and multinomial counts. Appendix~\ref{app:multishell} details the grids and the normal approximation used for large reward batches.

\paragraph{Scaling results.}
Across the four smallest values of $\varepsilon$ in \Cref{fig:multishell-results}, the fitted slopes at $\nu=1,2,3$ are $(2.11,2.23,3.16)$ for performance, $(1.07,2.08,3.09)$ for stability, and $(2.14,2.13,3.10)$ for the paired trials. The predicted polynomial exponents are $(2,2,3)$, $(1,2,3)$, and $(2,2,3)$, respectively. At $\nu=2$, the leading performance cost is of the same order in each shell, so summing the shells adds a logarithmic factor (\cref{eq:square-cost}). The fitted slope of $2.23$ over this finite range is consistent with that correction.

\paragraph{Full learning at equal budgets.}
In a separate experiment, \Sarl{} and a baseline with uniform model sampling both learn rewards, transitions, and drift from samples. At $R=65{,}536$ and $4.65\times10^{13}$ equivalent queries per method, both satisfy the required output drift margin of $0.1$ in all $64$ runs. Against the $0.2$-stable benchmark, shell-dependent sampling meets the reward target in all $64$ runs, compared with $40$ under uniform sampling (\Cref{fig:dangerous-main}).

\FloatBarrier
\subsection{IEEE 33-Bus Feeder Voltage Control}

On the IEEE 33-bus feeder (MATPOWER \texttt{case33bw}), a policy selects one of nine reactive-power commands under uncertain line conditions, load, solar generation, and inverter response \citep{baran1989network,matpower_case33bw}. We solve nonlinear AC power flow and group hourly 2023 Fresno weather into six regimes to form the training MDP. Its state records the weather regime, voltage-deviation bin, inverter thermal level, and previous command. Reward favors voltage regulation with low losses and control costs. The potential increases with the severity of a violation. \Sarl{} learns on states up to and including moderate violations and uses the stabilizing policy for severe excursions. The normal and warning bands form the reference set in \Cref{prop:reference-set-drift}.

\paragraph{Aggregate-model results.}
\Cref{fig:voltage-aggregate} compares three planners at equal total sample budgets. \Sarl{} constrains an upper confidence bound on drift, plug-in planning constrains the empirical mean, and unconstrained planning optimizes reward alone.

\begin{figure}[!htbp]
\centering
\includegraphics[width=.60\linewidth]{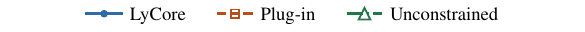}\par\smallskip
\begin{subfigure}[t]{.48\linewidth}
  \centering
  \includegraphics[width=\linewidth]{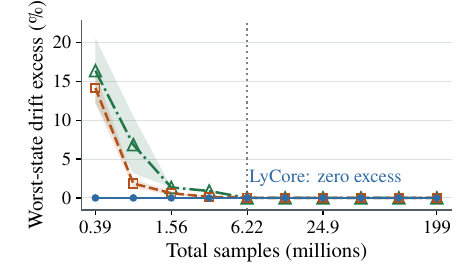}
  \caption{Drift excess (zero meets the constraint).}
  \label{fig:voltage-calibration}
\end{subfigure}\hfill
\begin{subfigure}[t]{.48\linewidth}
  \centering
  \includegraphics[width=\linewidth]{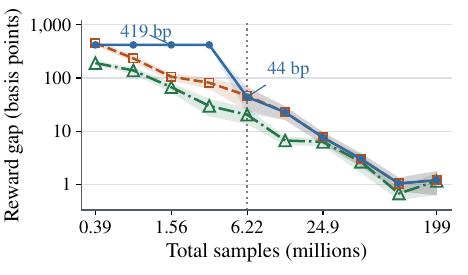}
  \caption{Reward gap to the exact-model core policy.}
  \label{fig:voltage-frontier}
\end{subfigure}
\caption{IEEE 33-bus voltage control in the aggregate MDP under joint uncertainty. A reward gap of one basis point in (b) is $0.0001$ in average reward. Shading shows one standard error across ten runs. The dotted line marks the first budget at which all ten \Sarl{} runs learned an in-core policy.}
\label{fig:voltage-aggregate}
\end{figure}

Plug-in and unconstrained planning violate the drift target at small budgets. \Sarl{} meets it at every tested budget. It uses the stabilizing policy at the four smallest budgets, then learns an in-core policy in all ten runs at $6.22$ million samples, reducing its mean reward gap from $0.0419$ to $0.0044$. At $199.07$ million samples the gap in \Cref{fig:voltage-frontier} is $0.00012$. A fixed-budget comparison using ten different training seeds at that same budget gives gaps of $0.00025$ for \Sarl{} and $0.00008$ for six-step empirical AC-MPC. Both have zero stationary voltage violations (Appendix~\ref{app:feeder}).

\paragraph{Effect of weather aggregation.}
On the same hourly 2023 weather sequence, a fixed \Sarl{} policy and the full-information stable optimum of the aggregate MDP violated voltage limits in $26.26\%$ and $26.91\%$ of hours, respectively. Both had zero stationary violations in the aggregate MDP. For \Sarl{}, replacing hourly inputs by regime means at the same state-action pairs eliminated the replay violations. Using eight representative training hours per regime instead of one mean reduced the violation rate on held-out 2024 weather from $23.17\%$ to $9.88\%$ across ten paired runs (Appendix~\ref{app:replay-robustness}, Table~\ref{tab:all-policy-replay}, and Figure~\ref{fig:voltage-results}).

\FloatBarrier
\endgroup

\begin{samepage}
\section{Conclusion}
Lyapunov stability changes where an agent needs data. A stable policy spends little time at high potential, so \Sarl{} can improve average reward by learning inside a finite core. Drift must be checked even at rarely visited core states, but their limited influence on reward allows less precise model estimates there. The matching bounds quantify both costs: below a core-growth exponent of two, performance learning has the larger accuracy exponent, while at and above two the exponents coincide.

The guarantee assumes a known potential $W$, movement bounds $\alpha,\beta$, and growth bounds $c_W,\nu$ for enumerable cores. It also uses a simulator that can start at any state-action pair and a known stabilizing policy whose geometric drift holds at every state away from a single reference state. In the feeder, the drift guarantee concerns the aggregate MDP: averaging weather within regimes hid voltage excursions that reappeared in hourly replay. Extending the guarantee to trajectory data or to a finer model than the one used for training remains open.
\end{samepage}

\noindent\textit{Acknowledgment.} We used OpenAI Codex to help search the literature, write experimental code, check mathematical arguments, and edit the manuscript.

\bibliographystyle{plainnat}
\bibliography{references}

@book{puterman1994markov,
  title={{M}arkov Decision Processes: Discrete Stochastic Dynamic Programming},
  author={Puterman, Martin L.},
  year={1994},
  publisher={Wiley}
}

@book{bertsekas2012dynamic,
  title={Dynamic Programming and Optimal Control},
  author={Bertsekas, Dimitri P.},
  volume={2},
  year={2012},
  publisher={Athena Scientific}
}

@article{mnih2015human,
  title={Human-Level Control through Deep Reinforcement Learning},
  author={Mnih, Volodymyr and Kavukcuoglu, Koray and Silver, David and Rusu, Andrei A. and Veness, Joel and Bellemare, Marc G. and Graves, Alex and Riedmiller, Martin and Fidjeland, Andreas K. and Ostrovski, Georg and Petersen, Stig and Beattie, Charles and Sadik, Amir and Antonoglou, Ioannis and King, Helen and Kumaran, Dharshan and Wierstra, Daan and Legg, Shane and Hassabis, Demis},
  journal={Nature},
  volume={518},
  number={7540},
  pages={529--533},
  year={2015},
  doi={10.1038/nature14236}
}

@article{silver2016mastering,
  title={Mastering the Game of {Go} with Deep Neural Networks and Tree Search},
  author={Silver, David and Huang, Aja and Maddison, Chris J. and Guez, Arthur and Sifre, Laurent and van den Driessche, George and Schrittwieser, Julian and Antonoglou, Ioannis and Panneershelvam, Veda and Lanctot, Marc and Dieleman, Sander and Grewe, Dominik and Nham, John and Kalchbrenner, Nal and Sutskever, Ilya and Lillicrap, Timothy and Leach, Madeleine and Kavukcuoglu, Koray and Graepel, Thore and Hassabis, Demis},
  journal={Nature},
  volume={529},
  number={7587},
  pages={484--489},
  year={2016},
  doi={10.1038/nature16961}
}

@article{schulman2017proximal,
  title={Proximal Policy Optimization Algorithms},
  author={Schulman, John and Wolski, Filip and Dhariwal, Prafulla and Radford, Alec and Klimov, Oleg},
  journal={arXiv preprint arXiv:1707.06347},
  year={2017}
}

@book{meyn2009markov,
  title={{M}arkov Chains and Stochastic Stability},
  author={Meyn, Sean P. and Tweedie, Richard L.},
  edition={2},
  year={2009},
  publisher={Cambridge University Press}
}

@article{foster1953stochastic,
  title={On the Stochastic Matrices Associated with Certain Queuing Processes},
  author={Foster, F. G.},
  journal={The Annals of Mathematical Statistics},
  volume={24},
  number={3},
  pages={355--360},
  year={1953},
  doi={10.1214/aoms/1177728976}
}

@article{tassiulas1992stability,
  title={Stability Properties of Constrained Queueing Systems and Scheduling Policies for Maximum Throughput in Multihop Radio Networks},
  author={Tassiulas, Leandros and Ephremides, Anthony},
  journal={IEEE Transactions on Automatic Control},
  volume={37},
  number={12},
  pages={1936--1948},
  year={1992},
  doi={10.1109/9.182479}
}

@article{stolyar2004maxweight,
  title={{MaxWeight} Scheduling in a Generalized Switch: State Space Collapse and Workload Minimization in Heavy Traffic},
  author={Stolyar, Alexander L.},
  journal={The Annals of Applied Probability},
  volume={14},
  number={1},
  pages={1--53},
  year={2004},
  doi={10.1214/aoap/1075828046}
}

@inproceedings{gandhi2009optimal,
  title={Optimal Power Allocation in Server Farms},
  author={Gandhi, Anshul and Harchol-Balter, Mor and Das, Rajarshi and Lefurgy, Charles},
  booktitle={Proceedings of the 11th International Joint Conference on Measurement and Modeling of Computer Systems},
  pages={157--168},
  year={2009},
  doi={10.1145/1555349.1555368}
}

@inproceedings{wierman2009power,
  title={Power-Aware Speed Scaling in Processor Sharing Systems},
  author={Wierman, Adam and Andrew, Lachlan L. H. and Tang, Ao},
  booktitle={IEEE INFOCOM 2009},
  pages={2007--2015},
  year={2009},
  doi={10.1109/INFCOM.2009.5062123}
}

@inproceedings{jin2020mirror,
  title={Efficiently Solving {MDP}s with Stochastic Mirror Descent},
  author={Jin, Yujia and Sidford, Aaron},
  booktitle={Proceedings of the 37th International Conference on Machine Learning},
  series={Proceedings of Machine Learning Research},
  volume={119},
  pages={4890--4900},
  year={2020},
  publisher={PMLR},
  url={https://proceedings.mlr.press/v119/jin20f.html}
}

@inproceedings{jin2021tight,
  title={Towards Tight Bounds on the Sample Complexity of Average-Reward {MDP}s},
  author={Jin, Yujia and Sidford, Aaron},
  booktitle={Proceedings of the 38th International Conference on Machine Learning},
  series={Proceedings of Machine Learning Research},
  volume={139},
  pages={5055--5064},
  year={2021},
  publisher={PMLR},
  url={https://proceedings.mlr.press/v139/jin21b.html}
}

@article{wang2022reduction,
  title={Near Sample-Optimal Reduction-Based Policy Learning for Average Reward {MDP}},
  author={Wang, Jinghan and Wang, Mengdi and Yang, Lin F.},
  journal={arXiv preprint arXiv:2212.00603},
  year={2022},
  url={https://arxiv.org/abs/2212.00603}
}

@inproceedings{wang2024optimal,
  title={Optimal Sample Complexity for Average Reward {M}arkov Decision Processes},
  author={Wang, Shengbo and Blanchet, Jose and Glynn, Peter},
  booktitle={The Twelfth International Conference on Learning Representations},
  year={2024},
  url={https://proceedings.iclr.cc/paper_files/paper/2024/hash/7fde8314b66c570c210f30cbd6c1735d-Abstract-Conference.html}
}

@inproceedings{zurek2024span,
  title={Span-Based Optimal Sample Complexity for Weakly Communicating and General Average Reward {MDP}s},
  author={Zurek, Matthew and Chen, Yudong},
  booktitle={Advances in Neural Information Processing Systems},
  year={2024}
}

@inproceedings{zurek2025plugin,
  title={The Plug-in Approach for Average-Reward and Discounted {MDP}s: Optimal Sample Complexity Analysis},
  author={Zurek, Matthew and Chen, Yudong},
  booktitle={Proceedings of The 36th International Conference on Algorithmic Learning Theory},
  pages={1386--1387},
  year={2025},
  editor={Kamath, Gautam and Loh, Po-Ling},
  volume={272},
  series={Proceedings of Machine Learning Research},
  publisher={PMLR}
}

@inproceedings{zhang2023sharper,
  title={Sharper Model-Free Reinforcement Learning for Average-Reward {M}arkov Decision Processes},
  author={Zhang, Zihan and Xie, Qiaomin},
  booktitle={Proceedings of the 36th Conference on Learning Theory},
  pages={5476--5477},
  year={2023},
  volume={195},
  series={Proceedings of Machine Learning Research},
  publisher={PMLR}
}

@inproceedings{jin2024feasible,
  title={Feasible {$Q$}-Learning for Average Reward Reinforcement Learning},
  author={Jin, Ying and Gummadi, Ramki and Zhou, Zhengyuan and Blanchet, Jose},
  booktitle={Proceedings of the 27th International Conference on Artificial Intelligence and Statistics},
  pages={1630--1638},
  year={2024},
  volume={238},
  series={Proceedings of Machine Learning Research},
  publisher={PMLR}
}

@inproceedings{lee2025anchoring,
  title={Near-Optimal Sample Complexity for {MDP}s via Anchoring},
  author={Lee, Jongmin and Bravo, Mario and Cominetti, Roberto},
  booktitle={Proceedings of the 42nd International Conference on Machine Learning},
  pages={32907--32929},
  year={2025},
  volume={267},
  series={Proceedings of Machine Learning Research},
  publisher={PMLR}
}

@book{altman1999constrained,
  title={Constrained {M}arkov Decision Processes},
  author={Altman, Eitan},
  year={1999},
  publisher={Chapman and Hall/CRC}
}

@article{garcia2015safe,
  title={A Comprehensive Survey on Safe Reinforcement Learning},
  author={Garc{\'i}a, Javier and Fern{\'a}ndez, Fernando},
  journal={Journal of Machine Learning Research},
  volume={16},
  number={42},
  pages={1437--1480},
  year={2015},
  url={https://jmlr.org/papers/v16/garcia15a.html}
}

@inproceedings{achiam2017cpo,
  title={Constrained Policy Optimization},
  author={Achiam, Joshua and Held, David and Tamar, Aviv and Abbeel, Pieter},
  booktitle={Proceedings of the 34th International Conference on Machine Learning},
  pages={22--31},
  year={2017},
  volume={70},
  series={Proceedings of Machine Learning Research},
  publisher={PMLR},
  url={https://proceedings.mlr.press/v70/achiam17a.html}
}

@inproceedings{brantley2020constrained,
  title={Constrained Episodic Reinforcement Learning in Concave-Convex and Knapsack Settings},
  author={Brantley, Kiante and Dudik, Miro and Lykouris, Thodoris and Miryoosefi, Sobhan and Simchowitz, Max and Slivkins, Aleksandrs and Sun, Wen},
  booktitle={Advances in Neural Information Processing Systems},
  volume={33},
  year={2020},
  url={https://proceedings.neurips.cc/paper/2020/hash/bc6d753857fe3dd4275dff707dedf329-Abstract.html}
}

@inproceedings{ding2021safe,
  title={Provably Efficient Safe Exploration via Primal-Dual Policy Optimization},
  author={Ding, Dongsheng and Wei, Xiaohan and Yang, Zhuoran and Wang, Zhaoran and Jovanovic, Mihailo},
  booktitle={Proceedings of The 24th International Conference on Artificial Intelligence and Statistics},
  pages={3304--3312},
  year={2021},
  volume={130},
  series={Proceedings of Machine Learning Research},
  publisher={PMLR},
  url={https://proceedings.mlr.press/v130/ding21d.html}
}

@inproceedings{agarwal2022average,
  title={Regret Guarantees for Model-Based Reinforcement Learning with Long-Term Average Constraints},
  author={Agarwal, Mridul and Bai, Qinbo and Aggarwal, Vaneet},
  booktitle={Proceedings of the Thirty-Eighth Conference on Uncertainty in Artificial Intelligence},
  pages={22--31},
  year={2022},
  volume={180},
  series={Proceedings of Machine Learning Research},
  publisher={PMLR},
  url={https://proceedings.mlr.press/v180/agarwal22b.html}
}

@article{perkins2002lyapunov,
  title={{L}yapunov Design for Safe Reinforcement Learning},
  author={Perkins, Theodore J. and Barto, Andrew G.},
  journal={Journal of Machine Learning Research},
  volume={3},
  pages={803--832},
  year={2002},
  url={https://www.jmlr.org/papers/v3/perkins02a.html}
}

@article{han2020actorcritic,
  title={Actor--Critic Reinforcement Learning for Control with Stability Guarantee},
  author={Han, Minghao and Zhang, Lixian and Wang, Jun and Pan, Wei},
  journal={IEEE Robotics and Automation Letters},
  volume={5},
  number={4},
  pages={6217--6224},
  year={2020},
  doi={10.1109/LRA.2020.3011351},
  url={https://doi.org/10.1109/LRA.2020.3011351}
}

@article{han2021uub,
  title={Reinforcement Learning Control of Constrained Dynamic Systems with Uniformly Ultimate Boundedness Stability Guarantee},
  author={Han, Minghao and Tian, Yuan and Zhang, Lixian and Wang, Jun and Pan, Wei},
  journal={Automatica},
  volume={129},
  pages={109689},
  year={2021},
  doi={10.1016/j.automatica.2021.109689},
  url={https://doi.org/10.1016/j.automatica.2021.109689}
}

@article{jin2020stability,
  title={Stability-Certified Reinforcement Learning: A Control-Theoretic Perspective},
  author={Jin, Ming and Lavaei, Javad},
  journal={IEEE Access},
  volume={8},
  pages={229086--229100},
  year={2020},
  doi={10.1109/ACCESS.2020.3045114},
  url={https://doi.org/10.1109/ACCESS.2020.3045114}
}

@inproceedings{berkenkamp2017safe,
  title={Safe Model-Based Reinforcement Learning with Stability Guarantees},
  author={Berkenkamp, Felix and Turchetta, Matteo and Schoellig, Angela P. and Krause, Andreas},
  booktitle={Advances in Neural Information Processing Systems},
  volume={30},
  year={2017},
  url={https://proceedings.neurips.cc/paper/2017/hash/766ebcd59621e305170616ba3d3dac32-Abstract.html}
}

@inproceedings{chow2018lyapunov,
  title={A {L}yapunov-Based Approach to Safe Reinforcement Learning},
  author={Chow, Yinlam and Nachum, Ofir and Duenez-Guzman, Edgar and Ghavamzadeh, Mohammad},
  booktitle={Advances in Neural Information Processing Systems},
  volume={31},
  year={2018},
  url={https://arxiv.org/abs/1805.07708}
}

@inproceedings{dean2019safely,
  title={Safely Learning to Control the Constrained Linear Quadratic Regulator},
  author={Dean, Sarah and Tu, Stephen and Matni, Nikolai and Recht, Benjamin},
  booktitle={Proceedings of the 2019 American Control Conference},
  pages={5582--5588},
  year={2019},
  organization={IEEE},
  url={https://arxiv.org/abs/1809.10121}
}

@book{khalil2002nonlinear,
  title={Nonlinear Systems},
  author={Khalil, Hassan K.},
  edition={3},
  year={2002},
  publisher={Prentice Hall}
}

@book{sastry1999nonlinear,
  title={Nonlinear Systems: Analysis, Stability, and Control},
  author={Sastry, Shankar},
  year={1999},
  publisher={Springer}
}

@inproceedings{shah2020stable,
  title={Stable Reinforcement Learning with Unbounded State Space},
  author={Shah, Devavrat and Xie, Qiaomin and Xu, Zhi},
  booktitle={Proceedings of the 2nd Conference on Learning for Dynamics and Control},
  series={Proceedings of Machine Learning Research},
  volume={120},
  pages={581--581},
  year={2020},
  publisher={PMLR},
  url={https://proceedings.mlr.press/v120/shah20a.html}
}

@article{liu2020rlqn,
  title={{RL-QN}: A Reinforcement Learning Framework for Optimal Control of Queueing Systems},
  author={Liu, Bai and Xie, Qiaomin and Modiano, Eytan},
  journal={ACM Transactions on Modeling and Performance Evaluation of Computing Systems},
  volume={7},
  number={1},
  pages={1--35},
  year={2022},
  doi={10.1145/3529375},
  url={https://doi.org/10.1145/3529375}
}

@article{dai2022queueing,
  title={Queueing Network Controls via Deep Reinforcement Learning},
  author={Dai, J. G. and Gluzman, Mark},
  journal={Stochastic Systems},
  volume={12},
  number={1},
  pages={30--67},
  year={2022},
  doi={10.1287/stsy.2021.0081},
  url={https://doi.org/10.1287/stsy.2021.0081}
}

@inproceedings{anselmi2022birthdeath,
  title={Reinforcement Learning in a Birth and Death Process: Breaking the Dependence on the State Space},
  author={Anselmi, Jonatha and Gaujal, Bruno and Rebuffi, Louis-S{\'e}bastien},
  booktitle={Advances in Neural Information Processing Systems},
  volume={35},
  year={2022},
  doi={10.52202/068431-1051},
  url={https://proceedings.neurips.cc/paper_files/paper/2022/hash/5d2781cc34f459618a9a504761043055-Abstract-Conference.html}
}

@inproceedings{adler2023bayesian,
  title={{B}ayesian Learning of Optimal Policies in {M}arkov Decision Processes with Countably Infinite State-Space},
  author={Adler, Saghar and Subramanian, Vijay G.},
  booktitle={Advances in Neural Information Processing Systems},
  volume={36},
  pages={3979--4033},
  year={2023},
  doi={10.52202/075280-0175},
  url={https://proceedings.neurips.cc/paper_files/paper/2023/hash/0c79d6ed1788653643a1ac67b6ea32a7-Abstract-Conference.html}
}

@inproceedings{freund2023cost,
  title={Quantifying the Cost of Learning in Queueing Systems},
  author={Freund, Daniel and Lykouris, Thodoris and Weng, Wentao},
  booktitle={Advances in Neural Information Processing Systems},
  volume={36},
  year={2023},
  url={https://papers.nips.cc/paper_files/paper/2023/hash/1502957929fc4257dd1b6daf7d869c2f-Abstract-Conference.html}
}

@inproceedings{jali2024routing,
  title={Efficient Reinforcement Learning for Routing Jobs in Heterogeneous Queueing Systems},
  author={Jali, Neharika and Qu, Guannan and Wang, Weina and Joshi, Gauri},
  booktitle={Proceedings of the 27th International Conference on Artificial Intelligence and Statistics},
  series={Proceedings of Machine Learning Research},
  volume={238},
  pages={4177--4185},
  year={2024},
  publisher={PMLR},
  url={https://proceedings.mlr.press/v238/jali24a.html}
}

@inproceedings{wei2023mixed,
  title={Sample Efficient Reinforcement Learning in Mixed Systems through Augmented Samples and Its Applications to Queueing Networks},
  author={Wei, Honghao and Liu, Xin and Wang, Weina and Ying, Lei},
  booktitle={Advances in Neural Information Processing Systems},
  volume={36},
  year={2023},
  url={https://proceedings.neurips.cc/paper_files/paper/2023/hash/0663a39baab211328fc865f91abc75ab-Abstract-Conference.html}
}

@inproceedings{pavse2024unbounded,
  title={Learning to Stabilize Online Reinforcement Learning in Unbounded State Spaces},
  author={Pavse, Brahma S. and Zurek, Matthew and Chen, Yudong and Xie, Qiaomin and Hanna, Josiah P.},
  booktitle={Proceedings of the Forty-First International Conference on Machine Learning},
  series={Proceedings of Machine Learning Research},
  volume={235},
  pages={40015--40033},
  year={2024},
  publisher={PMLR},
  url={https://proceedings.mlr.press/v235/pavse24a.html}
}

@inproceedings{zhang2024lyapunov,
  title={Learning to Stabilize High-Dimensional Unknown Systems Using {L}yapunov-Guided Exploration},
  author={Zhang, Songyuan and Fan, Chuchu},
  booktitle={Proceedings of the 6th Annual Learning for Dynamics and Control Conference},
  series={Proceedings of Machine Learning Research},
  volume={242},
  pages={52--67},
  year={2024},
  publisher={PMLR},
  url={https://proceedings.mlr.press/v242/zhang24a.html}
}

@inproceedings{lale2022fast,
  title={Reinforcement Learning with Fast Stabilization in Linear Dynamical Systems},
  author={Lale, Sahin and Azizzadenesheli, Kamyar and Hassibi, Babak and Anandkumar, Animashree},
  booktitle={Proceedings of the 25th International Conference on Artificial Intelligence and Statistics},
  series={Proceedings of Machine Learning Research},
  volume={151},
  pages={5354--5390},
  year={2022},
  publisher={PMLR},
  url={https://proceedings.mlr.press/v151/lale22a.html}
}

@inproceedings{lale2023kcrl,
  title={{KCRL}: {K}rasovskii-Constrained Reinforcement Learning with Guaranteed Stability in Nonlinear Discrete-Time Systems},
  author={Lale, Sahin and Shi, Yuanyuan and Qu, Guannan and Azizzadenesheli, Kamyar and Wierman, Adam and Anandkumar, Anima},
  booktitle={2023 62nd IEEE Conference on Decision and Control},
  pages={1334--1341},
  year={2023},
  doi={10.1109/CDC49753.2023.10384011}
}

@inproceedings{westenbroek2023lyapunov,
  title={{L}yapunov Design for Robust and Efficient Robotic Reinforcement Learning},
  author={Westenbroek, Tyler and Castaneda, Fernando and Agrawal, Ayush and Sastry, Shankar and Sreenath, Koushil},
  booktitle={Proceedings of The 6th Conference on Robot Learning},
  series={Proceedings of Machine Learning Research},
  volume={205},
  pages={2125--2135},
  year={2023},
  publisher={PMLR},
  url={https://proceedings.mlr.press/v205/westenbroek23a.html}
}

@inproceedings{tu2022stability,
  title={On the Sample Complexity of Stability Constrained Imitation Learning},
  author={Tu, Stephen and Robey, Alexander and Zhang, Tingnan and Matni, Nikolai},
  booktitle={Proceedings of the 4th Annual Learning for Dynamics and Control Conference},
  series={Proceedings of Machine Learning Research},
  volume={168},
  pages={180--191},
  year={2022},
  publisher={PMLR},
  url={https://proceedings.mlr.press/v168/tu22a.html}
}

@inproceedings{vaswani2022cmdp,
  title={Near-Optimal Sample Complexity Bounds for Constrained {MDP}s},
  author={Vaswani, Sharan and Yang, Lin F. and Szepesvari, Csaba},
  booktitle={Advances in Neural Information Processing Systems},
  volume={35},
  year={2022},
  url={https://proceedings.neurips.cc/paper_files/paper/2022/hash/14a5ebc9cd2e507cd811df78c15bf5d7-Abstract-Conference.html}
}

@article{grosof2025convergence,
  title={Convergence of Natural Policy Gradient for a Family of Infinite-State Queueing {MDP}s},
  author={Grosof, Isaac and Maguluri, Siva Theja and Srikant, R.},
  journal={Queueing Systems},
  volume={109},
  pages={22},
  year={2025},
  doi={10.1007/s11134-025-09949-y},
  url={https://arxiv.org/abs/2402.05274}
}

@article{murthy2024performance,
  title={Performance of {NPG} in Countable State-Space Average-Cost {RL}},
  author={Murthy, Yashaswini and Grosof, Isaac and Maguluri, Siva Theja and Srikant, R.},
  journal={arXiv preprint arXiv:2405.20467},
  year={2024},
  url={https://arxiv.org/abs/2405.20467}
}

@inproceedings{wu2026lyapunov,
  title={{L}yapunov-Based Sample Complexity Analysis for Weakly-Coupled {MDP}s (Extended Abstract)},
  author={Wu, Tianhao and Zurek, Matthew and Wang, Weina and Xie, Qiaomin},
  booktitle={Proceedings of the Thirty-Ninth Conference on Learning Theory},
  series={Proceedings of Machine Learning Research},
  volume={336},
  pages={6852--6857},
  year={2026},
  publisher={PMLR},
  url={https://proceedings.mlr.press/v336/tianhao26a.html}
}

@article{han2026probabilistic,
  title={Reinforcement Learning for Control with Probabilistic Stability Guarantee: A Finite-Sample Approach},
  author={Han, Minghao and Zhang, Lixian and Liu, Chenliang and Zhou, Zhipeng and Wang, Jun and Pan, Wei},
  journal={Automatica},
  volume={188},
  pages={112964},
  year={2026},
  doi={10.1016/j.automatica.2026.112964},
  url={https://doi.org/10.1016/j.automatica.2026.112964}
}

@article{mannor2004sample,
  title={The Sample Complexity of Exploration in the Multi-Armed Bandit Problem},
  author={Mannor, Shie and Tsitsiklis, John N.},
  journal={Journal of Machine Learning Research},
  volume={5},
  pages={623--648},
  year={2004},
  url={https://www.jmlr.org/papers/v5/mannor04b.html}
}

@article{baran1989network,
  title={Network reconfiguration in distribution systems for loss reduction and load balancing},
  author={Baran, Mesut E. and Wu, Felix F.},
  journal={IEEE Transactions on Power Delivery},
  volume={4},
  number={2},
  pages={1401--1407},
  year={1989},
  publisher={IEEE},
  doi={10.1109/61.25627}
}

@misc{matpower_case33bw,
  title={{CASE33BW}: Power flow data for 33 bus distribution system from {Baran} and {Wu}},
  author={{MATPOWER}},
  year={2016},
  howpublished={\url{https://matpower.org/docs/ref/matpower6.0/case33bw.html}},
  note={Accessed 2026-08-27}
}

@misc{openmeteo2026,
  title={{Open-Meteo Historical Weather API}},
  author={{Open-Meteo}},
  year={2026},
  howpublished={\url{https://open-meteo.com/en/docs/historical-weather-api}},
  note={Hourly temperature and solar radiation in Fresno, California, 2023--2024}
}

@inproceedings{maurer2009empirical,
  title={Empirical {B}ernstein Bounds and Sample Variance Penalization},
  author={Maurer, Andreas and Pontil, Massimiliano},
  booktitle={Proceedings of the 22nd Annual Conference on Learning Theory},
  pages={195--207},
  year={2009},
  url={https://arxiv.org/abs/0907.3740}
}

@inproceedings{lu2026distributional,
  title={Learning Chance-Constrained {MDPs} with {Bellman} Distributional Certificates},
  author={Lu, Chenbei and Yi, Hongyu},
  booktitle={Advances in Neural Information Processing Systems},
  year={2026},
  url={https://arxiv.org/abs/2609.30856}
}

@inproceedings{pmlr-v267-lu25j,
  title={Overcoming the Curse of Dimensionality in Reinforcement Learning Through Approximate Factorization},
  author={Lu, Chenbei and Shi, Laixi and Chen, Zaiwei and Wu, Chenye and Wierman, Adam},
  booktitle={Proceedings of the 42nd International Conference on Machine Learning},
  series={Proceedings of Machine Learning Research},
  volume={267},
  pages={40614--40664},
  year={2025},
  publisher={PMLR},
  url={https://proceedings.mlr.press/v267/lu25j.html}
}

@article{lu2024selfimproving,
  title={Self-Improving Online Storage Control for Stable Wind Power Commitment},
  author={Lu, Chenbei and Yi, Hongyu and Zhang, Jiahao and Wu, Chenye},
  journal={IEEE Transactions on Smart Grid},
  volume={15},
  number={4},
  pages={3666--3680},
  year={2024},
  doi={10.1109/TSG.2024.3350895}
}

@article{jiang2023robust,
  title={Robust Scheduling of Thermostatically Controlled Loads With Statistically Feasible Guarantees},
  author={Jiang, Wenqian and Lu, Chenbei and Wu, Chenye},
  journal={IEEE Transactions on Smart Grid},
  volume={14},
  number={5},
  pages={3561--3572},
  year={2023},
  doi={10.1109/TSG.2023.3238997}
}

@inproceedings{lu2027strictlyfeasible,
  title={A Minimax Theory for Strictly Feasible Reinforcement Learning in Factored {CMDPs}},
  author={Lu, Chenbei},
  booktitle={Proceedings of the {AAAI} Conference on Artificial Intelligence},
  year={2027},
  note={To appear},
  url={https://arxiv.org/abs/2612.09261}
}

\appendix
\crefalias{section}{appendix}

\clearpage
\section{Appendix Roadmap}
\label{app:roadmap}

\subsection{Reader's Guide}
\begin{itemize}[leftmargin=*,nosep]
\item \textbf{Upper bound (\ref{sec:proof-overview}--\ref{sec:allocation}).}
Appendix~\ref{sec:proof-overview} combines core approximation (\ref{app:lyapunov}), drift bounds (\ref{app:concentration}), planning (\ref{sec:empirical-planning}), Bellman error bounds (\ref{sec:shell-eval}), and sample counts (\ref{sec:allocation}).
\item \textbf{Lower bound (\ref{app:lower}).} Hard instances for performance learning and drift learning.
\item \textbf{Extensions and scope (\ref{app:modeling-examples}).} Reference sets, modeling examples, and reference-state assumptions.
\item \textbf{Experiments (\ref{app:experiments}).} The multi-shell MDP, stochastic queue, and voltage control.
\end{itemize}

\subsection{Notation}
\label{app:notation}
\begin{center}
\tabletype
\begin{tabularx}{\linewidth}{@{}lL@{}}
\toprule
Symbol & Meaning \\
\midrule
$\so,\aO$ & Reference state and fixed action at that state. \\
$W,R,\cK_R$ & Potential, core radius, and sublevel core $\{s:W(s)\le R\}$. \\
$c_W,\nu$ & Constant and exponent in the core count bound $|\cK_R|\le c_WR^\nu$. \\
$\alpha,\beta$ & Almost-sure expansion bound away from the reference and reference-row moment bound. \\
$\pi_{\rm stab},\zeta$ & Certified fallback and target drift margin. \\
$\kappa,\varepsilon,\delta$ & Stability slack, average-reward tolerance, and failure probability. \\
$\Pi_\zeta(M),\rho^\star_\zeta(M)$ & Stable policies sharing $\aO$ and their optimal average reward. \\
$n_\circ,n_{\rm mod}(s),n_{\rm stab}$ & Reference-row count, model count per action at $s$, and independent drift count per non-reference row. \\
$M_R,\widehat M_R$ & Projected core model and its empirical estimate. \\
\midrule
$\etain,\etaplan,\etaout$ & Drift margins for the LP, empirical model, and output: $(1-\kappa/2)\zeta$, $(1-3\kappa/4)\zeta$, and $(1-\kappa)\zeta$, respectively. \\
$H,\Lambda$ & Bound on the mean time for a feasible core policy to reach $\so$, and logarithmic confidence factor. \\
$\Uhat(s)$ & Action mixtures at $s$ that satisfy the estimated drift constraint at margin $\etain$. \\
$\cE_{\rm drift},\cE_{\rm model},\cE_{\rm B}$ & Events controlling the drift estimates, drift in the empirical model, and Bellman errors, respectively. \\
\bottomrule
\end{tabularx}
\end{center}

\section{Proof of Theorem~\ref{thm:upper}}
\label{sec:proof-overview}

We prove global stability under the true dynamics, bound the loss in average reward relative to the best $\zeta$-stable policy, and count the samples needed for both guarantees.

Write $K:=\cK_R$ for the core. The map $\Gamm$ sends exits from $K$ to $\so$ and leaves states in $K$ unchanged. The resulting projected MDP is $\MR$, its empirical model is $\Mhat$, and $\pihat$ is the empirical optimizer.

\par\smallskip\noindent
\begin{minipage}{\linewidth}
\hrule\smallskip
\textbf{Stability margins.} The benchmark has true margin $\zeta$. The LP tests drift at $\etain:=(1-\kappa/2)\zeta$, leaving half the slack for estimating drift. A further quarter allows for sampling error in the projected model, where the proof uses $\etaplan:=(1-3\kappa/4)\zeta$. The promised output margin $\etaout:=(1-\kappa)\zeta$ concerns the original MDP.

\smallskip\noindent
\textbf{Three events.} On $\cE_{\rm drift}$ the drift estimates retain every benchmark mixture and exclude mixtures without true margin $\etain$. The independent model batch gives $\cE_{\rm model}$, which transfers this margin to $\etaplan$ in the empirical core (Appendix~\ref{app:drift-events}). The Bellman event $\cE_{\rm B}$ uses the model samples and the learned feasible sets to control row errors for the empirical optimizer and a fixed comparator (Appendix~\ref{sec:bellman-conc}). We use these conclusions on the intersection $\cE:=\cE_{\rm drift}\cap\cE_{\rm model}\cap\cE_{\rm B}$.
\smallskip\hrule
\end{minipage}\par

\par\medskip
\noindent\textbf{Step 1: Choose the core and display the performance decomposition.}\par
\nopagebreak[4]
Choose the core radius
\begin{equation}
 R:=\ceil{
 C_R\frac{\beta}{\etain\eps}
 \left(1+\log\frac{e\beta}{\etain\eps}\right)
 },
 \label{eq:R-choice}
\end{equation}
with $C_R$ sufficiently large. Since $\etain\ge\zeta/2$, this gives $R=\widetilde O(\beta/(\zeta\eps))$. By the definition of the supremum, we can fix a comparator $\pi^\dagger\in\Pi_\zeta(M)$ with $\rho_M(\pi^\dagger)\ge\rho_\zeta^\star(M)-\eps/16$ before sampling. Write $\pi_R^\dagger$ for its restriction to $K$.

For any policy $\pi$ defined on $K$ or on the full state space, $T_R^{\rm stab}\pi$ follows $\pi$ on $K$ and the known stabilizing policy elsewhere. The algorithm returns $\widetilde\pi_R^{\rm stab}:=T_R^{\rm stab}\pihat$.

\begingroup\interlinepenalty=10000\interdisplaylinepenalty=10000\relax
Adding and subtracting the two projected-core rewards separates the approximation, transfer, and learning errors:
\begin{align}
 \rho_\zeta^\star(M)-\rho_M(\widetilde\pi_R^{\rm stab})
 &\le
 \frac{\eps}{16}
 +\underbrace{\rho_M(\pi^\dagger)-\rho_M(T_R^{\rm stab}\pi^\dagger)}_{\mathcal E_{\rm core}}
 \nonumber\\
 &\quad+
 \underbrace{\rho_M(T_R^{\rm stab}\pi^\dagger)-\rho_{\MR}(\pi_R^\dagger)
 +\rho_{\MR}(\pihat)-\rho_M(\widetilde\pi_R^{\rm stab})}_{\mathcal E_{\rm transfer}}
 \nonumber\\
 &\quad+
 \underbrace{\rho_{\MR}(\pi_R^\dagger)-\rho_{\MR}(\pihat)}_{\mathcal E_{\rm learn}}.
 \label{eq:upper-decomposition}
\end{align}
Steps 3 and 4 bound these three terms.
\endgroup

\par\medskip
\noindent\textbf{Step 2: Prove global stability.}\par
\nopagebreak[4]
On $\cE_{\rm drift}$, the LP retains $\pi_R^\dagger$ and admits only policies with true margin at least $\etain$ at every non-reference core state (Appendix~\ref{app:drift-events}). Outside the core the output follows the $\zeta$-stable policy $\pi_{\rm stab}$. Thus its global margin in the original MDP is at least $\etain$, which implies the requested $\etaout$. On $\cE_{\rm drift}\cap\cE_{\rm model}$, each feasible policy also has margin at least $\etaplan$ in the empirical projected model. This last bound justifies planning in $\Mhat$ (\Cref{sec:empirical-planning}).

\par\medskip
\noindent\textbf{Step 3: Bound the finite-core and transfer errors.}\par
\nopagebreak[4]
Both comparisons require drift under the original kernel, before projection. The comparator and fallback have true margin $\zeta$, and the soundness bound in Appendix~\ref{app:drift-events}, equation~\eqref{eq:soundness}, gives $\pihat$ true in-core margin $\etain$. We apply the two bounds of \Cref{lem:core-transfer} separately. Its core-replacement bound \eqref{eq:global-core-transfer} controls $\mathcal E_{\rm core}$ with margins $(\zeta,\zeta)$. Its projected-core bound \eqref{eq:projected-core-transfer} controls $\mathcal E_{\rm transfer}$ with margins $(\zeta,\zeta)$ for the comparator and $(\etain,\zeta)$ for the output. Increasing $C_R$ if necessary ensures
\begin{align*}
 C\frac{\beta(1+\log R)}{R}
 \left(\frac1{\etain}+\frac1\zeta\right)
 \le\frac\eps8.
\end{align*}
In \eqref{eq:upper-decomposition}, the comparator slack contributes at most $\eps/16$ and one core replacement gives $\mathcal E_{\rm core}\le\eps/8$. The comparator and output each incur at most $\eps/8$ in transfer error, so $\mathcal E_{\rm transfer}\le\eps/4$.

\par\medskip
\noindent\textbf{Step 4: Bound the finite-core learning error.}\par
\nopagebreak[4]
Set $\eps_{\rm pl}:=\eps/16$. On $\cE$, the shell-weighted bound (\Cref{thm:shell-evaluation}) and the allocation in Appendix~\ref{app:allocation-confidence} give evaluation error at most $\eps_{\rm pl}$ for each of $\pihat$ and $\pi_R^\dagger$. Since the comparator is empirically feasible and $\pihat$ is empirically optimal, the two evaluation errors give $\mathcal E_{\rm learn}\le 2\eps_{\rm pl}=\eps/8$.

\par\medskip
\noindent\textbf{Step 5: Combine the bounds and count samples.}\par
\nopagebreak[4]
Take $\delta_{\rm drift}=\delta_{\rm model}=\delta_{\rm B}:=\delta/4$. The confidence choice \eqref{eq:self-consistent-log} in Appendix~\ref{app:allocation-confidence} bounds each failure probability by $\delta/4$. A union bound gives $\PP(\cE)\ge1-3\delta/4\ge1-\delta$, without requiring independence of the Bellman event. On $\cE$, Step~2 gives global stability. Substituting Steps~3 and~4 into the reward decomposition \eqref{eq:upper-decomposition} of Step~1 gives
\begin{align*}
 \rho_\zeta^\star(M)-\rho_M(\widetilde\pi_R^{\rm stab})
 \le \frac{\eps}{16}+\frac{\eps}{8}+\frac{\eps}{4}+\frac{\eps}{8}<\eps.
\end{align*}
Finally, the sample counts in \Cref{lem:perf-count,lem:stab-count} give the two terms in the rate \eqref{eq:upper-rate} of \Cref{thm:upper}.\hfill$\square$

\section{Occupancy Concentration and Finite-Core Approximation}
\label{app:lyapunov}

This section proves the structural facts used in Step 3 of the upper bound. Negative Lyapunov drift controls return times and the probability of leaving a Lyapunov core. Standard regenerative arguments then give occupancy concentration and the finite-core approximation bounds.

\begin{remark}[Reference-state separation]
Since $W\ge1$, the drift condition implies $W(s)\ge1/(1-\zeta)>1$ for every $s\ne\so$. Thus the singleton reference state is separated on the potential scale. \Cref{prop:reference-set-drift} gives the analogous guarantee for a reference set.
\end{remark}

\begin{lemma}[Geometric-drift return moments]
\label{lem:return}
Let $(\cF_t)_{t\ge0}$ be the natural filtration of the controlled process, and suppose a possibly history-dependent controller satisfies $\EE[W(S_{t+1})\mid\cF_t]\le(1-\eta)W(S_t)$ for some $\eta\in(0,1)$ whenever $S_t\ne s_\circ$. Let $\tau_\circ=\inf\{t\ge0:S_t=s_\circ\}$. There is a universal constant $C$ such that, for every initial state $x$,
\begin{align*}
\PP_x(\tau_\circ>t)\le \min\{1,W(x)(1-\eta)^t\},\qquad
\EE_x\tau_\circ \le C\frac{1+\log W(x)}{\eta},\qquad
\EE_x\tau_\circ^2 \le C\frac{(1+\log W(x))^2}{\eta^2}.
\end{align*}
\end{lemma}

\begin{proof}
For the process killed at $s_\circ$, induction gives $\EE_x[W(S_t)\one\{\tau_\circ>t\}]\le(1-\eta)^tW(x)$. Since $W\ge1$, this proves the tail bound. Summing the tail before and after $t_0=\lceil\log W(x)/[-\log(1-\eta)]\rceil$ gives the first moment. Applying the same split to $\EE\tau_\circ^2=\sum_{t\ge0}(2t+1)\PP(\tau_\circ>t)$ gives the second.
\end{proof}

\begin{lemma}[Reference-state transition and weighted overshoot]
\label{lem:overshoot}
Let a regenerative cycle start at $s_\circ$, take the fixed reference action, and end at $\tau_\circ^+=\inf\{t\ge1:S_t=s_\circ\}$. Define $\sigma_R=\inf\{t\ge1:W(S_t)>R\}$ and $E_R=\{\sigma_R<\tau_\circ^+\}$. If the reference row satisfies $\EE[W(S_1)\mid S_0=\so,A_0=\aO]\le \beta$ and the controller used before $\sigma_R\wedge\tau_\circ^+$ has nonpositive $W$ drift, then
\begin{align*}
\PP_{s_\circ}(E_R)&\le\frac{\beta-1}{R-1},
\qquad
\EE_{s_\circ}[W(S_{\sigma_R})\one_{E_R}]\le \beta,
\\
\EE_{s_\circ}[(1+\log W(S_{\sigma_R}))\one_{E_R}]
&\le\frac{\beta(1+\log R)}{R},
\qquad R\ge e.
\end{align*}
\end{lemma}

\begingroup
\begin{proof}
Condition on the first state $S_1=x$ after the reference action. Restart the clock there and write $X_0=x$. Define $\widehat\sigma:=\inf\{t\ge0:W(X_t)>R\}$, $\widehat\tau:=\inf\{t\ge0:X_t=\so\}$, and $\theta_n:=(\widehat\sigma\wedge\widehat\tau)\wedge n$. This convention includes an immediate exit on the reference transition and an immediate return when $x=\so$.

The stopped potential is a nonnegative supermartingale. On an exit before return, its limit is the exit potential; on every other path, its liminf is at least one, even if neither stopping time is finite. Optional stopping followed by Fatou's lemma therefore gives
\begin{align*}
 W(x)&\ge\EE_x\!\left[\liminf_{n\to\infty}W(X_{\theta_n})\right]\\
 &\ge\EE_x[W(X_{\widehat\sigma})\one_{\{\widehat\sigma<\widehat\tau\}}]
       +1-\PP_x(\widehat\sigma<\widehat\tau).
\end{align*}
Since the exit potential exceeds $R$, we obtain $1+(R-1)\PP_x(\widehat\sigma<\widehat\tau)\le W(x)$. Averaging over the reference transition proves the first bound; dropping the nonnegative complement term proves the weighted-overshoot bound. Finally, $(1+\log w)/w$ decreases for $w\ge1$, so $1+\log W(S_{\sigma_R})\le[(1+\log R)/R]W(S_{\sigma_R})$ on $E_R$. Taking expectations proves the final bound.
\end{proof}
\endgroup

\begin{lemma}[Renewal-reward representation]
\label{lem:renewal-reward}
For any $\eta\in(0,1)$ and $\pi\in\Pi_\eta(M)$, including the switching policies returned by \Sarl, the cycles between successive visits to $s_\circ$ are i.i.d. and have finite mean length. Let $G$ and $T$ be the total reward and length of one reference-to-reference cycle, and write $r_\pi(s):=\sum_{a\in\cA}\pi(a\mid s)r(s,a)$. The cycles induce a unique long-run state occupancy $d_M^\pi$ satisfying $\sum_s d_M^\pi(s)W(s)<\infty$. {For every initial distribution, the average of the state distributions converges to $d_M^\pi$, which coincides with the unique stationary distribution induced by $\pi$.} Moreover, for every initial distribution $\mu$,
\begin{equation}
\rho_M^\mu(\pi)=\rho_M(\pi)
:=\frac{\EE G}{\EE T}
=\sum_{s\in\cS}d_M^\pi(s)r_\pi(s).
\label{eq:renewal-reward}
\end{equation}
The same conclusions hold for every projected core MDP on $\cK_R$.
\end{lemma}

\begin{proof}
The fixed reference action and the strong Markov property make successive reference-to-reference cycles i.i.d. By \Cref{lem:return}, their mean length is finite because $1+\log w\le1+w$ and the reference-row moment is at most $\beta$. The killed drift recursion also gives
\begin{align*}
\EE_x\!\left[\sum_{t=0}^{\tau_\circ-1}W(S_t)\right]
\le \sum_{t\ge0}(1-\eta)^tW(x)=\frac{W(x)}{\eta}.
\end{align*}
Thus one cycle has finite expected reward, length, and $W$-occupation. The standard renewal-reward theorem for regenerative Markov chains \citep{meyn2009markov} gives \eqref{eq:renewal-reward}, the invariant occupancy $d_M^\pi$, and its finite $W$ moment. The initial segment before the first visit to $s_\circ$ is almost surely finite by \Cref{lem:return}, so it does not affect the long-run average. Applying the same argument to state-indicator rewards gives the claimed Ces\`aro convergence and uniqueness. The projected core MDP has the same regenerative structure.
\end{proof}

\subsection{Proof of Theorem~\ref{thm:bellman-occupancy}}

By \Cref{lem:renewal-reward}, the stable policy admits a long-run state occupancy $d=d_M^\pi$ with finite $W$ moment and $\rho_M(\pi)=\sum_s d(s)r_\pi(s)$. Let $\bar W:=\sum_s d(s)W(s)$. Because $\bar W<\infty$, invariance may be integrated against $W$. The reference-row moment bound, $W(\so)=1$, and the $\zeta$-drift condition then give
\begin{align*}
\bar W
\le
\beta d(\so)
+(1-\zeta)\sum_{s\ne\so}d(s)W(s)
=
(1-\zeta)\bar W+d(\so)(\beta-1+\zeta)
\le
(1-\zeta)\bar W+\beta-1+\zeta.
\end{align*}
{Thus $\bar W\le(\beta-1+\zeta)/\zeta$. Since $W(s)>R$ on $\cS\setminus\cK_R$, Markov's inequality gives
\begin{align*}
d(\cS\setminus\cK_R)
\le \frac{\beta-1+\zeta}{\zeta R}
\le \frac{\beta}{\zeta R},
\end{align*}
where the final inequality uses $\beta\ge1$ and $\zeta\le1$. This proves \Cref{thm:bellman-occupancy}.}\hfill$\square$

\subsection{Proof of Proposition~\ref{prop:core-policy-approx} and Projected-Core Transfer}

Both comparisons use the same regenerative coupling, so we state them together.

\begingroup
\begin{lemma}[Core replacement and projected-core transfer]
\label{lem:core-transfer}
Let $R\ge e$, let $\eta_{\rm stab}>0$, and suppose all policies use the fixed reference action. First, let $\pi$ have margin $\eta_\pi>0$ in $M$, and let $T_R^{\rm stab}\pi$ use $\pi$ on $\cK_R$ and an $\eta_{\rm stab}$-stable policy outside it. Second, for $\eta_{\rm core}>0$, let $\pi_R$ satisfy $\sum_a\pi_R(a\mid s)\sum_x P(x\mid s,a)W(x)\le(1-\eta_{\rm core})W(s)$ for every $s\in\cK_R\setminus\{\so\}$, where $P$ is the original, unprojected kernel. Let $M_R$ map exits to $\so$, and let $\widetilde\pi_R^{\rm stab}$ extend $\pi_R$ by the $\eta_{\rm stab}$-stable fallback outside the core. For a universal constant $C$,
\begin{align}
|\rho_M(\pi)-\rho_M(T_R^{\rm stab}\pi)|
&\le C\frac{\beta(1+\log R)}{R}
\left(\frac1{\eta_\pi}+\frac1{\eta_{\rm stab}}\right),
\label{eq:global-core-transfer}\\
|\rho_{M_R}(\pi_R)-\rho_M(\widetilde\pi_R^{\rm stab})|
&\le C\frac{\beta(1+\log R)}{R}
\left(\frac1{\eta_{\rm core}}+\frac1{\eta_{\rm stab}}\right).
\label{eq:projected-core-transfer}
\end{align}
\end{lemma}

\begin{proof}
Let $C_{\rm ret}$ be the universal first-moment constant in \Cref{lem:return}, and write $b_{\rm exit}:=\beta(1+\log R)/R$. All comparisons begin at $\so$ with the same fixed action. Couple the two paths identically until their first core exit or reference return. Thus their rewards and lengths agree before that stopping time.

For the first comparison, $\pi$ has global margin $\eta_\pi$, while its switching modification has global margin $m_1:=\min\{\eta_\pi,\eta_{\rm stab}\}$. The latter condition remains valid after every re-entry into the core. Conditional on an exit state $X$, their remaining expected return times are at most $C_{\rm ret}(1+\log W(X))/\eta_\pi$ and $C_{\rm ret}(1+\log W(X))/m_1$. Before exit, original-kernel drift is nonpositive, so \Cref{lem:overshoot} bounds $\EE[(1+\log W(X))\one_{E_R}]$ by $b_{\rm exit}$. The two remaining path lengths dominate both the absolute cycle-length difference and the absolute cycle-reward difference. Consequently, each discrepancy has expectation at most
\begin{align*}
 C_{\rm ret}b_{\rm exit}\left(\frac1{\eta_\pi}+\frac1{m_1}\right)
 \le 2C_{\rm ret}b_{\rm exit}\left(\frac1{\eta_\pi}+\frac1{\eta_{\rm stab}}\right).
\end{align*}

For the second comparison, the original-kernel hypothesis gives the switching extension global margin $m_2:=\min\{\eta_{\rm core},\eta_{\rm stab}\}$. On $E_R$, the projected cycle ends at $\sigma_R$, while the actual cycle continues from $X$ until the next true reference return. This entire remaining segment, including repeated core re-entry and exit, is controlled by \Cref{lem:return}. Original-kernel drift before exit also gives the same overshoot bound. Therefore both expected absolute cycle discrepancies are at most $C_{\rm ret}b_{\rm exit}/m_2\le C_{\rm ret}b_{\rm exit}(1/\eta_{\rm core}+1/\eta_{\rm stab})$. Original drift implies projected drift because projection only decreases $W$; the reverse implication is not used.

Finally, for either pair of cycle reward-length variables $(G,T)$ and $(\widetilde G,\widetilde T)$, we have $0\le G\le T$, $0\le\widetilde G\le\widetilde T$, and $\EE T,\EE\widetilde T\ge1$. Consequently,
\begin{align*}
\left|\frac{\EE G}{\EE T}-\frac{\EE\widetilde G}{\EE\widetilde T}\right|
\le |\EE G-\EE\widetilde G|+|\EE T-\EE\widetilde T|,
\end{align*}
which proves both comparisons with $C=4C_{\rm ret}$.
\end{proof}

Taking $\eta_\pi=\eta_{\rm stab}=\zeta$ in \eqref{eq:global-core-transfer} proves \Cref{prop:core-policy-approx}. Stability is preserved because both policies have margin at least $\zeta$.

\paragraph{Original-kernel drift in the four applications.}
The following table lists every use of \Cref{lem:core-transfer}. Both margins in each row concern the original kernel $P$; the second is the outside fallback margin.
\begin{center}
\tabletype
\begin{tabularx}{\linewidth}{@{}l l L@{}}
\toprule
Application & Margins & Source of original drift \\
\midrule
\Cref{prop:core-policy-approx} & $(\zeta,\zeta)$ & Definition of the comparator and known fallback. \\
Upper proof: $\mathcal E_{\rm core}$ & $(\zeta,\zeta)$ & Global drift of $\pi^\dagger$ and $\pi_{\rm stab}$. \\
Comparator transfer & $(\zeta,\zeta)$ & Restriction of $\pi^\dagger$ retains its original-kernel drift. \\
Output transfer & $(\etain,\zeta)$ & On $\cE_{\rm drift}$, \eqref{eq:soundness} in Appendix~\ref{app:drift-events} bounds drift before projection. \\
\bottomrule
\end{tabularx}
\end{center}
The first two rows use \eqref{eq:global-core-transfer}, and the last two use \eqref{eq:projected-core-transfer}. Since $\etain=(1-\kappa/2)\zeta\ge\zeta/2$, the latter transfer factor is at most $3/\zeta$. The existing drift batch and radius order suffice for the rates in \Cref{thm:upper}.

\paragraph{Why projected drift is insufficient.}
A three-state example shows why the drift condition must hold in the original MDP. For $R\ge4$, let $W(\so)=1$, $W(u)=R$, and $W(v)=2R$. The fixed reference row enters $u$ with probability $p=1/(R-1)$ and otherwise stays at $\so$, so its moment is always $\beta=2$. At $u$, a safe action returns to $\so$ and a risky action moves to $v$. The stabilizing policy uses the safe action at $u$ and returns from $v$ to $u$, giving it margin $1/2$. All non-reference movements satisfy $\alpha=2$.

Consider the policy that always chooses the risky action at $u$ and uses the stabilizing policy outside $\cK_R=\{\so,u\}$. Projecting $u\to v$ to $u\to\so$ gives the risky action a normalized next-state potential of $1/R\le1/2$. In the original MDP, however, the process eventually reaches $u$ and then alternates between $u$ and $v$. With reward one at $v$ and zero elsewhere, the original average reward is $1/2$ and the projected average reward is zero. The gap is $1/2$ for every $R\ge4$, so projected drift alone cannot give a uniform reward bound that vanishes as the core grows.

By contrast, enforcing drift with margin $1/2$ in the original MDP requires the probability $\theta$ of the risky action to satisfy $\theta\le(1/2-1/R)/(2-1/R)$. Then $\EE_u\tau_\circ=(1+\theta)/(1-\theta)$ and $\EE_v\tau_\circ=2/(1-\theta)$, so repeated exits and re-entries have finite expected total length. For the reward choice above, the gap increases with $\theta$ and attains its feasible maximum $(R-2)/(3R^2+2R-4)\le1/(3R)$ at the upper endpoint.
\endgroup

\section{Drift Learning and Global Stability}
\label{app:concentration}

This section proves the drift guarantees used in Step 2 of the upper bound.

\subsection{Empirical Bernstein Bounds for Drift}
We use the standard empirical-Bernstein inequality \citep{maurer2009empirical}: if $Y_1,\ldots,Y_n\in[0,\alpha]$ have mean $m$, empirical mean $\widehat m$, and empirical variance $\widehat v$, then
\begin{align*}
U_n:=\min\!\left\{\alpha,\widehat m+\sqrt{\frac{2\widehat v\ell}{n}}+\frac{7\alpha\ell}{3(n-1)}\right\}
\end{align*}
satisfies, with probability at least $1-3e^{-\ell}$,
\begin{align*}
m\le U_n\le m+c_B\left(\sqrt{\frac{m(\alpha-m)\ell}{n}}+\frac{\alpha\ell}{n}\right)
\end{align*}
for a universal constant $c_B$. We only need to transfer this scalar bound to randomized action mixtures.

\pagebreak[2]
\begin{lemma}[Drift confidence bounds for randomized policies]
\label{lem:drift-cert}
Fix margins $0<\eta<\zeta<1$ and a confidence level $\delta\in(0,1)$, and define $\widehat\cU_\eta(s):=\{\theta\in\DeltaA:\sum_{a\in\cA}\theta_a\overline m(s,a)\le1-\eta\}$. Let $N_R$ be the number of queried non-reference states and set $\ell=\log(12|\cA|\,N_R/\delta)$. There is a universal constant $C_{\rm stab}$ such that, if every queried non-reference row is sampled $n_{\rm stab}\ge C_{\rm stab}(\alpha-1+\zeta)\ell/(\zeta-\eta)^2$ times, then one can construct upper confidence bounds $\overline m(s,a)$ such that, with probability at least $1-\delta/4$, simultaneously for every queried non-reference state $s$: every $\theta\in\widehat\cU_\eta(s)$ satisfies the true $\eta$-drift inequality, and every action-probability vector $\theta$ satisfying the true $\zeta$-drift inequality belongs to $\widehat\cU_\eta(s)$.
\end{lemma}

\begin{proof}
For a fixed state $s$, write $m_a=\EE_{S'\sim P(\cdot\mid s,a)}[W(S')]/W(s)$ and construct $\overline m(s,a)=U_a$ from the empirical-Bernstein bound above using $Y=W(S')/W(s)\in[0,\alpha]$. A union bound gives $m_a\le U_a$ for all queried rows and actions, and
\begin{align*}
0\le e_a:=U_a-m_a
\le c_B\left(\sqrt{m_a(\alpha-m_a)u}+\alpha u\right),
\qquad u:=\ell/n_{\rm stab}.
\end{align*}
Soundness is immediate: if $\sum_a\theta_aU_a\le1-\eta$, then $\sum_a\theta_am_a\le1-\eta$.

For retention, fix $\theta$ such that $\bar m:=\sum_a\theta_am_a\le1-\zeta$, put $\Delta_\eta:=\zeta-\eta$, $d:=1-\eta-\bar m\ge\Delta_\eta$, and $c:=\alpha-1+\zeta$. Cauchy--Schwarz gives $\sum_a\theta_a\sqrt{m_a(\alpha-m_a)}\le\sqrt{\bar m(\alpha-\bar m)}$. Since $\bar m=1-\eta-d$, we have $\bar m(\alpha-\bar m)\le c+d$, and $\Delta_\eta^2(c+d)/c\le d^2+\Delta_\eta d\le2d^2$. If $u\le c_0\Delta_\eta^2/c$ for a sufficiently small universal $c_0$, averaging the confidence widths over $\theta$ gives $\sum_a\theta_ae_a\le d$. Therefore $\sum_a\theta_aU_a\le1-\eta$, which proves retention.
\end{proof}

\subsection{Simultaneous Drift Events}
\label{app:drift-events}

Let $\Lambda\ge1$, define $m(s,a):=\EE[W(S')\mid s,a]/W(s)$, and let $\mU(s,a)$ be the empirical-Bernstein upper bound computed from the independent drift batch. Set $\Uhat(s):=\{\theta\in\DeltaA:\sum_a\theta_a\mU(s,a)\le1-\etain\}$. The first line below specifies the sample size. On an event $\cE_{\rm drift}$ of probability at least $1-\delta_{\rm drift}$, the remaining two lines hold at every queried state:
\begin{align}
 \Lambda\ge \log\frac{12|\cA|\,|K|}{\delta_{\rm drift}},
 &\qquad
 n_{\rm stab}:=
 \ceil{16C_{\rm stab}\frac{(\alpha-1+\zeta)\Lambda}{\kappa^2\zeta^2}},
 \label{eq:nstab}\\
 \theta\in\Uhat(s)&\Longrightarrow
 \sum_{a\in\cA}\theta_am(s,a)\le1-\etain,
 \label{eq:soundness}\\
 \sum_{a\in\cA}\theta_am(s,a)\le1-\zeta
 &\Longrightarrow \theta\in\Uhat(s).
 \label{eq:retention}
\end{align}
This follows from \Cref{lem:drift-cert} with $(\eta,\zeta)=(\etain,\zeta)$ because $\zeta-\etain=\kappa\zeta/2$.

For the independent model batch, define its projected normalized potential as $\widehat m_{\rm mod}(s,a):=W(s)^{-1}\sum_{x\in K}\widehat P(x\mid s,a)W(x)$.
Because projection maps every out-of-core next state to $\so$, $\widehat m_{\rm mod}(s,a)$ is no larger than the empirical mean of $W(S'_{s,a,i})/W(s)$ in the model batch.
Applying \Cref{lem:drift-cert} again, now with margins $(\etaplan,\etain)$, gives an independent event $\cE_{\rm model}$ of probability at least $1-\delta_{\rm model}$ on which
\begin{equation}
 \sum_{a\in\cA}\theta_a m(s,a)\le1-\etain
 \quad\Longrightarrow\quad
 \sum_{a\in\cA}\theta_a\widehat m_{\rm mod}(s,a)
 \le1-\etaplan.
 \label{eq:model-drift-transfer}
\end{equation}
Write $n(s):=n_{\rm mod}(s)$ for the model-batch size at state $s$. The implication holds simultaneously at all non-reference core states if $n(s)\ge n_{\rm stab}$ at those states and $\Lambda\ge\log(12|\cA||K|/\delta_{\rm model})$. Indeed, $\etain-\etaplan=\kappa\zeta/4$, and the projection can only decrease the empirical potential.

On $\cE_{\rm drift}$, every $\Uhat(s)$ contains the true $\zeta$-stable mixture selected by $\pi_{\rm stab}$, every mixture in $\Uhat(s)$ has true margin $\etain$, and every true $\zeta$-stable comparator is retained. On $\cE_{\rm drift}\cap\cE_{\rm model}$, \eqref{eq:model-drift-transfer} also gives
\begin{equation}
 \sum_{a\in\cA}\theta_a\widehat m_{\rm mod}(s,a)
 \le1-\etaplan,
 \qquad \forall\theta\in\Uhat(s).
 \label{eq:emp-drift}
\end{equation}
Let $\tau_\circ:=\inf\{t\ge0:S_t=\so\}$ and set $H:=C_H(1+\log R)/\etaplan$ for a sufficiently large universal $C_H$. Applying \Cref{lem:return} to the empirical projected core MDP using \cref{eq:emp-drift} and to the projected core MDP using \cref{eq:soundness} gives
\begin{equation}
  \sup_{x\in K}\sup_{\pi\ \mathrm{feasible}}
  \E_x^\pi\tau_\circ\le H,
  \qquad
  \sup_{x\in K}\sup_{\pi\ \mathrm{feasible}}
  \E_x^\pi\tau_\circ^2\le H^2.
  \label{eq:return-H}
\end{equation}
The bound applies to empirically feasible policies in $\Mhat$ and to policies with true margin $\etain$ in $\MR$. Since $\etaplan\ge\zeta/4$, we use $H=\widetilde O(\zeta^{-1})$ throughout.

\section{Constrained Average-Reward Planning}\label{sec:empirical-planning}

The empirical core is a finite constrained average-reward MDP. On $\cE_{\rm drift}\cap\cE_{\rm model}$, every feasible policy returns to $\so$ with the uniform moment bound \eqref{eq:return-H}. The model is therefore regenerative and unichain. Standard finite-MDP and constrained-MDP results imply that the occupation-measure LP in \eqref{eq:main-occupation-lp} attains the optimal average reward and admits a stationary optimizer \citep{puterman1994markov,altman1999constrained}. We record only the canonical bias properties needed for the statistical proof.

For $s\ne\so$ and $\theta\in\Uhat(s)$, write $\widehat r(s,\theta):=\sum_a\theta_a\widehat r(s,a)$ and $\widehat P_s^\theta:=\sum_a\theta_a\widehat P_{s,a}$. The action at $\so$ is fixed.

\begin{theorem}[Canonical constrained average-reward solution]\label{thm:canonical-planning}
On $\cE_{\rm drift}\cap\cE_{\rm model}$, let $\rhohat$ be the optimum of \eqref{eq:main-occupation-lp}. The empirically feasible optimizer $\pihat$ recovered from the LP and a normalized bias $\hhat$ satisfy
\begin{align}
 \hhat(\so)&=0,
 \qquad \norm{\hhat}_\infty\le H,
 \label{eq:canonical-bias}\\
 \rhohat+\hhat(s)
 &=\max_{\theta\in\Uhat(s)}
 \left\{\widehat r(s,\theta)+\widehat P_s^\theta\hhat\right\},
 &&s\ne\so,
 \label{eq:acoe-nonreference}\\
 \rhohat
 &=\widehat r(\so,\aO)
 +\sum_{x\in K}\widehat P(x\mid\so,\aO)\hhat(x).
 \label{eq:acoe-reference}\\
  \rhohat+\hhat
  &=\widehat r^{\pihat}+\widehat P^{\pihat}\hhat.
  \label{eq:poisson-opt}
\end{align}
Here $\pihat$ uses the fixed reference action and selects a maximizing mixture in \cref{eq:acoe-nonreference} at every other state. It maximizes average reward in $\Mhat$ over all empirically feasible policies.

With a fixed lexicographic tie-breaking rule, $(\rhohat,\hhat,\pihat)$ is a Borel measurable function of the data.
\end{theorem}

\begin{proof}
The occupation-measure LP has the same optimum as the finite constrained MDP \citep{puterman1994markov,altman1999constrained}. By \eqref{eq:return-H}, every feasible policy is proper for the problem stopped at $\so$. Its optimality equations give \cref{eq:acoe-nonreference,eq:acoe-reference} \citep{bertsekas2012dynamic}. At fixed $\rhohat$, \eqref{eq:emp-drift} makes the stopped operator a $(1-\etaplan)$-contraction in $\norm{\cdot}_W$, so \eqref{eq:acoe-nonreference} with $\hhat(\so)=0$ uniquely determines $\hhat$. The normalized bias is the optimal expected centered reward up to that visit, so $\norm{\hhat}_\infty\le H$.

To recover the policy, write $\widehat d(s)=\sum_a\widehat x^\star(s,a)$. At each state with $\widehat d(s)>0$, the LP constraints make $\theta_s(a)=\widehat x^\star(s,a)/\widehat d(s)$ a feasible mixture. Its Bellman residual $b(s)=\rhohat+\hhat(s)-\sum_a\theta_s(a)(\widehat r(s,a)+\widehat P_{s,a}\hhat)$ is nonnegative by the optimality equations. Flow balance and normalization give
\begin{align*}
  \sum_{s:\widehat d(s)>0}\widehat d(s)b(s)
  =\rhohat-\sum_{s,a}\widehat x^\star(s,a)\widehat r(s,a)=0.
\end{align*}
Thus every positive-occupancy mixture attains Bellman equality. At zero occupancy, choose a feasible maximizing mixture, using $\aO$ at $\so$. This yields \cref{eq:poisson-opt} at every state.

The empirical parameters are Borel functions of the data. The stopped value defining $\hhat$ is a limit of finite-horizon values, and fixed lexicographic selection on the optimal LP face and on the maximizing mixture faces gives a Borel policy.
\end{proof}

\begin{lemma}[Canonical bias for a fixed retained comparator]\label{lem:fixed-bias}
Let $\pi^\dagger$ be a policy whose restriction to $K$ is empirically feasible. Its empirical average reward and normalized bias satisfy
\begin{align}
 \widehat\rho^{\dagger}
 &:=\rho_{\Mhat}(\pi^\dagger),
 \notag\\
 \widehat h^{\dagger}(\so)&:=0,
 \notag\\
 \widehat h^{\dagger}(x)
 &:=\E_x^{\Mhat,\pi^\dagger}
 \sum_{t=0}^{\tau_\circ-1}
 \left(\widehat r^{\pi^\dagger}(S_t)-\widehat\rho^{\dagger}\right),
 \quad x\ne\so.
 \label{eq:fixed-bias}\\
 \norm{\widehat h^{\dagger}}_\infty&\le H,
 \nonumber\\
 \widehat\rho^{\dagger}+\widehat h^{\dagger}
 &=\widehat r^{\pi^\dagger}
 +\widehat P^{\pi^\dagger}\widehat h^{\dagger}.
 \notag
\end{align}
For a fixed model-dependent but sample-independent comparator $\pi^\dagger$, the pair $(\widehat\rho^{\dagger},\widehat h^{\dagger})$ is Borel measurable in the samples.
\end{lemma}

\begin{proof}
Uniform properness gives the bound and makes the regenerative ratio finite.  The first-step decomposition before hitting $\so$ proves the non-reference Poisson equations.  The reference-state equation is the identity $\E[G-\widehat\rho^{\dagger}T]=0$ for one regenerative cycle.  Measurability follows by the same finite-horizon limit argument as in \cref{thm:canonical-planning}, now without maximization.
\end{proof}

\section{Shell-Weighted Plug-In Evaluation}\label{sec:shell-eval}

This section proves the finite-core evaluation bound used in Step 4 of the upper-bound proof. The main difficulty is that the empirical bias functions of $\pihat$ and $\pi^\dagger$ use the same model samples whose error we want to bound. We therefore cannot apply concentration directly to these random functions.

Leaving out one state's samples lets us apply Bernstein's inequality to its transition rows. We then use the average-reward identity to weight each row's error by its occupancy and sum the errors across shells (\Cref{thm:shell-evaluation}).

\subsection{Step 1: Statewise Leave-One-Out Representation}\label{sec:loo}

The first step removes this dependence one state at a time. We omit every action row at the chosen state because the feasible action mixture can depend on all of them. The remaining model determines the bias up to two scalar boundary parameters: the bias at the omitted state and the empirical average reward.

For a non-reference state $s$, let $\cF_{-s}$ contain all drift samples and all model samples except the $|\cA|$ batches at $(s,a)$, $a\in\Aset$. At the reference state, $\cF_{-\circ}$ excludes only the reference-row model batch. Any function measurable with respect to these sigma-fields is independent of the omitted samples.

We also need a local feasibility event. For each non-reference state $x$, let $\cH_x$ be the event that $\Uhat(x)$ is nonempty and $\sum_a\theta_a\widehat m_{\rm mod}(x,a)\le1-\etaplan$ for every $\theta\in\Uhat(x)$. The event uses only the data at $x$ and ensures the return-time bounds needed below.

\paragraph{Leave-one-out value functions.}

Fix $s\ne\so$, a boundary value $u\in[-H,H]$, and an average-reward parameter $\lambda\in[0,1]$. Let $D_s:=\{s,\so\}$ and stop the process at $\tau_{D_s}:=\inf\{t\ge0:S_t\in D_s\}$. On the event $\bigcap_{x\in K\setminus D_s}\cH_x$, define
\begin{align*}
 G^{\star}_{s,u,\lambda}(x):=
 \sup_\pi\E_x\left[
 \sum_{t=0}^{\tau_{D_s}-1}
 (\widehat r(S_t,A_t)-\lambda)
 +u\one\{S_{\tau_{D_s}}=s\}
 \right].
\end{align*}
This stopped problem uses only rows and feasible sets outside $D_s$. Set $G^{\star}_{s,u,\lambda}(s)=u$ and $G^{\star}_{s,u,\lambda}(\so)=0$. When the event fails, set the function to zero. The resulting function is $\cF_{-s}$-measurable.

For the fixed comparator, define $G^{\dagger}_{s,u,\lambda}$ by evaluating the same stopped problem under $\pi^\dagger$. We use this definition when $\cH_x$ holds and $\pi^\dagger(\cdot\mid x)\in\Uhat(x)$ for every $x\in K\setminus D_s$. Otherwise, set the function to zero.

The reference state needs no boundary value. For $\lambda\in[0,1]$, define on the event $\bigcap_{x\in K\setminus\{\so\}}\cH_x$
\begin{align*}
 G^{\star}_{\circ,\lambda}(x):=
 \sup_\pi\E_x\sum_{t=0}^{\tau_\circ-1}
 (\widehat r(S_t,A_t)-\lambda),
 \qquad G^{\star}_{\circ,\lambda}(\so)=0,
\end{align*}
Define $G^{\dagger}_{\circ,\lambda}$ in the same way for the fixed comparator when it is feasible at every non-reference state. Set both functions to zero outside their defining events. Neither function uses the reference-row samples, so both are $\cF_{-\circ}$-measurable.

\begin{lemma}[Statewise leave-one-out representation]\label{lem:loo-representation}
On $\cE_{\rm drift}\cap\cE_{\rm model}$, the leave-one-out values recover the empirical biases. For every non-reference state $s$,
\begin{align}
 \hhat&=G^{\star}_{s,\hhat(s),\rhohat},
 \label{eq:loo-opt-id}\\
 \widehat h^{\dagger}
 &=G^{\dagger}_{s,\widehat h^{\dagger}(s),\widehat\rho^{\dagger}}.
 \label{eq:loo-comp-id}\\
 \hhat&=G^{\star}_{\circ,\rhohat},
 \qquad
 \widehat h^{\dagger}=G^{\dagger}_{\circ,\widehat\rho^{\dagger}},
 \label{eq:loo-reference-id}
\end{align}
For each fixed choice of boundary parameters, the corresponding function $G$ is measurable with respect to its leave-one-out sigma-field.
\end{lemma}

\begin{proof}
On $\cE_{\rm drift}\cap\cE_{\rm model}$, every empirically feasible policy satisfies the return bounds in \cref{eq:return-H}. Fix $s\ne\so$. Outside $D_s$, the canonical bias satisfies \cref{eq:acoe-nonreference}, with boundary value $\hhat(s)$ at $s$ and zero at $\so$. Stopping this equation at $\tau_{D_s}$ gives \cref{eq:loo-opt-id}. The same argument applied to the comparator's Poisson equation gives \cref{eq:loo-comp-id}. The reference-state identities follow from \cref{eq:canonical-bias,eq:fixed-bias}.

Finite-horizon dynamic programming uses only data outside $s$. Passing to the uniformly convergent infinite-horizon limit, as in \cref{thm:canonical-planning}, proves measurability. Setting the functions to zero outside the stated events preserves this property.
\end{proof}

\begin{lemma}[Bounds for the leave-one-out values]\label{lem:loo-regularity}
For every non-reference state $s$, every $u,u'\in[-H,H]$, and every $\lambda,\lambda'\in[0,1]$, either $G=G^\star$ or $G=G^\dagger$ satisfies
\begin{align}
 \norm{G_{s,u,\lambda}}_\infty&\le2H,
 \qquad
 \norm{G_{\circ,\lambda}}_\infty\le H,
 \label{eq:G-bound}\\
 \norm{G_{s,u,\lambda}-G_{s,u',\lambda'}}_\infty
 &\le |u-u'|+H|\lambda-\lambda'|,
 \label{eq:G-lip}\\
 \norm{G_{\circ,\lambda}-G_{\circ,\lambda'}}_\infty
 &\le H|\lambda-\lambda'|.
 \label{eq:G-reference-lip}
\end{align}
\end{lemma}

\begin{proof}
Because $\tau_{D_s}\le\tau_\circ$, the expected magnitude of the running reward is at most $H$. The terminal payoff also has magnitude at most $H$. Hence the non-reference value is at most $2H$, while the reference-state value is at most $H$ because it has no terminal payoff.

For a fixed policy, changing $(u,\lambda)$ to $(u',\lambda')$ changes the value by at most $|u-u'|\Pp(S_{\tau_{D_s}}=s)+|\lambda-\lambda'|\E\tau_{D_s}$. The return bound gives \cref{eq:G-lip}. Taking the supremum preserves this inequality. At the reference state there is no boundary term, which gives \cref{eq:G-reference-lip}.
\end{proof}

\subsection{Step 2: Support-Free Bellman Concentration}\label{sec:bellman-conc}

The second step uses the leave-one-out representation to prove concentration for each Bellman row. We use $e$ to denote one sampled row. For a non-reference row $e=(s,a)$, let $X_{s,a,i}:=\Gamm(S'_{s,a,i})$ be the projected next state and write $(R_{e,i},X_{e,i}):=(R_{s,a,i},X_{s,a,i})$. Let $P_e$, $r_e$, $\widehat P_e$, $\widehat r_e$, and $n_e$ denote the true transition, mean reward, empirical estimates, and sample count for this row. At the reference state, set $e=\circ$, define $X_{\circ,i}$ in the same way, and let $n_e=n_\circ$.

For an independent $X\sim P_e$ and a bounded function $h:K\to\mathbb R$, define the Bellman-row error $\Delta_e(h):=(\widehat r_e-r_e)+(\widehat P_e-P_e)h$. Each model sample contains both a reward and a next state. Therefore, $\widehat r_e+\widehat P_eh$ is the sample average of $R_{e,i}+h(X_{e,i})$. A single Bernstein inequality can control the reward and transition errors together.

\paragraph{Deterministic grids.}

For fixed $u$ and $\lambda$, the leave-one-out function is independent of the omitted row. The values of $u$ and $\lambda$ that recover the empirical bias are random, so we cannot apply a union bound to them directly. We instead cover their ranges by deterministic grids. Let $n_s:=n(s)$ for non-reference $s$. Define a boundary grid $\mathbb U_s\subset[-H,H]$ with mesh at most $(8n_s)^{-1}$ and an average-reward grid $\mathbb L_s\subset[0,1]$ with mesh at most $(8Hn_s)^{-1}$. Include both endpoints. These grids can be chosen so that
\begin{align*}
 |\mathbb U_s|\le 16Hn_s+2,
 \qquad
 |\mathbb L_s|\le 8Hn_s+2.
\end{align*}
At the reference state, only the average-reward grid is needed. Use the same construction with $n_\circ$ in place of $n_s$.

Fix $\delta_{\rm B}\in(0,1)$ and a sample-independent comparator $\pi^\dagger$. If its core restriction is not empirically feasible, set $(\widehat\rho^\dagger,\widehat h^\dagger):=(0,0)$. On $\cE_{\rm drift}\cap\cE_{\rm model}$, these quantities agree with those defined in \Cref{lem:fixed-bias}.

Let $c_{\rm B}$ be a sufficiently large universal constant. Define $n_{\max}:=\max\{n_\circ,\max_{s\ne\so}n_s\}$ and choose $\Lambda$ so that
\begin{equation}
 \Lambda\ge
 \log\!\left(
 \frac{c_{\rm B}|\cA|\,|K|H^2(1+n_{\max})^2}{\delta_{\rm B}}
 \right),
 \label{eq:Lambda-bellman}
\end{equation}
\begin{theorem}[Support-free Bellman concentration]\label{thm:bellman-concentration}
With probability at least $1-\delta_{\rm B}$, the following statement holds on $\cE_{\rm drift}\cap\cE_{\rm model}$. For every queried row and for both $h=\hhat$ and $h=\widehat h^\dagger$,
\begin{equation}
 \abs{\Delta_e(h)}
 \le c_{\rm B}\left[
 \sqrt{\frac{(\Var_{P_e}(h(X))+1)\Lambda}{n_e}}
 +\frac{H\Lambda}{n_e}
 \right].
 \label{eq:bellman-conc}
\end{equation}
The bound contains no next-state support cardinality.
\end{theorem}

\begin{proof}
We prove the claim for the optimizer. The proof for the comparator is identical after replacing $G^\star$ with $G^\dagger$.

Fix a non-reference state $s$ and condition on $\cF_{-s}$. For each $(u,\lambda)\in\mathbb U_s\times\mathbb L_s$, the function $G:=G^\star_{s,u,\lambda}$ is fixed and independent of the omitted samples at state $s$. By \cref{eq:G-bound}, $\norm{G}_\infty\le2H$.

For a fixed action $a$, define $Z_i:=R_{s,a,i}+G(X_{s,a,i})$. Then $n_s^{-1}\sum_iZ_i-\E Z_i=\Delta_{s,a}(G)$. The range of $Z_i$ has length at most $1+4H\le5H$, and $\Var(Z_i)\le2\Var_{P_{s,a}}(G(X))+1$. Thus, conditional Bernstein gives, for a universal constant $c$ and every $\ell>0$,
\begin{equation}
 \Pp\!\left(
 |\Delta_{s,a}(G)|>
 c\left[
 \sqrt{\frac{(\Var_{P_{s,a}}G+1)\ell}{n_s}}
 +\frac{H\ell}{n_s}
 \right]
 \middle|\cF_{-s}\right)
 \le2e^{-\ell}.
 \label{eq:conditional-bernstein}
\end{equation}
The same inequality holds when the defining event fails because $G$ is then zero.

Set $\ell=\Lambda$ and take a union bound over the actions and grid points. After removing the conditioning, the failure probability at state $s$ is at most $c|\cA|H^2(1+n_s)^2e^{-\Lambda}$. At the reference state, condition on $\cF_{-\circ}$ and use the one-dimensional family $G^\star_{\circ,\lambda}$. Finally, take a union bound over all states and over both the optimizer and comparator families. By \cref{eq:Lambda-bellman}, the total failure probability is at most $\delta_{\rm B}$.

It remains to replace the grid function by the random empirical bias. By \Cref{lem:loo-representation}, $\hhat=G^\star_{s,\hhat(s),\rhohat}$. Choose $(u_s,\lambda_s)\in\mathbb U_s\times\mathbb L_s$ with $|u_s-\hhat(s)|\le(8n_s)^{-1}$ and $|\lambda_s-\rhohat|\le(8Hn_s)^{-1}$. The concentration event is uniform over the grid, so we may choose these points after observing the omitted samples. Set $G_s:=G^\star_{s,u_s,\lambda_s}$. The Lipschitz bounds in \cref{eq:G-lip} give
\begin{align}
  &\norm{G_s-\hhat}_\infty\le\frac1{4n_s}.
  \label{eq:grid-approx}\\
 &|\Delta_{s,a}(\hhat)-\Delta_{s,a}(G_s)|
 =| (\widehat P_{s,a}-P_{s,a})(\hhat-G_s)|
 \le\frac1{2n_s}.
 \label{eq:delta-approx}\\
&\sqrt{\Var_P(f)}
\le\sqrt{\Var_P(g)}+2\norm{f-g}_\infty.
\label{eq:variance-lipschitz}
\end{align}
The first two inequalities control the error caused by replacing the empirical bias with a nearby grid function. The third inequality holds for every probability distribution $P$ and bounded functions $f,g$. Apply it with $f=G_s$ and $g=\hhat$. By \cref{eq:grid-approx}, the change in the variance term is absorbed by $H\Lambda/n_s$ because $H,\Lambda\ge1$. Combining \cref{eq:conditional-bernstein,eq:delta-approx,eq:variance-lipschitz} proves \cref{eq:bellman-conc} at every non-reference row. The reference row follows from the one-dimensional grid and \cref{eq:G-reference-lip}. The comparator follows in the same way from \cref{eq:loo-comp-id,eq:loo-reference-id}.
\end{proof}

\begin{remark}[Scope of Bellman concentration]
The theorem is uniform over all rows for the two bias functions used in the plug-in comparison. We do not need a uniform bound over the entire policy class.
\end{remark}

Write $\cE_{\rm B}$ for the simultaneous Bernstein event over rows and grid points constructed in this proof. On $\cE_{\rm B}\cap\cE_{\rm drift}\cap\cE_{\rm model}$, \Cref{thm:bellman-concentration} applies to both empirical biases.

\subsection{Step 3: Exact Performance Identity and Variance Control}\label{sec:selfbound}

An exact identity expresses the average-reward error as a stationary average of Bellman errors. For the inner block, it suffices to bound the stationary mean $V$ of the one-step bias variance (\Cref{lem:global-qv}). For an outer shell, this global bound misses how rarely a cycle visits it. Applying the strong Markov property at the first visit bounds the shell's expected variance per cycle by its hitting probability times $Q_*$, the largest expected variance accumulated from any state before returning to $\so$ (\Cref{lem:stopped-qv,lem:shell-bounds}).

Recall $\cE:=\cE_{\rm drift}\cap\cE_{\rm model}\cap\cE_{\rm B}$ and work on this event. Fix $\pi\in\{\pihat,\pi^\dagger\}$, and let $(\widehat\rho^\pi,\widehat h^\pi)$ be its empirical average reward and canonical empirical bias. For $\pihat$, these are $(\rhohat,\hhat)$.

On $\cE$, all return-time and bias bounds proved above apply. Let $P^\pi$, $r^\pi$, and $\mu^\pi$ be the policy kernel, reward, and invariant distribution in the projected core MDP. Define the policy-averaged Bellman error $z(s)$ and one-step variance $v(s)$ by
\begin{align*}
 z(s):=\sum_a\pi(a\mid s)\Delta_{s,a}(\widehat h^\pi),
 \\
 v(s):=\Var_{P^\pi(\cdot\mid s)}(\widehat h^\pi(S')).
\end{align*}
At $\so$, the definition of $z(\so)$ uses the fixed reference action.

\begin{lemma}[Policy-averaged row error]\label{lem:row-error}
For a universal constant $c_0$, every non-reference state satisfies
\begin{equation}
 |z(s)|\le c_0\left[
 \sqrt{\frac{(v(s)+1)\Lambda}{n(s)}}
 +\frac{H\Lambda}{n(s)}
 \right].
 \label{eq:z-row-bound}
\end{equation}
The same bound holds at the reference state with $n_\circ$ in place of $n(s)$.
\end{lemma}

\begin{proof}
Average \cref{eq:bellman-conc} over actions. Cauchy--Schwarz and the law of total variance give the result.
\end{proof}

\begin{lemma}[Exact average-reward identity]\label{lem:bellman-error-identity}
The empirical bias satisfies
\begin{align}
 \widehat h^\pi-P^\pi\widehat h^\pi
 &=r^\pi-\widehat\rho^\pi+z,
 \label{eq:true-poisson-perturbed}\\
 \widehat\rho^\pi-\rho_{\MR}(\pi)&=\mu^\pi z.
 \label{eq:avg-reward-identity}
\end{align}
\end{lemma}

\begin{proof}
Add and subtract the true reward and transition terms in the empirical Poisson equation to obtain \cref{eq:true-poisson-perturbed}. Averaging under $\mu^\pi$ cancels $\mu^\pi(\widehat h^\pi-P^\pi\widehat h^\pi)$ and gives \cref{eq:avg-reward-identity}.
\end{proof}

\subsubsection{Global Self-Bounding of Quadratic Variation}

To control $\mu^\pi|z|$ in the performance identity, we first bound the stationary mean of $v(s)$. Let $q_*:=\max_{s\in K}\Lambda/n(s)$, where $n(\so):=n_\circ$. Define $V:=\sum_s\mu^\pi(s)v(s)$ and $E_z:=\sum_s\mu^\pi(s)|z(s)|$.

\begin{lemma}[Global self-bounded quadratic variation]\label{lem:global-qv}
There are universal constants $c_{\rm sb},C_{\rm V}>0$ such that, if $Hq_*\le c_{\rm sb}$, then
\begin{equation}
  V\le C_{\rm V}H.
  \label{eq:global-V}
\end{equation}
\end{lemma}

\begin{proof}
Write $h:=\widehat h^\pi$, $\widehat\rho:=\widehat\rho^\pi$, and $g:=r^\pi-\widehat\rho+z$. Equation~\eqref{eq:true-poisson-perturbed} becomes $h=P^\pi h+g$. Invariance of $\mu^\pi$ gives
\begin{align}
 V
 &=\mu^\pi\left(P^\pi h^2-(P^\pi h)^2\right)
 \notag\\
 &=\mu^\pi h^2-\mu^\pi(h-g)^2
 \notag\\
 &=2\mu^\pi(hg)-\mu^\pi g^2
 \notag\\
 &\le2H\mu^\pi|g|
 \notag\\
 &\le2H(1+E_z),
 \label{eq:V-first}
\end{align}
This first relates the total variance $V$ to the total Bellman error $E_z$. Both $r^\pi$ and $\widehat\rho$ lie in $[0,1]$, so $|r^\pi-\widehat\rho|\le1$ in the last line.

We next bound $E_z$ in terms of $V$. Apply \Cref{lem:row-error}, Jensen's inequality, and $\Lambda/n(s)\le q_*$:
\begin{align}
 E_z
 &\le c_0\sqrt{q_*}\sum_s\mu^\pi(s)\sqrt{v(s)+1}
 +c_0Hq_*
 \notag\\
 &\le c_0\sqrt{q_*(V+1)}+c_0Hq_*.
 \label{eq:Ez-global}
\end{align}
Combining \cref{eq:Ez-global} with \cref{eq:V-first}, and using $\sqrt{V+1}\le\sqrt V+1$, gives
\begin{align*}
 V\le2H+2c_0H\sqrt{q_*V}
 +2c_0H\sqrt{q_*}+2c_0H^2q_*.
\end{align*}
Young's inequality gives $2c_0H\sqrt{q_*V}\le V/2+2c_0^2H^2q_*$. If $Hq_*\le c_{\rm sb}$ for a sufficiently small universal constant, all remaining terms are bounded by a constant times $H$. Moving $V/2$ to the left proves \cref{eq:global-V}.
\end{proof}

\subsubsection{Stopped Quadratic Variation from an Arbitrary State}

For the outer shells we need a variance bound that holds at every possible entry state. For $x\in K$, define $Q_x:=\E_x^{\MR,\pi}\sum_{t=0}^{\tau_\circ-1}v(S_t)$ and $Q_*:=\max_{x\in K}Q_x$.

\begin{lemma}[Stopped self-bounded quadratic variation]\label{lem:stopped-qv}
There are universal constants $c'_{\rm sb},C_Q>0$ such that, if $Hq_*\le c'_{\rm sb}$, then
\begin{equation}
  Q_*\le C_QH^2.
  \label{eq:Qstar}
\end{equation}
\end{lemma}

\begin{proof}
We first use a stopped martingale identity. Write $h:=\widehat h^\pi$ and define the martingale difference $\xi_{t+1}:=h(S_{t+1})-P^\pi h(S_t)$ for $t<\tau_\circ$. For the truncated return time $\tau_N:=\tau_\circ\wedge N$, the martingale isometry gives
\begin{equation}
 \E_x\left(\sum_{t<\tau_N}\xi_{t+1}\right)^2
 =\E_x\sum_{t<\tau_N}v(S_t).
 \label{eq:stopped-isometry-N}
\end{equation}
The increments are bounded by $2H$, and $\E\tau_\circ^2<\infty$. Hence the stopped martingales are uniformly square integrable. Letting $N\to\infty$ in \cref{eq:stopped-isometry-N} gives $Q_x=\E_x(\sum_{t<\tau_\circ}\xi_{t+1})^2$.

We next express the martingale sum through the perturbed Poisson equation. Summing $h-P^\pi h=r^\pi-\widehat\rho+z$ until $\tau_\circ$, and using $h(S_{\tau_\circ})=0$, gives
\begin{align*}
 \sum_{t<\tau_\circ}\xi_{t+1}
 =-h(x)+\sum_{t<\tau_\circ}(r^\pi(S_t)-\widehat\rho)
 +\sum_{t<\tau_\circ}z(S_t).
\end{align*}
The first term is bounded by $H$. The second sum has absolute value at most $\tau_\circ$, whose second moment is at most $H^2$. Hence
\begin{equation}
 Q_x\le C H^2
 +C\E_x\left(\sum_{t<\tau_\circ}|z(S_t)|\right)^2.
 \label{eq:Q-first}
\end{equation}

It remains to control the last term in \cref{eq:Q-first}. By \cref{eq:z-row-bound} and $(a+b)^2\le2a^2+2b^2$, we have $z(s)^2\le a_0v(s)+b_0$, where $a_0:=Cq_*$ and $b_0:=C(q_*+H^2q_*^2)$. Cauchy--Schwarz gives $(\sum_{t<\tau_\circ}|z(S_t)|)^2\le\tau_\circ\sum_{t<\tau_\circ}z(S_t)^2$.

Expand this product over pairs of time indices. Conditioning at the earlier time and applying the strong Markov property gives $\E_x[\tau_\circ\sum_{t<\tau_\circ}v(S_t)]\le2HQ_*$. Together with $\E\tau_\circ^2\le H^2$, \cref{eq:Q-first} yields
\begin{align*}
 Q_*
 \le CH^2+C a_0H Q_*+Cb_0H^2.
\end{align*}
If $Hq_*$ is sufficiently small, then $Ca_0H\le1/2$, while $b_0H^2$ is bounded by a constant times $H^2$. Absorbing the resulting $Q_*/2$ term into the left side proves \cref{eq:Qstar}.
\end{proof}

\subsection{Step 4: Aggregation Across Potential Shells}

The final step adds the rowwise errors across the core. Outer states receive smaller weights because stable policies reach large potential levels less often. To make this decay explicit, partition the core into one inner block and dyadic potential shells:
\begin{align*}
 r_{\rm in}&:=\min\{R,2\beta H\},
\\
 \cB_0&:=\{s\in K:W(s)\le r_{\rm in}\},
\\
 r_j&:=2^{j-1}r_{\rm in},
 \qquad
 \cB_j:=\{s\in K:r_j<W(s)\le\min\{2r_j,R\}\},
\\
  p_j&:=\min\left\{1,\frac{2\beta}{r_j}\right\}.
\end{align*}
Here $j=1,\ldots,L$, where $L$ is the smallest integer for which these shells cover $K$. Up to a universal constant, $p_j$ bounds the probability that one regenerative cycle reaches shell $j$. For each block, write $M_j:=\sum_{s\in\cB_j}\mu^\pi(s)$ and $V_j:=\sum_{s\in\cB_j}\mu^\pi(s)v(s)$.

\begin{lemma}[Shell occupancy and shell quadratic variation]\label{lem:shell-bounds}
On $\cE$, for either $\pi=\pihat$ or $\pi=\pi^\dagger$,
\begin{align}
 M_j&\le C p_jH,
 \label{eq:Mj}\\
 V_j&\le C p_jH^2,
 \label{eq:Vj}\\
 M_0&\le1,
 \qquad V_0\le CH.
 \notag
\end{align}
\end{lemma}

\begin{proof}
The inner-block bounds are immediate. We have $M_0\le1$ because $\mu^\pi$ has total mass one, and $V_0\le CH$ follows from \Cref{lem:global-qv}.

Fix an outer shell $\cB_j$. Before the process reaches either this shell or the reference state, its Lyapunov drift is nonpositive. Together with the reference-row moment bound and the projection of core exits to the reference state, \Cref{lem:overshoot} gives
\begin{equation}
 \Pp_{\so}(\text{one cycle hits }\cB_j)\le Cp_j.
 \label{eq:shell-hit}
\end{equation}
After the first hit, the strong Markov property and \cref{eq:return-H} bound the expected remaining cycle length by $H$. Thus, the expected number of visits to shell $j$ in one cycle is at most $Cp_jH$. Dividing by the expected cycle length, which is at least one, proves \cref{eq:Mj}.

The variance bound follows in the same way. After the first hit, \Cref{lem:stopped-qv} bounds the expected remaining sum of $v(S_t)$ by $Q_*\le CH^2$. Multiplying by the hitting probability in \cref{eq:shell-hit}, and then dividing by the expected cycle length, proves \cref{eq:Vj}.
\end{proof}

\begin{theorem}[Shell-weighted plug-in evaluation]\label{thm:shell-evaluation}
For each block $\cB_j$, $j=0,\ldots,L$, let $n_j$ be a deterministic lower bound on its row-wise model sample counts, including $n_\circ\ge n_0$ for the reference row. If $H\Lambda/n_j$ is below the universal self-bounding threshold for every block, then, on $\cE$, each $\pi\in\{\pihat,\pi^\dagger\}$ satisfies
\begin{align}
 \abs{\rho_{\Mhat}(\pi)-\rho_{\MR}(\pi)}
 &\le C\left[
 \sqrt{\frac{H\Lambda}{n_0}}
 +\frac{H\Lambda}{n_0}
 \right]
 \nonumber\\
 &\quad+C\sum_{j=1}^{L}
 \left[
 p_jH^{3/2}\sqrt{\frac{\Lambda}{n_j}}
 +\frac{p_jH^2\Lambda}{n_j}
 \right].
 \label{eq:shell-eval}
\end{align}
\end{theorem}

\begin{proof}
By \Cref{lem:bellman-error-identity}, it suffices to bound $\sum_s\mu^\pi(s)|z(s)|$. Since $n(s)\ge n_j$ on $\cB_j$, we have $Hq_*\le\max_j H\Lambda/n_j$. In a block $\cB$ with lower bound $n$, replacing each actual count $n(s)$ by $n$ only increases the square-root and linear terms in \Cref{lem:row-error}. Writing $M_{\cB}=\sum_{s\in\cB}\mu^\pi(s)$ and $V_{\cB}=\sum_{s\in\cB}\mu^\pi(s)v(s)$, weighted Cauchy--Schwarz gives
\begin{align*}
 \sum_{s\in\cB}\mu^\pi(s)|z(s)|
 &\le C\sqrt{\frac{\Lambda}{n}}
 \sum_{s\in\cB}\mu^\pi(s)\sqrt{v(s)+1}
 +C\frac{H\Lambda}{n}M_{\cB}\\
 &\le C\sqrt{\frac{\Lambda M_{\cB}(V_{\cB}+M_{\cB})}{n}}
 +C\frac{H\Lambda}{n}M_{\cB}.
\end{align*}
For the inner block, substitute $M_0\le1$ and $V_0\le CH$. For shell $j$, substitute $M_j\le Cp_jH$ and $V_j\le Cp_jH^2$. Since $H\ge1$, we have $\sqrt{M_j(V_j+M_j)}\le Cp_jH^{3/2}$. Summing the resulting bounds over the inner block and all shells proves \cref{eq:shell-eval}.
\end{proof}

\section{Sample Allocation and Sample Counting}\label{sec:allocation}

This section chooses the model and drift sample sizes so that the evaluation bound above is at most $\eps/16$. It then compares the empirical optimizer with the retained comparator and sums the samples used for performance learning and stability learning.

Let $L_+:=L+1$ be the total number of blocks including the inner block, and recall that $\eps_{\rm pl}=\eps/16$. For a sufficiently large universal constant $C_{\rm perf}$, define the performance sample requirements
\begin{align}
 n^{\rm perf}_0
 &:={\left\lceil
 C_{\rm perf}\Lambda
 \frac{HL_+^2}{\eps_{\rm pl}^2}
 \right\rceil},
 \label{eq:n0-perf}\\
 n^{\rm perf}_j
 &:={\left\lceil
 C_{\rm perf}\Lambda
 \left(
 H+
 \frac{p_j^2H^3L_+^2}{\eps_{\rm pl}^2}
 +
 \frac{p_jH^2L_+}{\eps_{\rm pl}}
 \right)
 \right\rceil},
 \qquad j\ge1.
 \label{eq:nj-perf}
\end{align}
The third term in \cref{eq:nj-perf} is an explicit Bernstein-linear-term allocation.  It removes any need to infer that the outermost shell has $p_jH\gtrsim\eps$ and is dominated by the final target rate, as shown below.

For every non-reference state $s$ in block $j$, use the model sample size
\begin{equation}
  n_{\rm mod}(s):=\max\{n_j^{\rm perf},n_{\rm stab}\}.
  \label{eq:model-n}
\end{equation}
At the reference state, use $n_{\rm mod}(\so)=n_\circ=n_0^{\rm perf}$. Independently, every non-reference row receives $n_{\rm stab}$ drift samples.

\subsection{Confidence Level and Feasibility of the Allocation}
\label{app:allocation-confidence}

Because the leave-one-out grid cardinality contains $n_{\max}$, define $n_{\max}(\ell)$ by replacing $\Lambda$ by $\ell$ in \cref{eq:nstab,eq:n0-perf,eq:nj-perf,eq:model-n}. For a sufficiently large universal constant $c_\Lambda$, choose $\Lambda$ to be the smallest integer $\ell\ge1$ satisfying
\begin{equation}
 \ell\ge
 \log\!\left(
 \frac{c_{\Lambda}|\cA|\,|K|H^2(1+n_{\max}(\ell))^2}{\delta}
 \right).
 \label{eq:self-consistent-log}
\end{equation}
Such an integer exists because the right side is $O(\log\ell)$ while the left side is $\ell$.  Since $n_{\max}(\ell)$ is linear in $\ell$ times a polynomial in $(H,L_+,\eps^{-1},\kappa^{-1},\zeta^{-1},\alpha)$, the minimal solution satisfies
\begin{align*}
 \Lambda=O\!\left(
 \log\frac{e|\cA|\,c_W R^\nu(H+1)(L_++1)(\alpha+1)}
 {\delta\kappa\zeta\eps}
 \right).
\end{align*}
Thus it contributes only logarithmic factors. Recall that $\delta_{\rm drift}=\delta_{\rm model}=\delta_{\rm B}=\delta/4$. The constant $c_\Lambda$ is selected large enough that \cref{eq:self-consistent-log} implies the logarithmic requirements of \cref{lem:drift-cert,thm:bellman-concentration}. Their total failure probability is at most $3\delta/4$.

Apply \Cref{thm:shell-evaluation} with $n_j=n_j^{\rm perf}$ for every block: each non-reference row receives at least this many model samples, and the reference row receives exactly $n_0^{\rm perf}$. The confidence factor above uses the actual maximum row count. For sufficiently large $C_{\rm perf}$, on $\cE$, both $\pi\in\{\pihat,\pi^\dagger\}$ satisfy
\begin{align}
  \max_j\frac{H\Lambda}{n_j}\le c'_{\rm sb},
  \label{eq:q-close}\\
  \abs{\rho_{\Mhat}(\pi)-\rho_{\MR}(\pi)}
  \le\eps_{\rm pl}.
  \label{eq:eval-epspl}
\end{align}
The floor $C_{\rm perf}H\Lambda$ gives \eqref{eq:q-close}. For the inner block,
\begin{align*}
 \sqrt{\frac{H\Lambda}{n_0}}
 &\le\frac{\eps_{\rm pl}}{\sqrt{C_{\rm perf}}L_+},\\
 \frac{H\Lambda}{n_0}
 &\le\frac{\eps_{\rm pl}^2}{C_{\rm perf}L_+^2}
 \le\frac{\eps_{\rm pl}}{C_{\rm perf}L_+}.
\end{align*}
For shell $j$, the quadratic and linear terms give the corresponding two terms in \eqref{eq:shell-eval}, each at most a constant times $\eps_{\rm pl}/L_+$. Summing over at most $L_+$ blocks proves \eqref{eq:eval-epspl}.

Retention in \eqref{eq:retention} makes the fixed comparator $\pi_R^\dagger$ empirically feasible. Empirical optimality and \eqref{eq:eval-epspl} then give
\begin{align*}
 \rho_{\MR}(\pihat)
 &\ge \rho_{\Mhat}(\pihat)-\eps_{\rm pl}\\
 &\ge \rho_{\Mhat}(\pi_R^\dagger)-\eps_{\rm pl}\\
 &\ge \rho_{\MR}(\pi_R^\dagger)-2\eps_{\rm pl}.
\end{align*}
The first inequality is valid for the data-dependent optimizer because \Cref{thm:bellman-concentration} uses statewise leave-one-out.

\subsection{Performance and Stability Sample Counts}

\begin{lemma}[Support-free performance sample complexity]\label{lem:perf-count}
With the allocation \cref{eq:n0-perf,eq:nj-perf}, the total performance requirement before imposing the model-stability floor $n_{\rm stab}$ is
\begin{equation}
 N_{\rm perf}
 =\widetilde O\!\left(
 \frac{|\cA|\,c_W \beta^\nu}
 {\zeta^{\nu+1}\eps^{\max\{2,\nu\}}}
 \right).
 \label{eq:Nperf}
\end{equation}
\end{lemma}

\begin{proof}
Logarithmic factors $L_+$ and $\Lambda$ are suppressed.  Since $r_{\rm in}\le2\beta H$, the number of inner state-action rows is $O(|\cA|\,c_W(\beta H)^\nu)$.  Their contribution is
\begin{align*}
 \widetilde O\!\left(
 |\cA|\,c_W(\beta H)^\nu\frac{H}{\eps^2}
 \right)
 =\widetilde O\!\left(
 |\cA|\,c_W \beta^\nu H^{\nu+1}\eps^{-2}
 \right).
\end{align*}

For shell $j$, $|\cB_j|\le c_W(2r_j)^\nu$. When outer shells exist, $r_j\ge r_{\rm in}=2\beta H\ge2\beta$, so $p_j=2\beta/r_j$. The square-root allocation term contributes
\begin{equation}
 \widetilde O\!\left(
 |\cA|\,c_W\frac{\beta^2H^3}{\eps^2}
 \sum_{j=1}^L r_j^{\nu-2}
 \right).
 \label{eq:square-cost}
\end{equation}
The dyadic sum is dominated by $r_{\rm in}^{\nu-2}$ for $\nu<2$, logarithmic for $\nu=2$, and dominated by $R^{\nu-2}$ for $\nu>2$.  Therefore \cref{eq:square-cost} is
\begin{equation}
 \widetilde O\!\left(
 |\cA|\,c_W \beta^\nu H^{\nu+1}
 \eps^{-\max\{2,\nu\}}
 \right),
 \label{eq:square-cost-final}
\end{equation}
using $R=\widetilde O(\beta H/\eps)$.

The explicit Bernstein-linear allocation contributes $\widetilde O(|\cA|c_W\beta H^2\eps^{-1}\sum_{j=1}^L r_j^{\nu-1})$.
If $\nu<1$, this is dominated by the inner endpoint and equals at most $\widetilde O(|\cA|\,c_W \beta^\nu H^{\nu+1}\eps^{-1})$.  If $\nu=1$, it has only an additional logarithm.  If $\nu>1$, it is dominated by $R^{\nu-1}$ and equals at most
\begin{align*}
 \widetilde O\!\left(
 |\cA|\,c_W \beta^\nu H^{\nu+1}\eps^{-\nu}
 \right).
\end{align*}
In every case it is bounded by \cref{eq:square-cost-final} because $\eps<1$.

Finally, the universal $H\Lambda$ floor over all core rows costs $\widetilde O(|\cA|c_WR^\nu H)=\widetilde O(|\cA|c_W\beta^\nu H^{\nu+1}\eps^{-\nu})$,
which is again dominated by \cref{eq:square-cost-final}.  Substitute $H=\widetilde O(\zeta^{-1})$ to obtain \cref{eq:Nperf}.
\end{proof}

\begin{lemma}[Stability sample complexity]\label{lem:stab-count}
The total number of drift samples and the additional model samples induced by the floor $n_{\rm stab}$ satisfy
\begin{align*}
 N_{\rm stab}
 =\widetilde O\!\left(
 |\cA|\,c_W \beta^\nu
 \frac{\alpha-1+\zeta}
 {\kappa^2\zeta^{\nu+2}\eps^\nu}
 \right).
\end{align*}
\end{lemma}

\begin{proof}
There are at most $|\cA|c_WR^\nu$ non-reference rows. Each receives $n_{\rm stab}$ drift samples, and imposing the same floor on the independent model batch adds at most another $n_{\rm stab}$ samples per row beyond the performance allocation. Multiplying by the row count, applying \cref{eq:nstab}, and using $R=\widetilde O(\beta/(\zeta\eps))$ gives the result. The factor of two is absorbed by the universal constant.
\end{proof}

\section{Proof of Theorem~\ref{thm:lower}}
\label{app:lower}

We construct two families of MDPs on the same geometry. One hides the most rewarding action at each decision state, and the other hides which rewarding action meets the drift margin. In both families, a successful policy must assign enough probability to the hidden actions for a testing lower bound to apply.

\subsection{Testing Tools}

The reference row determines how often the chain reaches each decision state. The testing bound determines how many queries it takes to identify the hidden actions across those states.

\begin{lemma}[Direct transition to a prescribed potential level]
\label{lem:router}
Let $m\ge2$, $r\ge2$, and $1<\beta_0\le r/2$. There is a common reference row that stays at $\so$ with probability $1-\lambda_r$ and transitions directly to each of $m$ leaves with probability $\lambda_r/m$, where $\lambda_r=(\beta_0-1)/(r-1)$. Every leaf has potential value $r$, the reference-row moment is $\beta_0$, each leaf is reached with conditional probability $1/m$ after leaving the reference state, and its unconditional probability per regenerative cycle is $\lambda_r/m=\Theta((\beta_0-1)/(mr))$.
\end{lemma}

\begin{proof}
Since $W(\so)=1$, the reference-row moment is $(1-\lambda_r)+\lambda_r r=\beta_0$. The condition $\beta_0\le r/2$ gives $\lambda_r\in(0,1)$, while $r/(r-1)\in[1,2]$ gives $\lambda_r=\Theta((\beta_0-1)/r)$. The remaining claims follow from the equal-split definition of the row.
\end{proof}

\begin{theorem}[Permutation-bandit lower bound]
\label{thm:permutation-bandit}
There are universal constants $c_{\rm pb}>0$ and $\delta_{\rm pb}\in(0,1/2)$ with the following property. For $k\ge2$, write $[k]:=\{1,\ldots,k\}$. For $e\in(0,1/4)$, consider the $k$ bandit instances indexed by $\theta\in[k]$ in which arm $\theta$ has law $\operatorname{Ber}(1/2+e)$ and every other arm has law $\operatorname{Ber}(1/2-e)$. Any possibly randomized adaptive procedure with a data-dependent stopping time $T$ and recommendation $\widehat\theta$ satisfying $\inf_{\theta\in[k]}\PP_\theta(\widehat\theta=\theta)\ge1-\delta_{\rm pb}$ must obey $\sup_{\theta\in[k]}\EE_\theta[T]\ge c_{\rm pb}k/e^2$.
\end{theorem}

This is the constant-confidence specialization of \citet[Theorem~13]{mannor2004sample}, whose model is a known vector of Bernoulli biases with an unknown permutation. We use it as an external theorem and do not reproduce its proof.

\begin{lemma}[Adaptive direct-sum bound for rare observations]
\label{lem:onearm}
Let $u\in(0,1)$ and $0<d<\frac12\min\{u,1-u\}$. Consider $m$ independent tasks with $k\ge2$ Bernoulli arms each, where $[k]:=\{1,\ldots,k\}$. Hidden identities $\Theta_1,\ldots,\Theta_m$ are independent and uniform on $[k]$. Arm $\Theta_i$ in task $i$ has mean $u+d$, and every other arm has mean $u-d$. An adaptive algorithm may interleave queries across tasks and stop after a total of $N$ queries. All expectations average over this product prior, the observations, and the algorithm's internal randomization. If it outputs sub-probability vectors $g_i\in[0,1]^k$ with $\sum_{a=1}^k g_{i,a}\le1$ and $m^{-1}\sum_i\EE[g_{i,\Theta_i}]\ge13/24$, then, for a universal constant $c_0>0$,
\begin{align}
 p_{\rm act}&:=2\min\{u,1-u\},
 \qquad e:=\frac{d}{p_{\rm act}}<\frac14,
 \label{eq:thinned-coin-parameters}\\
 \EE N&\ge c_0\frac{mk}{p_{\rm act} e^2}.
 \label{eq:thinned-direct-sum}
\end{align}
Consequently, the same bound holds for $\sup_{\boldsymbol\theta\in[k]^m}\EE_{\boldsymbol\theta}N$.
\end{lemma}

\begin{proof}
After stopping, draw $\widehat\Theta_i$ from $g_i$, sending missing mass to a failure symbol. Writing $p_i=\PP(\widehat\Theta_i=\Theta_i)$, the average condition and $p_i\le1$ imply that at least $m/23$ tasks satisfy $p_i\ge25/48$.

Fix such a task $i$, let $N_i$ denote the number of queries sent to that task, and construct a single-task procedure. It draws the other identities $\Theta_{-i}:=(\Theta_j)_{j\ne i}$ independently from their uniform prior and simulates all observations requested from those tasks using their known Bernoulli laws. These internally generated observations are independent of $\Theta_i$ and require no pulls from the single task. Queries to task $i$ are forwarded to the external bandit instance. Before running this simulation, draw a uniform permutation of the $k$ task-$i$ labels and undo it on the recommendation. For every fixed external hidden identity, the permuted identity seen by the original algorithm is uniform. Consequently, the single-task procedure has success probability exactly $p_i$ and expected forwarded-query count exactly $\EE N_i$, both independent of the fixed external identity. Repeat this symmetrized procedure a universal number $L$ of times and return an identity only when it appears in a strict majority. Since $p_i-1/2\ge1/48$, Hoeffding's inequality permits a universal $L$ for which the amplified error is at most $\delta_{\rm pb}$.

It remains to simulate each Bernoulli observation from a centered coin. Independently activate a query with probability $p_{\rm act}$. On activation, pull the corresponding centered arm and return its outcome. Without activation, return zero when $u\le1/2$ and one when $u>1/2$. The resulting means are $u+d$ and $u-d$ by \cref{eq:thinned-coin-parameters}. If $\EE N_i=\infty$, the claim is immediate. Otherwise, conditional expectation at successive queries gives an expected $p_{\rm act}\EE N_i$ centered-coin pulls per run. Thus the amplified procedure uses $L p_{\rm act}\EE N_i$ pulls in expectation. Applying \cref{thm:permutation-bandit} and absorbing the universal $L$ yields $\EE N_i\ge ck/(p_{\rm act} e^2)$. Summing this inequality over the at least $m/23$ informative tasks proves \cref{eq:thinned-direct-sum}. The worst-case conclusion follows because the product-prior expectation is at most the supremum over hidden vectors.
\end{proof}

\subsection{Common Hard-Instance Geometry}

We first specify the reference-state geometry shared by the two hard families. It determines how often the process reaches each hard decision state while keeping the reference-row moment within the model class.
{The construction uses only the first-moment restriction on the reference row in \Cref{ass:movement}. An almost-sure movement bound at the reference state would rule out a direct transition from $\so$ to radius $r>\alpha$.}

\par\medskip
\noindent\textbf{Shared reference-state construction.}\par
\nopagebreak[4]
In both hard subclasses, take $\beta_0=(\beta+1)/2$ in \Cref{lem:router}. Since $\beta\ge2$, one has $\beta/4\le\beta_0-1\le\beta/2$. Therefore, for every radius $r\ge2\beta$, the probability $\lambda_r=(\beta_0-1)/(r-1)$ of leaving the reference state satisfies
\begin{equation}
\frac{\beta}{4r}\le\lambda_r\le\frac{\beta}{r}.
\label{eq:launch-bounds}
\end{equation}
The sufficiently-small-$\varepsilon$ condition in \Cref{thm:lower} is chosen below so that every radius used in the proof is at least $2\beta$. All alternatives in each subclass are indexed by a vector of hidden actions, one for each decision state reached from the reference state.

\paragraph{The two testing problems.}
Both constructions force a successful policy to put substantial mass on the hidden actions. For $m$ decision states with $k$ candidates each, \Cref{lem:onearm} then requires $\Omega(mk/(p_{\rm act} e^2))$ queries. The hidden and other candidates have Bernoulli means $u+d$ and $u-d$, respectively. The table uses $q=8\zeta$, $\Delta=c_\Delta\varepsilon\zeta^2 r/\beta$ for constant $c_\Delta$, and $D=\alpha-1/2$. The stability column is needed only for $\alpha-1+\zeta\ge16\kappa\zeta$ (Appendix~\ref{app:hard-stability}).

\begin{center}
\tabletype
\begin{tabularx}{\linewidth}{@{}p{.18\linewidth}LL@{}}
\toprule
 & \textbf{Performance} (Appendix~\ref{app:hard-performance}) & \textbf{Stability} (Appendix~\ref{app:hard-stability})\\
\midrule
Leaf radius & $r$ ranges from order $\beta/\zeta$ to order $\beta/(\zeta\varepsilon)$. & $R_s$ is of order $\beta/(\zeta\varepsilon)$.\\
Hidden action & Gives the longest expected stay at a rewarding leaf. All candidates are stable. & The only candidate with target drift. The known stabilizing action is also stable but gives no branch reward.\\
Test $(u,d)$ & Self-loop: $u=1-q$, $d=\Delta$. & Low-potential branch: $u=(\alpha-1+\zeta-4\kappa\zeta)/D$, $d=4\kappa\zeta/D$.\\
Coin $(p_{\rm act},e)$ & $p_{\rm act}=2q$, $e=\Delta/(2q)$. & $p_{\rm act}=2\min\{u,1-u\}$, $e=d/p_{\rm act}$.\\
\addlinespace[3pt]
Query lower bound &
$\displaystyle\widetilde\Omega_\nu\!\left(\frac{|\cA|c_W\beta^\nu}{\zeta^{\nu+1}\varepsilon^{\max\{2,\nu\}}}\right)$ &
$\displaystyle\widetilde\Omega_\nu\!\left(\frac{|\cA|c_W\beta^\nu(\alpha-1+\zeta)}{\kappa^2\zeta^{\nu+2}\varepsilon^\nu}\right)$\\
\bottomrule
\end{tabularx}
\end{center}

\subsection{Performance-Learning Hard Family}
\label{app:hard-performance}

Here every action is stable. At each leaf, one hidden action keeps the chain in a rewarding state longer than the others. Near-optimal average reward therefore requires finding it at many leaves.

\par\medskip
\noindent\textbf{Step 1: Construct the hard family.}\par
\nopagebreak[4]
Choose $c_{1,\nu}\ge1$, a universal $c_\Delta\ge5184$, $c_{2,\nu}\le1/c_\Delta$, and $c_\nu>0$ sufficiently small. Fix a radius $r\in[c_{1,\nu}\beta/\zeta,c_{2,\nu}\beta/(\zeta\varepsilon)]$ and let $m=\lfloor c_\nu c_W r^\nu\rfloor$, with constants chosen so that $m=\Theta_\nu(c_Wr^\nu)$ and $m\ge2$ on the displayed radius range. Use \cref{lem:router} with the common normalization above. At each leaf $x_i$ with $W(x_i)=r$, there are $k_{\rm perf}:=|\cA|$ candidate actions. One candidate is hidden. The hidden action exits to the reference state with probability $q-\Delta$ and self-loops with probability $1-q+\Delta$. Every other action exits with probability $q+\Delta$. Rewards are one on every leaf action. Choose $q=8\zeta$ and $\Delta=c_\Delta\varepsilon\zeta^2r/\beta$, and restrict $\varepsilon\le c_{2,\nu}/c_{1,\nu}$. This makes the radius interval nonempty and ensures $0<\Delta\le\zeta$. All actions satisfy at least $\zeta$ drift because $1-(q-\Delta)(1-1/r)\le1-\zeta$, and every instance-dependent row has support two with $\alpha=1$.
Fix the known stabilizing policy at every performance leaf to candidate action $1$. This is valid under every alternative because all leaf actions are $\zeta$-stable. The lower bound does not restrict the algorithm to this architecture. For an arbitrary returned policy, define the hidden-action mass at leaf $x_i$ directly as the probability assigned by $\widehat\pi(\cdot\mid x_i)$ to the hidden candidate.

\par\medskip
\noindent\textbf{Step 2: Convert near-optimality into hidden-action mass.}\par
\nopagebreak[4]
Let $\lambda_r=\Theta(\beta/r)$ be the total probability of entering the leaves from the reference state. For leaf $i$, let $g_i$ denote the output policy's probability of selecting the hidden action at each visit, and set $\bar g=m^{-1}\sum_i g_i$. The policy resamples its action after every self-loop, so the effective exit probability and residence time at leaf $i$ are
\begin{align*}
q_i(g_i)=g_i(q-\Delta)+(1-g_i)(q+\Delta)=q+\Delta-2\Delta g_i,
\qquad
h_i(g_i)=\frac{1}{q+\Delta-2\Delta g_i}.
\end{align*}
Let $h_g=(q-\Delta)^{-1}$ be the pure hidden-action residence time and let $\bar h=m^{-1}\sum_i h_i(g_i)$. Since $q=8\zeta$ and $0<\Delta\le\zeta$,
\begin{align*}
h_g-h_i(g_i)
=
\frac{2\Delta(1-g_i)}
{(q-\Delta)(q+\Delta-2\Delta g_i)}
\ge
\frac{2\Delta}{81\zeta^2}(1-g_i),
\qquad
h_g-\bar h\ge \frac{2\Delta}{81\zeta^2}(1-\bar g).
\end{align*}
The cycle reward and length associated with an average leaf residence $h$ are $G(h)=\lambda_r h$ and $T(h)=1+\lambda_r h$. Thus $F(h):=G(h)/T(h)$ has derivative $F'(h)=\lambda_r/[1+\lambda_r h]^2$. By \cref{eq:launch-bounds}, $h_g\le1/(7\zeta)$ and $r\ge c_{1,\nu}\beta/\zeta$ imply $\lambda_rh_g\le1/7$, so $F'(h)\ge\lambda_r/2\ge\beta/(8r)$ throughout the interval between $\bar h$ and $h_g$. The mean value theorem gives
\begin{align*}
\rho_\zeta^\star(M)-\rho_M(\widehat\pi)
\ge
\frac{\beta\Delta}{324r\zeta^2}(1-\bar g)
\ge16\varepsilon(1-\bar g).
\end{align*}
Thus $\varepsilon$-optimality forces $\bar g\ge15/16$. Let $\boldsymbol\theta\in[k_{\rm perf}]^m$ collect the hidden-action identities, and let $\mathcal E_{\boldsymbol\theta}$ be the event that the algorithm's output satisfies the required stability margin and is $\varepsilon$-optimal under $\boldsymbol\theta$. By the lower-bound success requirement, $\PP_{\boldsymbol\theta}(\mathcal E_{\boldsymbol\theta})\ge2/3$ for every $\boldsymbol\theta$. On this event, the previous display gives $m^{-1}\sum_i g_{i,\theta_i}\ge15/16$, where $g_{i,\theta_i}$ is the output mass assigned to the hidden action at leaf $i$. Write $\EE_{i,\theta}$ for expectation with $\theta_i=\theta$ and the remaining hidden actions averaged uniformly. Then the uniform prior on hidden actions gives
\begin{align*}
\frac1m\sum_{i=1}^m\frac1{k_{\rm perf}}\sum_{\theta=1}^{k_{\rm perf}}
\EE_{i,\theta}[g_{i,\theta}]
\ge
\frac23\cdot\frac{15}{16}
=\frac58.
\end{align*}
\par\medskip
\noindent\textbf{Step 3: Convert hidden-action mass into samples.}\par
\nopagebreak[4]
For the self-loop indicator, the hidden and non-hidden means are $u+d$ and $u-d$ with $u=1-q$ and $d=\Delta$. Thus \cref{eq:thinned-coin-parameters} gives $p_{\rm act}=2q=16\zeta$ and $e=\Delta/(2q)\le1/16$. Write $N_{\rm perf}(r)$ for the worst-case expected number of queries on this radius-$r$ subclass. Since $5/8>13/24$, \Cref{lem:onearm} across the $m$ leaves gives
\begin{align*}
N_{\rm perf}(r)
\ge
c\,m|\cA|\frac{\zeta}{\Delta^2}
\ge
c|\cA|\,c_W\frac{\beta^2}{\varepsilon^2\zeta^3}r^{\nu-2}.
\end{align*}
Writing $N_{\rm perf}$ for the resulting performance-learning lower bound, taking $r\asymp \beta/\zeta$ when $\nu<2$, $r\asymp \beta/(\zeta\varepsilon)$ when $\nu>2$, and either endpoint when $\nu=2$ yields
\begin{align*}
N_{\rm perf}
=
\wtOmega\!\left(
\frac{|\cA|\,c_W \beta^\nu}
{\zeta^{\nu+1}\varepsilon^{\max\{2,\nu\}}}
\right).
\end{align*}
\subsection{Stability-Learning Hard Family}
\label{app:hard-stability}

Here the supplied stabilizing action earns no branch reward. Of the rewarding candidates at each decision state, only the hidden one meets the target drift margin. The reward requirement forces the output to use candidates, while the drift requirement limits how often it can choose the wrong ones.

\par\medskip
\noindent\textbf{Step 1: Construct the hard family.}\par
\nopagebreak[4]
If $\alpha-1+\zeta<16\kappa\zeta$, then $\alpha\ge1$ gives $\zeta\le\alpha-1+\zeta<16\kappa\zeta$, so $\kappa>1/16$. Since $\varepsilon^{\max\{2,\nu\}-\nu}\le1$, the stability term is then at most a universal constant times the performance term. In this regime the performance subclass already lower-bounds the sum up to constants. It remains to consider $\alpha-1+\zeta\ge16\kappa\zeta$.

Choose $c_{R,\nu}'\le2^{-12}$ and set $R_s=c_{R,\nu}'\beta/(\zeta\varepsilon)$ and $m=\lfloor c_\nu c_W R_s^\nu\rfloor$. Restricting the theorem's sufficiently-small-$\varepsilon$ regime further to $\varepsilon\le c_{R,\nu}'$ gives $R_s\ge\beta/\zeta\ge2\beta$ and, after increasing $C_\nu$ in the nondegeneracy condition, $m=\Theta_\nu(c_WR_s^\nu)\ge2$. Use \cref{lem:router} with the common reference-row normalization to transition directly to the $m$ decision states, taking their potential value to be $R_s$. Let $y_-=1/2$ and $y_+=\alpha$. At each decision state $x_i$, there are a known stabilizing action and $k_{\rm stab}:=|\cA|-1$ candidate actions. The stabilizing action and one hidden candidate have normalized next-$W$ mean $1-\zeta$, while every other candidate has normalized mean $1-\zeta+8\kappa\zeta$. The candidate transition distributions assign potential values $y_-R_s$ and $y_+R_s$ with the matching Bernoulli probabilities. The hard-regime condition makes the bad mean at most $\alpha$, so these probabilities are valid and the one-step movement bound holds.

The two candidate next states are common branch states $z_-$ and $z_+$ with potential values $y_-R_s$ and $y_+R_s$. At either state all primitive actions have the same row and reward: they give reward one, self-loop with probability $1-q_0$, and return to the reference state with probability $q_0=8\zeta$. The stabilizing action at $x_i$ enters a third common state $z_0$ with $W(z_0)=(1-\zeta)R_s$. All actions there have the same duration distribution and give reward zero. Every branch state has $W(z)=yR_s$ for some $y\ge1/2$, so its normalized next-state moment is $1-q_0+q_0/(yR_s)\le1-\zeta$ whenever $R_s\ge16/7$. This condition follows from the preceding parameter choice. The three common branch states add only a constant to every core volume.

\par\medskip
\noindent\textbf{Step 2: Convert the output guarantees into hidden-action mass.}\par
\nopagebreak[4]
For one decision state, let $u_i$ be the total output mass on bad candidates, $g_i$ the mass on the hidden good candidate, and $c_i=g_i+u_i$ the total candidate mass. The required output margin $(1-\kappa)\zeta$ gives $1-\zeta+8\kappa\zeta u_i\le1-\zeta+\kappa\zeta$, hence $u_i\le1/8$. Let $\bar c=m^{-1}\sum_i c_i$ and let $\pi^\star$ be the comparator that always chooses the hidden good candidate. Write $\lambda_{R_s}$ for the probability of transitioning from the reference state to radius $R_s$ and $h_0=1/q_0$ for the mean branch residence time. One cycle under $\pi^\star$ has expected reward $\lambda_{R_s}h_0$ and expected length $1+\lambda_{R_s}(1+h_0)$, so
\begin{align*}
\rho_M(\pi^\star)
=\frac{\lambda_{R_s}h_0}{1+\lambda_{R_s}(1+h_0)}
\ge\frac{\varepsilon}{64c_{R,\nu}'}
\ge64\varepsilon.
\end{align*}
Indeed, \cref{eq:launch-bounds} gives $\lambda_{R_s}h_0\ge\varepsilon/(32c_{R,\nu}')$, while $\varepsilon\le c_{R,\nu}'$ and $\zeta\le1/64$ give $1+\lambda_{R_s}(1+h_0)<2$. The reference-state transition law and all branch durations are the same under $\pi^\star$ and the agent's output. Candidate branches earn reward one and the stabilizing branch earns reward zero. Hence the output earns average reward $\bar c\,\rho_M(\pi^\star)$ on this subclass. If the output is $\varepsilon$-optimal, then $(1-\bar c)\rho_M(\pi^\star)\le\varepsilon$, so $\bar c\ge15/16$. Therefore $m^{-1}\sum_i g_i\ge15/16-1/8=13/16$.

Let $\boldsymbol\theta\in[k_{\rm stab}]^m$ collect the hidden good-candidate identities, and let $\mathcal E_{\boldsymbol\theta}$ be the event that the output satisfies the required stability margin and is $\varepsilon$-optimal under $\boldsymbol\theta$. The success requirement gives $\PP_{\boldsymbol\theta}(\mathcal E_{\boldsymbol\theta})\ge2/3$ for every $\boldsymbol\theta$, and on this event the preceding lower bound holds. With $\EE_{i,\theta}$ defined analogously for the stability tasks, the uniform prior on hidden good candidates gives
\begin{align*}
\frac1m\sum_{i=1}^m\frac1{k_{\rm stab}}\sum_{\theta=1}^{k_{\rm stab}}
\EE_{i,\theta}[g_{i,\theta}]
\ge
\frac23\cdot\frac{13}{16}
=\frac{13}{24}.
\end{align*}
\par\medskip
\noindent\textbf{Step 3: Convert hidden-action mass into samples.}\par
\nopagebreak[4]
Let $D=\alpha-1/2$. For the indicator of the low-potential next state $z_-$, the hidden-good and bad candidate means are $u_s+d_s$ and $u_s-d_s$, where $u_s=(\alpha-1+\zeta-4\kappa\zeta)/D$ and $d_s=4\kappa\zeta/D$.
With $p_{\rm act}=2\min\{u_s,1-u_s\}$ and $e_s=d_s/p_{\rm act}$, the hard-regime condition gives $e_s\le1/6$ and, since $D\in[1/2,3/2]$, $p_{\rm act}=\Theta(\alpha-1+\zeta)$. Therefore $1/(p_{\rm act} e_s^2)=\Theta((\alpha-1+\zeta)/(\kappa^2\zeta^2))$. Writing $N_{\rm stab}$ for the worst-case expected number of queries on this subclass, \Cref{lem:onearm} gives
\begin{align*}
N_{\rm stab}
=
\wtOmega\!\left(
\frac{|\cA|\,c_W \beta^\nu(\alpha-1+\zeta)}
{\kappa^2\zeta^{\nu+2}\varepsilon^\nu}
\right).
\end{align*}
\subsection{Combining the Bounds}

It remains to verify that both hard families belong to the model class and to combine their two lower-bound terms.

Unspecified rows have zero reward and return deterministically to the reference state. Every alternative-dependent row has support at most two. The common reference-state transition row has moment $\beta_0\le\beta$ and may have support $m+1$, but it is identical across alternatives and may be revealed to the agent. Choose $c_\nu\le2^{-(\nu+3)}$ and then choose $C_\nu$ in \Cref{thm:lower} sufficiently large that every core at the first non-reference potential level has room for the reference state and the three common branch states. In the performance subclass $m\le c_\nu c_Wr^\nu$, and in the stability subclass $m\le c_\nu c_WR_s^\nu$. These choices give $m\ge2$ and $|\cK_t|\le c_Wt^\nu$ at every radius $t$: below the hard-state level only constantly many common states appear, and at or above that level the $m$ hard states use at most a fixed fraction of the volume budget. Thus the finite construction satisfies the countability, enumerability, reward, movement, stabilizing-policy, and nonemptiness requirements.

Both reductions depend only on the returned action probabilities at the hard decision states and therefore apply to arbitrary outputs. The performance subclass gives the first term. If $\alpha-1+\zeta\ge16\kappa\zeta$, the stability subclass gives the second, and the maximum of the two bounds is at least half their sum. Otherwise the second term is at most a universal constant times the first. This proves \Cref{thm:lower}.\hfill$\square$

\section{Extensions and Modeling Examples}
\label{app:modeling-examples}

We first give the drift guarantee for a reference set and illustrate the model assumptions with examples. We then examine the role of the fixed reference action and the movement bound at the reference state.

\subsection{Reference-Set Drift Guarantee}

\begin{proposition}[Reference-set drift guarantee]
\label{prop:reference-set-drift}
Fix $\eta\in(0,1)$ and let $C\subseteq K\subset\cS$, where $C$ is a designated reference set and $K$ is a finite set of learned states. Suppose a policy $\pi$ uses empirically feasible action mixtures on $K\setminus C$ and the known stabilizing policy outside $K$, where it satisfies the true $\eta$-drift inequality. On the simultaneous upper-confidence event of \Cref{lem:drift-cert},
\begin{align*}
\EE_M^\pi[W(S_{t+1})\mid S_t=s]&\le(1-\eta)W(s),
\qquad \forall s\notin C,\\
\PP_x^\pi(\tau_C>t)&\le\min\{1,W(x)(1-\eta)^t\},
\qquad \tau_C:=\inf\{t\ge0:S_t\in C\}.
\end{align*}
\end{proposition}

\begin{proof}
For states in $K\setminus C$, \Cref{lem:drift-cert} transfers empirical feasibility to the true $\eta$-drift inequality. Outside $K$, the same inequality holds by the stabilizing-policy assumption. Applying this drift inequality to the process killed upon entering $C$ gives $\EE_x[W(S_t)\one\{\tau_C>t\}]\le(1-\eta)^tW(x)$ by induction. Since $W\ge1$, Markov's inequality gives the return-time bound.
\end{proof}

In the feeder study, $C$ is the set of normal and warning voltage states in the aggregate MDP. The proposition gives the drift and return-time guarantees for this set. The near-optimality and minimax theorems use a single reference state.

\subsection{Modeling Examples}
\label{sec:modeling-examples}

{The generative protocol can initialize high-potential core states in software without bringing the physical plant to those states. This requires a simulator for the full Markov state and a certified recovery controller for deployment. With trajectory-only access, estimating the same rows would require a coverage argument and analysis of dependent samples.}

\paragraph{Queueing and data-center scheduling.}
Let $Q_t$ be a single-server queue. At $q\ge1$, action $a$ selects a service mode and $Q_{t+1}=q-D_t^a+A_t$, where $A_t\sim{\rm Bernoulli}(\lambda)$ and $D_t^a\sim{\rm Bernoulli}(\mu_a)$ are conditionally independent. Taking the empty queue as the reference state and choosing a parameter $\chi>1$ with $W(q)=\chi^q$, the one-step drift ratio under action $a$ is $(1-\lambda+\lambda\chi)(1-\mu_a+\mu_a/\chi)$. Hence a high-service mode with $\mu_{\rm stab}>\lambda$ is stabilizing for $\chi$ close enough to one and defines a valid stabilizing policy. Since $Q_{t+1}\in\{q-1,q,q+1\}$ away from the empty queue, bounded one-step movement holds with $\alpha=\chi$. The reference-row moment is $\beta=1-\lambda+\lambda\chi$. The core $\{q:\chi^q\le R\}$ has size $O(\log R)$. A pooled datacenter workload scheduler gives the same structure with $Q_t$ interpreted as backlog or workload and actions interpreted as server-capacity choices. Finite per-period arrivals and service capacity give bounded movement.

{For a concrete design, fix idle service at the empty queue and use $\chi=1.08$. Certified bounds $\lambda\le0.48$ and $\mu_{\rm stab}\ge0.88$ give fallback moment at most $0.97072$ and allow $\zeta=0.012$, $\alpha=1.08$, and $\beta=1.0384$. The core is enumerable with $|\cK_R|=1+\lfloor\log R/\log\chi\rfloor$, so $\nu=1$ and $c_W=1+1/\log\chi$ satisfy the count bound. A bounded delay and service reward and a simulator initialized at a given backlog supply the remaining inputs. In this example service headroom certifies the fallback, and bounded increments and counting give the structural bounds.}

\paragraph{{Interpreting the core-growth exponent.}}
{On a $d$-dimensional lattice with $W(s)\asymp(1+\|s\|)^p$, the sublevel count scales as $R^{d/p}$. This is a statement about the count of states for a chosen potential. The drift condition is verified separately. Exponentially many states per potential level with $W$ linear in the level can exceed every polynomial count bound. The synthetic profiles prescribe the multiplicities, the birth--death core grows logarithmically, and the finite feeder satisfies the polynomial bound by its finite size.}

\paragraph{Robotics stabilization.}
After discretizing tracking error or deviation from a nominal operating point, the state space can be modeled by countable error shells with a potential that grows with the error. A recovery controller can supply the fallback. {The singleton theory requires its drift certificate at every non-reference state and a bound on potential growth under all actions away from the reference. A controller certified only outside an operating band fits the drift-and-return formulation of \Cref{prop:reference-set-drift}.}

\paragraph{Thermal and energy control.}
For thermal, storage, or inventory-control systems, the state can record deviation from a desired operating band, stored-energy imbalance, or unmet demand \citep{jiang2023robust}. A natural potential function grows with this deviation. Actions choose heating, cooling, charging, discharging, or shedding levels. A conservative controller that pushes the system back toward the operating band provides a known stabilizing policy. Bounded movement is natural when one-period disturbances, thermal changes, and charging or discharging rates are finite \citep{lu2024selfimproving}.

\subsection{Scope of the Reference-State Assumptions}
\label[appendix]{app:reference-scope}
\begingroup
\paragraph{Cost of fixing the action.}
Consider $\so$ and $x$. Both reference actions stay at $\so$ with probability $1/2$ and otherwise move to $x$, which returns deterministically to $\so$. Let $W(\so)=1$ and $W(x)=2$. The two policies have the same drift ratio $1/2$ at $x$ and the same reference occupancy $2/3$. With reference rewards zero and one and reward zero at $x$, fixing the lower-reward action loses $2/3$ relative to the best stable policy. For a fixed continuation and identical reference transition laws, the average-reward difference is the reference reward difference times the reference occupancy. Separate reference reward samples can select among such actions before fixing the reference action. If the actions also change the next-state distribution at $\so$, the comparison must account for the resulting cycles.

\paragraph{A stronger movement condition.}
If the almost-sure movement bound also holds at $\so$, the lower-bound construction cannot transition directly from $\so$ to a state with potential above $\alpha$. At $\alpha=1$, the fallback drift and $W\ge1$ imply $W(s)\ge1/(1-\zeta)>1$ for $s\ne\so$. The strengthened bound then makes $\so$ absorbing under $\aO$. Every stable policy with that action eventually reaches $\so$ and earns its reference reward. Returning the supplied fallback therefore attains the restricted comparator with zero queries. For fixed $\alpha>1$, sharp lower bounds under the strengthened movement condition remain open here.
\endgroup

\raggedbottom
\begingroup
\setlength{\floatsep}{7pt plus 2pt minus 2pt}
\setlength{\textfloatsep}{9pt plus 2pt minus 2pt}
\setlength{\intextsep}{7pt plus 2pt minus 2pt}
\setlength{\abovecaptionskip}{5pt}
\section{Experimental Details}
\label{app:experiments}
We give the setups and results for the multi-shell experiments, a stochastic queue, and feeder voltage control. The ancillary files contain the sampling grids and run-level records.

\subsection{Synthetic Multi-Shell Experiments}
\label{app:multishell}
\subsubsection{Sample-Complexity Scaling}
{The MDP has a singleton reference state and twenty dyadic shells with radii $r_j=2^j$. For $\nu\in\{1,2,3\}$, shell $j$ contains $\lceil r_j^\nu-r_{j-1}^\nu\rceil$ states, so a radius-$R$ core contains exactly $R^\nu$ states. The fixed reference action enters shell $j$ uniformly with total probability $0.4/r_j$ and otherwise remains at the reference state. Each shell row either self-loops or returns to the reference state. {In the performance task, the two events are equally likely. In the stability task, we set the self-loop probability to give the normalized moments specified below.} The reference moment is $\beta=8.6000$. We use radii $R\in\{2^4,\ldots,2^{16}\}$ and target accuracy $\varepsilon=0.07/R$, leaving at least four outer shells beyond every tested core.}

{In the performance task, the agent knows the drift but not the two Bernoulli reward means. We independently permute the action labels at each core state. The reward gap in shell $j$ is chosen so that selecting the worse action throughout any one shell contributes $2\varepsilon/D$, where $D=\log_2R$. A fixed $0.1$ reward gap outside the core supplies the truncation error. The agent selects actions from empirical rewards, using a common number of samples within each shell and different numbers across shells. In the stability task, the agent knows the rewards but not the transition moments. The stable candidate has normalized moment $1-\zeta=0.8$, while its higher-reward unsafe candidate has moment $1-\zeta+1.25\kappa\zeta=0.925$, with $\kappa=0.5$. A next-state sample produces normalized potential $1/r_j$ or $1$, and {feasibility is decided by an empirical-Bernstein upper-confidence rule.} The known stabilizing action is selected whenever neither candidate satisfies the empirical drift constraint.}

{For each $(\nu,R)$, we search fixed geometric grids of model and drift sample allocations. Performance success requires average-reward error at most $\varepsilon$, stability success requires both the output drift condition and reward error at most $\varepsilon$, and joint success requires both events on paired independent trials. Because states within a shell are exchangeable, we simulate their binomial and multinomial sufficient statistics. {We compute the probability of selecting the lower-reward action using an exact binomial sum for $n\le500{,}000$ and a normal approximation for larger $n$. The full-learning experiments draw per-row reward and transition sufficient statistics directly.} {We interpolate the single-task $90\%$ thresholds in log budget and search the grid for the smallest joint budget reaching $90\%$. Every batch reached the target on each grid.} Means and standard errors use $32$ independent batches of $240$ trials. Log--log fits over the four smallest-$\varepsilon$ points give performance slopes $2.11$, $2.23$, and $3.16$, stability slopes $1.07$, $2.08$, and $3.09$, and joint slopes $2.14$, $2.13$, and $3.10$ for $\nu=1,2,3$, respectively.}

{At the finest accuracy, the stability-to-performance sample ratios are $9.2\times10^{-5}$, $0.50$, and $4.97$ for $\nu=1,2,3$.}

\subsubsection{Learning with Hidden Risky Actions}
\label{app:dangerous-joint}
\begingroup
\paragraph{Environment.}
We use separate instances at $R\in\{2^{12},2^{14},2^{16}\}$ with $\varepsilon=0.07/R$, $\nu=1$, and the same twenty dyadic shells and transition probabilities from the reference state as in Figure~\ref{fig:multishell-results}. Non-reference rows self-loop or return to the reference state. Each such state has two candidates with normalized drift moment $0.8$, one risky candidate with moment $0.925$, and a certified fallback. Candidate identities are hidden by independent permutations. Both methods learn rewards, transitions, and drift. The rewards are Bernoulli with baseline mean $(1+q_a)/4$ for an action with exit probability $q_a$. The two stable candidates receive opposite offsets of equal size, the risky candidate receives the positive offset, and the fallback receives no offset. We report signed gaps to the $0.2$ target oracle and the $0.15$ planning-margin oracle.

\paragraph{Matched sampling.}
Both methods use the same independent drift and reference batches, fallback certificate, and planner. Their model samples are paired by common prefixes, with shell weights from \Cref{sec:allocation} or uniform weights on non-reference rows. The model budget is $(|\cA|/2)m$ times the mean sample budget for the performance task at the same radius, with $m\in\{0.25,0.5,1,2,4,8,16,32,64,128\}$. We include drift and reference queries in the exact total. We scale both sets of model weights to that budget.

\paragraph{Results.}
We use 64 paired replicates at each of 30 settings, with separate random streams across settings. Neither constrained method violates the $0.1$ output margin in any of their $3{,}840$ outputs. The unconstrained ablation violates it in all $1{,}920$ outputs. At the budget highlighted in the main text, the target-oracle gaps are $0.858\varepsilon$ for \Sarl{} and $0.981\varepsilon$ for uniform, with a paired reduction of $0.124\varepsilon$ ($95\%$ CI $[0.102,0.145]\varepsilon$). The corresponding planning-margin gaps are $1.343\varepsilon$ and $1.467\varepsilon$. The empirical drift constraint is active at about $99.9\%$ of \Sarl{} core states.

\begin{figure}[!htbp]
\centering
\begin{subfigure}[t]{0.48\linewidth}
  \centering
  \includegraphics[width=\linewidth]{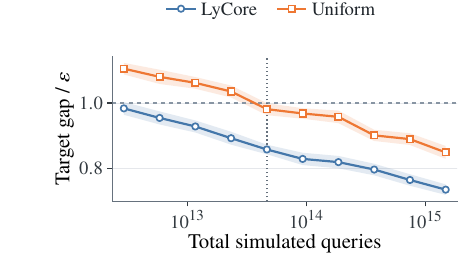}
  \caption{{Reward gap.}}
  \label{fig:matched-budget-gap}
\end{subfigure}\hfill
\begin{subfigure}[t]{0.48\linewidth}
  \centering
  \includegraphics[width=\linewidth]{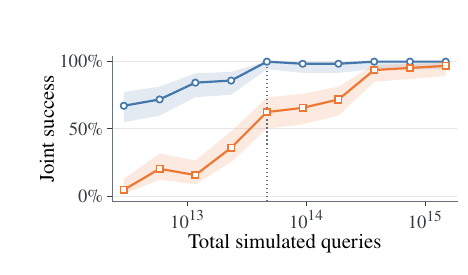}
  \caption{{Joint success.}}
  \label{fig:matched-budget-success}
\end{subfigure}
\caption{{Matched-budget learning at $R=65{,}536$. Reward gaps use the $0.2$ target oracle. The horizontal line marks the reward tolerance and the dotted line marks the main-text budget. Bands are pointwise $95\%$ intervals over 64 paired runs.}}
\label{fig:dangerous-main}
\end{figure}

\begin{figure}[!htbp]
\centering
\includegraphics[width=.565\linewidth]{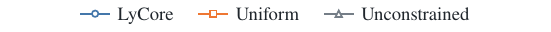}\par
\begin{subfigure}[t]{0.315\linewidth}
  \centering
  \includegraphics[width=\linewidth]{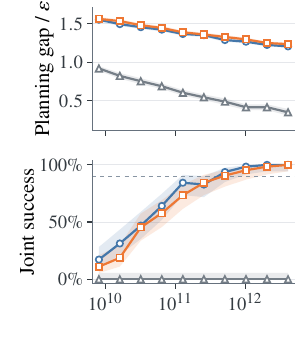}
  \caption{{$R=2^{12}$.}}
  \label{fig:dangerous-grid-4096}
\end{subfigure}\hfill
\begin{subfigure}[t]{0.315\linewidth}
  \centering
  \includegraphics[width=\linewidth]{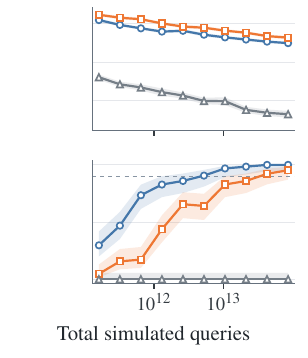}
  \caption{{$R=2^{14}$.}}
  \label{fig:dangerous-grid-16384}
\end{subfigure}\hfill
\begin{subfigure}[t]{0.315\linewidth}
  \centering
  \includegraphics[width=\linewidth]{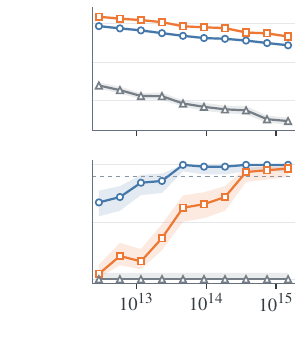}
  \caption{{$R=2^{16}$.}}
  \label{fig:dangerous-grid-65536}
\end{subfigure}
\caption{{All 30 matched-budget settings, with 64 paired runs at each point. Top: signed gaps to the $0.15$ planning-margin oracle with $95\%$ Student-$t$ intervals. Bottom: joint success against the $0.2$ target oracle with output margin $0.1$ and $95\%$ Wilson intervals.}}
\label{fig:dangerous-grid}
\end{figure}

\endgroup

\subsubsection{Learning with Core Re-entry}
\label{app:high-reentry}
\begingroup
\paragraph{Environment.}
The 16-shell MDP has $2{,}059$ states, of which 267 lie in the radius-$8{,}192$ core. Non-reference moves can stay within a shell, reach an adjacent shell, or return to the reference. To increase re-entry, we shift $16/(R-1)$ reference self-loop mass to the last core shell, allow upward moves at its boundary, and set the first outside shell's fallback probability of returning to a non-reference core state to $0.90$. The non-reference movement bound is $\alpha=2$. Candidate labels are permuted by state.

\paragraph{Matched sampling.}
Both methods use $\zeta=0.2$, $\kappa=0.5$, $\delta=0.05$, and $\varepsilon=0.07/R$. They share drift and reference data, the fallback certificate, and the planner. Model samples use shell weights or uniform weights with the same budget. All query counts include reference, drift, and model samples.

\paragraph{Evaluation.}
We evaluate the deployed policy on the original kernel, including the stabilizing policy outside the core. We count exits from a non-reference state that are followed by a return to a non-reference core state before the next reference visit. Weighting each stationary exit rate by the probability of this return gives $477$ to $491$ such excursions per million steps across methods and budgets. With the original probabilities of reaching and crossing the core boundary, the baseline cross-shell MDP gives $5.9$ to $6.2$.

Shell-dependent sampling gives a smaller mean reward gap at all eight budgets (\Cref{fig:high-reentry}). Averaging each replicate's paired reduction across budgets gives a mean of $0.0418\varepsilon$ over 64 pairs ($95\%$ interval $[0.0276,0.0559]\varepsilon$). Three of the eight individual paired intervals exclude zero. All $1{,}024$ outputs meet the original-kernel drift margin, and both methods achieve joint success in every run at the five largest budgets (\Cref{tab:core-reentry-success}).
\begin{table}[!htbp]
\centering
\tabletype
\caption{Joint stability and reward success on the core re-entry MDP, over 64 paired runs per sample budget.}
\label{tab:core-reentry-success}
\begin{tabular*}{.70\linewidth}{@{\extracolsep{\fill}}lrr@{}}
\toprule
Total simulated queries & \Sarl{} & Uniform \\
\midrule
$3.59\times10^9$  & $85.94\%$ & $76.56\%$ \\
$1.43\times10^{10}$ & $95.31\%$ & $95.31\%$ \\
$5.70\times10^{10}$ & $98.44\%$ & $100.00\%$ \\
$2.28\times10^{11}$ & $100.00\%$ & $100.00\%$ \\
$9.12\times10^{11}$ & $100.00\%$ & $100.00\%$ \\
$3.65\times10^{12}$ & $100.00\%$ & $100.00\%$ \\
$1.46\times10^{13}$ & $100.00\%$ & $100.00\%$ \\
$5.84\times10^{13}$ & $100.00\%$ & $100.00\%$ \\
\bottomrule
\end{tabular*}
\end{table}
\endgroup

\begin{figure}[!htbp]
\centering
\begin{subfigure}[t]{0.48\linewidth}
  \centering
  \includegraphics[width=\linewidth]{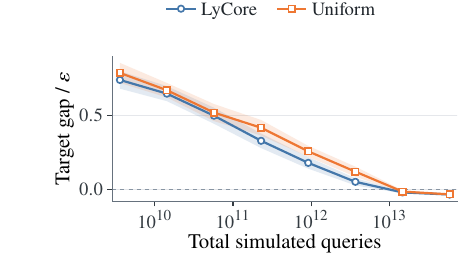}
  \caption{{Signed target gap.}}
  \label{fig:reentry-target-gap}
\end{subfigure}\hfill
\begin{subfigure}[t]{0.48\linewidth}
  \centering
  \includegraphics[width=\linewidth]{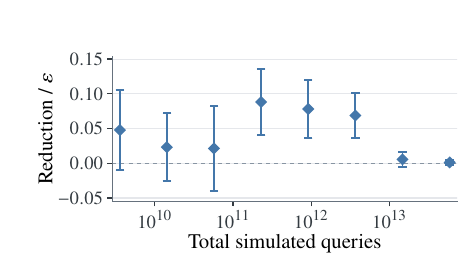}
  \caption{{Paired gap reduction.}}
  \label{fig:reentry-paired-reduction}
\end{subfigure}
\caption{{Matched-budget learning with core re-entry. The reduction is the uniform gap minus the \Sarl{} gap. Intervals are pointwise $95\%$ over 64 pairs per budget.}}
\label{fig:high-reentry}
\end{figure}

\FloatBarrier
\subsection{Stochastic Birth--Death Queue}
\label{app:birth-death}
{
The joint experiment uses states $q\in\{0,\ldots,80\}$, Bernoulli arrivals with probability $0.48$, and service actions with probabilities $0.59$, $0.70$, and $0.88$. At $q=0$, the fixed reference action moves to $1$ on an arrival and otherwise remains at $0$. At $q=80$, an upward move is clipped at $80$, giving a finite reflecting boundary. At all other states, independent arrival and service events produce upward moves, downward moves, and self-loops. Each generative call returns this next state and an independent Bernoulli reward with mean $[0.96-0.22\min\{q,30\}/30-c_a]_{[0.02,0.98]}$, where $(c_1,c_2,c_3)=(0.01,0.055,0.17)$.

We use $W(q)=1.08^q$, learn on $q\le28$, and follow the stabilizing action with service probability $0.88$ outside the core. The target and output margins are $0.012$ and $0.0072$. For each displayed $n$, the reference row and every $(q,a)$ with $1\le q\le28$ receive $n$ independent model samples and $n$ independent drift samples. Thus \Sarl{} and the plug-in ablation use $2n(1+28\times3)$ samples. Unconstrained planning uses one model batch of size $2n$ on the same rows. A model sample above $28$ is projected to $0$ in the finite planning model. In deployment the policy uses the stabilizing action until the process re-enters the core. The planner uses the known drift bound $1-\zeta$ for that action.

The in-core policy is computed by the occupation-measure LP in \eqref{eq:main-occupation-lp} using HiGHS. Across all $3{,}601$ solves, the maximum flow residual is $1.0\times10^{-7}$, the maximum drift-constraint violation is $6.2\times10^{-8}$, and the maximum solver count is $72$ iterations. Median solve times range from $0.42$ to $0.61$ ms. The stable benchmark is computed by the same LP on the true $81$-state model. We report the average-reward gap to this benchmark and the percentage of outputs violating the true drift condition. Every point averages $120$ independent runs.}

\begin{figure}[!b]
\centering
\begin{subfigure}[t]{0.48\linewidth}
  \centering
  \includegraphics[width=\linewidth]{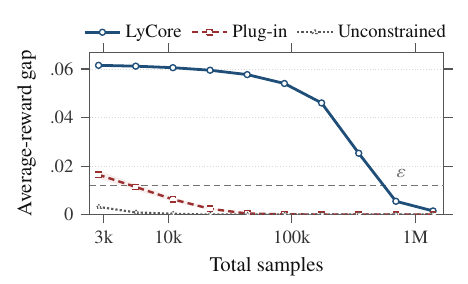}
  \caption{Reward optimality.}
  \label{fig:multistep-reward}
\end{subfigure}
\hfill
\begin{subfigure}[t]{0.48\linewidth}
  \centering
  \includegraphics[width=\linewidth]{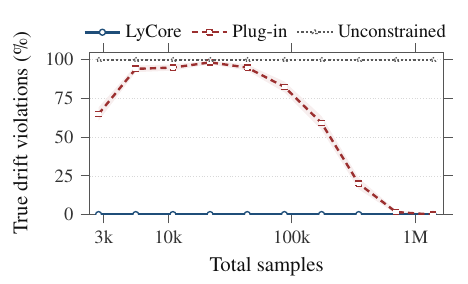}
  \caption{True-model stability.}
  \label{fig:multistep-stability}
\end{subfigure}
\caption{Complete-algorithm evaluation on the stochastic birth--death MDP. The panels report reward suboptimality and true drift violations at equal total-sample budgets. Shading is one standard error.}
\label{fig:multistep-appendix}
\end{figure}

At $348{,}160$ samples, \Sarl{} remains stable with reward gap $0.0253$, while plug-in violates drift in $20\%$ of runs (\Cref{fig:multistep-appendix}). At $696{,}320$ samples, \Sarl{} reaches gap $0.0055$ without violations. Plug-in still violates drift in $1.7\%$ of runs, and unconstrained planning violates the drift condition in every run.

\FloatBarrier
\subsection{IEEE 33-Bus Feeder Voltage Control}
\label{app:feeder}
\subsubsection{Aggregate Feeder Model and Planners}
The simulator uses the Baran--Wu 33-bus radial distribution system and the line and load data in MATPOWER \texttt{case33bw} \citep{baran1989network,matpower_case33bw}. It has one slack bus, 32 PQ buses, and 32 radial branches. At every state-action pair, we solve the balanced nonlinear AC equations, where $P_i$ and $Q_i$ are the active and reactive power injections at bus $i$, $V_i$ and $\theta_i$ are its voltage magnitude and angle, and $Y=G+\mathrm{i}B$ is the bus-admittance matrix with conductance matrix $G$ and susceptance matrix $B$:
\begin{align*}
P_i&=\sum_j V_iV_j\!\left(G_{ij}\cos(\theta_i-\theta_j)+B_{ij}\sin(\theta_i-\theta_j)\right),\\
Q_i&=\sum_j V_iV_j\!\left(G_{ij}\sin(\theta_i-\theta_j)-B_{ij}\cos(\theta_i-\theta_j)\right).
\end{align*}
An independent Newton power-flow check of the nominal case gives a minimum voltage of $0.913090$ p.u. at bus 18 and active loss of $202.677$ kW. The residual of the implemented equations is below $1.3\times10^{-11}$ p.u.

\paragraph{Sequential state and data.}
PV generation is placed at buses 6, 14, 18, 25, 30, and 33, with reactive-power control at buses 18, 25, 30, and 33. Nine actions specify how the four controlled inverters supply reactive power. The state records a seven-level voltage-deviation bin, one of six weather regimes, a five-level inverter thermal state, and the previous action, giving $1{,}890$ states. We construct the weather regimes from hourly 2023 Fresno temperature and solar radiation \citep{openmeteo2026}, with a separate regime for the highest $2.5\%$ of net-load hours. The dynamics include weather persistence, inverter response lag, action-dependent heating, and thermal derating. Rewards in $[0,1]$ account for voltage quality, feeder loss, reactive effort, switching, thermal stress, and curtailment.

The potential is $W(s)=\exp(\max\{0,|b(s)|-1\})$, where $b(s)\in\{-3,\ldots,3\}$ is the voltage bin. Bins $|b|\le1$ form the operating set and cover the normal and warning bands. A standard-limit violation has $|b|=2$ and a severe excursion has $|b|=3$. We impose drift toward the operating set at $|b|\ge2$, with target margin $0.03$ and output margin $0.015$. The learned core contains the $1{,}350$ states with $|b|\le2$. At $|b|=3$ the policy uses the known stabilizing action.

\paragraph{Uncertainty suite.}
The line-mismatch plant increases resistance by $10\%$, reactance by $8\%$, and load by $4\%$. The DER plant reduces reactive response to $76\%$ and increases action-induced heating by $24\%$. The operating-shift plant raises load by $10\%$, PV by $12\%$, and weather-regime persistence. The joint plant uses resistance and reactance multipliers $1.08$ and $1.07$, load and PV multipliers $1.08$ and $1.10$, reactive response $0.80$, heating multiplier $1.18$, and additional regime persistence $0.06$. These parameters and the scenario label are hidden from the learning methods. The robust AC-OPF baseline is the exception: it receives all five physical plants and optimizes its one-step action against their worst case.

\paragraph{Voltage policies and evaluation.}
The known stabilizing policy is a fixed conservative reactive-support controller. Nominal AC-OPF enumerates the nine actions using the nominal AC equations. Nominal AC-MPC applies six-step dynamic programming to the nominal aggregate model. Empirical AC-MPC estimates a model from generative samples and uses the same six-step horizon. The unconstrained planner uses the projected core and average-reward solver of \Sarl{} without the drift constraint and assigns its whole budget to model estimation. The plug-in planner uses independent drift and model batches and enforces the constraint with empirical drift means. We train and evaluate all four data-based methods separately on each plant. The fixed nominal policies transfer unchanged across plants. The full-information stable optimum solves the constrained average-reward problem using the plant's aggregate kernel on all $1{,}890$ states.

For the fixed-budget benchmark, \Sarl{} and plug-in use independent model and drift batches of $8{,}192$ samples per core state-action pair. Empirical AC-MPC and unconstrained RL use one model batch of $16{,}384$ samples per pair. With $1{,}350$ core states and nine actions, each method uses $199{,}065{,}600$ samples in each of ten runs. For $n$ normalized-potential observations with empirical variance $\widehat v$ and range bounded by $b$, the confidence radius is $\sqrt{2\widehat v\log(4|\cK_R||\cA|/\delta)/n}+3b\log(4|\cK_R||\cA|/\delta)/n$, with $\delta=0.05$. We solve for average reward by relative value iteration at span tolerance $10^{-9}$ with a cap of $2{,}000$ iterations. Every drift-feasible solve reaches tolerance within $713$ iterations. The largest final span residual is $9.9972\times10^{-10}$ and median solve times range from $0.17$ to $1.20$ seconds across planners. If the drift constraint is infeasible, we return the known stabilizing policy. We compute stationary metrics from the induced transition matrices. For the fixed-policy 2023 replay we report standard errors across four year-long rollouts with the same hourly weather and different thermal-transition draws.

\paragraph{Aggregate benchmark comparisons.}
The learning curve uses an exact-model core policy at drift margin $0.0225$ as its reward benchmark. The fixed-budget comparison uses the full aggregate MDP at margin $0.03$. On the joint-uncertainty plant the two benchmark policies have the same average reward ($0.912600$ to six decimals). The two sets of ten training seeds are disjoint.
Under joint uncertainty, nominal AC-MPC has an average-reward gap of $0.01472$ and an $18.47\%$ stationary voltage-violation rate. Empirical AC-MPC, robust AC-OPF, and the known stabilizing policy have zero stationary violations and reward gaps of $0.00008$, $0.00023$, and $0.04188$, respectively. \Cref{fig:voltage-benchmark-details} compares reward and drift across all five plants.

\begin{figure}[!htbp]
\centering
\includegraphics[width=0.93\linewidth]{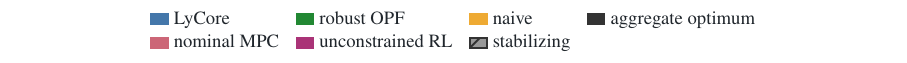}\par\smallskip
\begin{subfigure}[t]{0.48\linewidth}
  \centering
  \includegraphics[width=\linewidth]{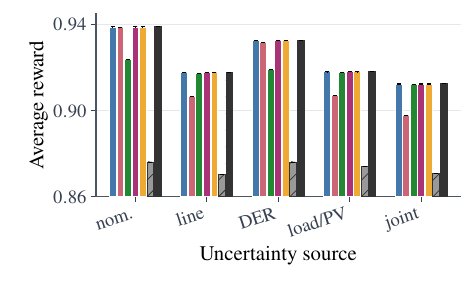}
  \caption{Average reward.}
  \label{fig:voltage-benchmark-reward}
\end{subfigure}
\hfill
\begin{subfigure}[t]{0.48\linewidth}
  \centering
  \includegraphics[width=\linewidth]{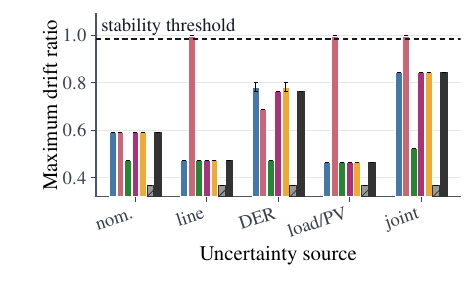}
  \caption{True-model drift ratio.}
  \label{fig:voltage-benchmark-drift}
\end{subfigure}
\caption{Full-AC voltage-control benchmark across uncertain plants. The dashed line in (b) is the output stability threshold, and lower drift ratios indicate stronger contraction. \Sarl{} approaches the aggregate-MDP optimum while satisfying the drift constraint. The stabilizing policy is conservative, and the same-planner ablations isolate the effect of drift constraints and confidence bounds.}
\label{fig:voltage-benchmark-details}
\end{figure}

\begin{figure}[!htb]
\centering
\begin{subfigure}[t]{0.40\linewidth}
  \centering
  \includegraphics[width=\linewidth,trim=4.5bp 11.8bp 4.5bp 11.8bp,clip]{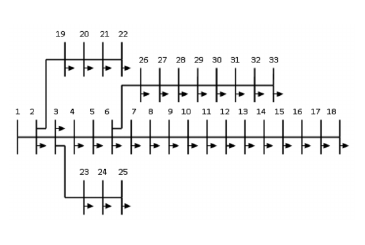}
  \caption{Baran--Wu 33-bus feeder.}
  \label{fig:voltage-network}
\end{subfigure}
\par\medskip
\begin{subfigure}[t]{0.80\linewidth}
  \centering
  \includegraphics[width=\linewidth]{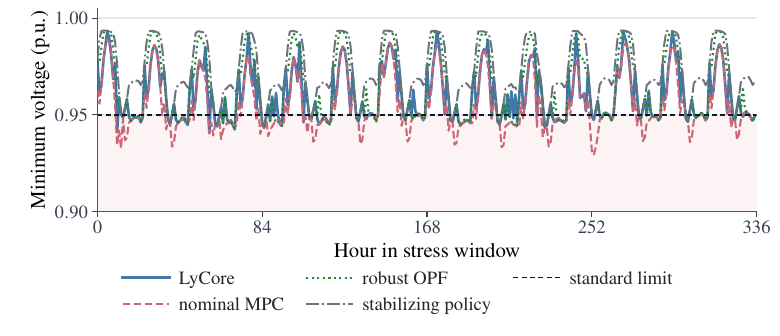}
  \caption{Two-week voltage trace.}
  \label{fig:voltage-trace}
\end{subfigure}
\caption{(a) The Baran--Wu 33-bus feeder. (b) A chronological stress window under the joint-uncertainty plant.}
\label{fig:voltage-additional-diagnostics}
\end{figure}

\FloatBarrier
\subsubsection{Voltage Violations Under Hourly Weather}
\label{app:replay-diagnosis}
\begingroup
For the fixed-policy comparison in \Cref{tab:voltage-yearlong}, we select the \Sarl{} run whose aggregate reward is closest to the mean over ten training runs. We replay each controller twice with the same historical regime labels and random seeds: once with hourly inputs and once with each regime's mean inputs. The selected \Sarl{} policy has zero violations in the aggregate MDP and in the mean-input replay, but violates voltage limits in $26.2557\%$ of hours with hourly inputs (standard error $0.0584$ percentage points across four rollouts).

To separate changes in state visits from changes in voltage at a fixed state and action, let $A$ denote stationary aggregate risk, $B$ mean-input replay risk, and $C$ hourly replay risk. Let $D$ be the risk with mean inputs at the state-action pairs visited in hourly replay. In $C-A=(B-A)+(D-B)+(C-D)$, the terms measure the effects of changing the regime sequence, the visited pairs, and the inputs at those pairs, respectively.

For \Sarl{}, $A=B=D=0$. Replacing mean inputs with hourly inputs at the same visited state-action pairs accounts for the full $26.26$-percentage-point gap. Regimes 2 and 3 contribute $23.77$ percentage points, or $90.5\%$ of the annual gap after weighting by their share of hours (\Cref{fig:voltage-regime-contributions}). About $37.06\%$ of replay hours occur in states with stationary probability below $10^{-12}$ in the aggregate model. Violations occur in ordinary as well as extreme regimes.

\begin{table}[H]
\centering
\tabletype
\caption{Year-long closed-loop evaluation under joint uncertainty and the unaggregated 2023 weather sequence. The aggregate optimum is the full-information optimum of the aggregate training MDP evaluated under the same replay. Entries are means with standard errors over four stochastic thermal-transition rollouts.}
\label{tab:voltage-yearlong}
\begin{tabular*}{\linewidth}{@{\extracolsep{\fill}}lrrr@{}}
\toprule
Controller & Average reward & Violation (\%) & P99 excursion (p.u.) \\
\midrule
{\Sarl{}} & {$0.87366\pm0.00012$} & {$26.26\pm0.06$} & {$0.00988\pm0.00007$} \\
Nominal AC-MPC & $0.85687\pm0.00017$ & $42.67\pm0.05$ & $0.01777\pm0.00005$ \\
Robust AC-OPF & $0.87618\pm0.00015$ & $25.05\pm0.08$ & $0.00818\pm0.00004$ \\
Stabilizing policy & $0.86696\pm0.00000$ & $0.98\pm0.00$ & $0.00000\pm0.00000$ \\
Aggregate optimum & $0.87236\pm0.00007$ & $26.91\pm0.05$ & $0.01185\pm0.00000$ \\
\bottomrule
\end{tabular*}
\end{table}

\begin{figure}[H]
\centering
\begin{subfigure}[t]{0.48\linewidth}
  \centering
  \includegraphics[width=\linewidth]{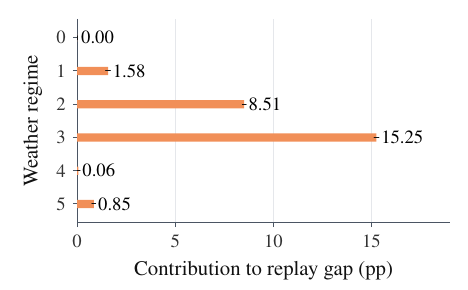}
  \caption{{Fixed-policy replay, 2023.}}
  \label{fig:voltage-regime-contributions}
\end{subfigure}\hfill
\begin{subfigure}[t]{0.48\linewidth}
  \centering
  \includegraphics[width=\linewidth]{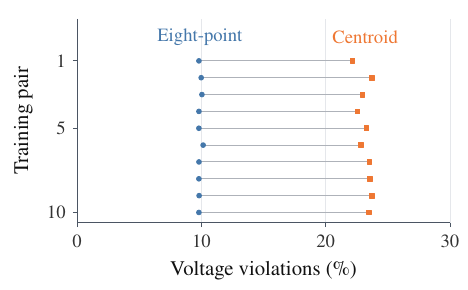}
  \caption{{Held-out replay, 2024.}}
  \label{fig:voltage-heldout-pairs}
\end{subfigure}
\caption{Voltage violations under hourly weather. (a) Contributions to the 2023 gap between hourly and mean inputs at the same state-action pairs, with one standard error over four rollouts. (b) Each line pairs policies trained with the same seed using one mean or eight hours per regime. Points average four rollouts on 2024 weather.}
\label{fig:voltage-results}
\end{figure}

\paragraph{Weather resolution.}
Within each of the six regimes, we sort 2023 hours by net load, divide them into eight equal-count groups, and select the middle-ranked hour in each group. The training MDP gives the eight load, solar, and temperature combinations equal weight. Only the weather representation changes: both models use the same feeder and uncertainty parameters, reward function, state and action sets, core, confidence level, and $199{,}065{,}600$-sample budget. Each of the ten training runs uses independent model and drift batches. Voltage risk is the mean of the individual exceedance indicators.

\subsubsection{Weather Resolution on Held-Out 2024 Data}
\label{app:replay-robustness}
We evaluate all ten pairs of policies trained with one mean or eight representative hours per regime. Each policy uses the same four rollout seeds. All 160 year-long rollouts across the two years finished without a power-flow solver failure. We average each policy's four rollouts before computing Student-$t$ intervals across the ten training seeds for each weather year.

\paragraph{Weather data.}
The 2024 record contains 8,784 hours of temperature and solar radiation in local time at Fresno ($36.74773^\circ$ N, $119.77237^\circ$ W) \citep{openmeteo2026}. We apply the load and solar mappings, normalization, five regular regime centers, extreme-regime threshold, label mapping, transition model, and reference state from 2023. All twenty policies were trained and selected using only 2023 data.

\begin{table}[!htbp]

\centering
\tabletype
\caption{Voltage violations and average reward on hourly weather. For each year, $95\%$ intervals use ten training seeds after averaging four rollouts per policy. The fixed stabilizing policy has four rollouts.}
\label{tab:all-policy-replay}
\begin{tabular*}{\linewidth}{@{\extracolsep{\fill}}llrrrr@{}}
\toprule
 & & \multicolumn{2}{c}{Voltage risk (\%)} & \multicolumn{2}{c}{Average reward}\\
\cmidrule(lr){3-4}\cmidrule(l){5-6}
Year & Controller & Mean & 95\% interval & Mean & 95\% interval\\
\midrule
2023 & Original centroid & $26.12$ & $[25.68,26.56]$ & $0.87378$ & $[0.87281,0.87476]$\\
 & Eight-point model & $9.68$ & $[9.57,9.78]$ & $0.87918$ & $[0.87892,0.87945]$\\
 & Fallback & $0.98$ & \textendash & $0.86696$ & \textendash\\
\midrule
2024 & Original centroid & $23.17$ & $[22.79,23.56]$ & $0.87544$ & $[0.87451,0.87637]$\\
 & Eight-point model & $9.88$ & $[9.79,9.97]$ & $0.87680$ & $[0.87656,0.87704]$\\
 & Fallback & $2.63$ & \textendash & $0.86406$ & \textendash\\
\bottomrule
\end{tabular*}
\end{table}

Using eight hours per regime reduces replay violations by $16.44$ percentage points in 2023 ($95\%$ paired interval $[16.00,16.88]$) and $13.30$ in 2024 ($[12.89,13.70]$), while increasing mean reward in both years (\Cref{tab:all-policy-replay}). In each year, even the highest-risk eight-point policy has fewer violations than the lowest-risk single-mean policy. The fixed stabilizing policy has still fewer violations, at the cost of lower reward.

\endgroup
\FloatBarrier
\endgroup

\end{document}